\documentclass{article}
\usepackage[T1]{fontenc}
\usepackage{microtype,graphicx,booktabs}
\usepackage{amsmath,amssymb,amsthm,mathtools}
\usepackage{array,xcolor}
\usepackage[hyperfootnotes=false]{hyperref}
\usepackage[preprint]{preprint_twocol}

\hypersetup{
  pdftitle={Beyond Warm Starts: When Does Better Discovery Translate into Better Self-Improvement?},
  pdfsubject={Preprint},
  pdfkeywords={Recursive Self-Improvement, Program Synthesis, Scientific Agents, Multifidelity Experimental Design, Active Learning}
}

\newtheorem{proposition}{Proposition}
\newtheorem{lemma}{Lemma}
\newtheorem{theorem}{Theorem}

\newcommand{\ard}{\textsc{Ard-Var}}
\newcommand{\sch}{\textsc{Schedule}}
\newcommand{\rec}{\ensuremath{I_4}}
\newcommand{\base}{\ensuremath{L_0}}
\newcommand{\flatlib}{\textsc{Flat}}
\newcommand{\reset}{\textsc{Reset}}
\newcommand{\panel}{\mathcal{T}}
\newcommand{\loss}{\mathcal{J}}
\newcommand{\lib}{\mathcal{L}}
\newcommand{\ap}[1]{Appendix~\ref{#1}}
\newcommand{\tab}[1]{Table~\ref{#1}}
\newcommand{\fig}[1]{Figure~\ref{#1}}

\icmltitlerunning{Beyond Warm Starts: Discovery and Deployment in Scientific Self-Improvement}

\begin{document}
\twocolumn[
\icmltitle{Beyond Warm Starts: When Does Better Discovery Translate into Better Self-Improvement?}

\icmlsetsymbol{corr}{\textdagger}

\begin{icmlauthorlist}
\icmlauthor{Hang Diao}{zju}
\icmlauthor{Fan Zhang}{zju,corr}
\end{icmlauthorlist}

\icmlaffiliation{zju}{State Key Laboratory of Ocean \mbox{Sensing} \& Ocean College, Zhejiang University, China. Email: Hang Diao \textless{}\texttt{12234064@zju.edu.cn}\textgreater{}}
\icmlcorrespondingauthor{Fan Zhang}{\texttt{f.zhang@zju.edu.cn}}

\icmlkeywords{Recursive Self-Improvement, Program Synthesis, Scientific Agents, Multifidelity Experimental Design, Active Learning}
\vskip 0.3in
]
\printAffiliationsAndNotice{\textsuperscript{\textdagger}Corresponding author. }

\begin{abstract}
Evaluating self-improving agents by best-so-far candidates hides whether finite feedback can deploy discoveries or select useful parents. Under exact expressivity parity ($\mathcal{F}_{\lib}=\mathcal{F}_0$) across ten multifidelity physics tasks, frozen-weight models (\texttt{qwen4-max}, \texttt{deepseek-v4-pro}) beat a strong classical rule (\ard{}) in 21/32 two-round pools yet deployed gains in only 14/32 (Qwen, $-.00720$) and 11/32 (DeepSeek, $-.00760$) disjoint-start blocks. Invoking recursive macros in 87.7\%--92.0\% of later source proposals gave no consistent transfer edge over pooled distillation or no library (\base{}), including in a $2\times2$ cross-model PDE study, and 192 randomized parent-edit pairs under shared history showed no discovery gain from editing the feedback winner ($-.00081$, $p=.457$). Over four online PDE/ODE rounds (20 fresh blocks), crossover plus a $60\times4$ check cut downside by 98\% versus greedy search ($p_{\rm Holm}=.0146$, harm $35\%\to2.5\%$) without raising mean gain ($-.0176$, $p=.178$), rejecting 17/24 gains alongside 12/13 losses. In a preregistered 64-block online packing and scheduling confirmation where six-instance screens track initial baseline loss (1,152 calls, 97.5\% valid slots, 63/64 active blocks), a frozen three-action selective gate beats rate-matched random acceptance by $+.609$~pp ($p=3\times10^{-5}<\alpha=.025$), cuts raw downside mass by 77\% ($p_{\rm Holm}=4\times10^{-5}$) while keeping 90\% of raw gain, and beats uniform review by $+.331$~pp ($p_{\rm Holm}=.0314$) with 68.6\% fewer reviews.
\end{abstract}

\section{Introduction}
A simulation group already has a program that chooses where to run an expensive solver. A language model proposes four revisions. One looks best on a small feedback panel. Should the group use it for the next experiment? Should the model also start its next revision from that program?

\begin{figure}[t]
\centering
\includegraphics[width=\columnwidth]{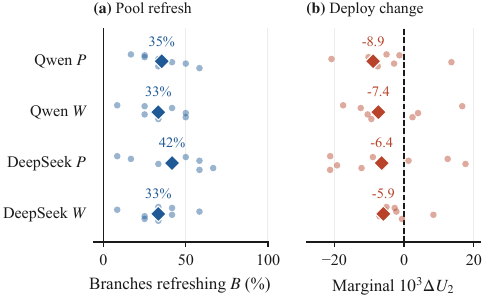}
\caption{\textbf{More discoveries, worse average deployment.} In round two on 32 fresh physical blocks, each model edited either the original rule ($P=\ard{}$) or the first feedback winner ($W$). (a)~Branches refreshing the pool optimum $B$ ($34/96$ Qwen $P$, $32/96$ Qwen $W$, $40/96$ DeepSeek $P$, $32/96$ DeepSeek $W$; $138/384$ total). (b)~Marginal deployment change ($10^3\Delta U_2$, higher is better). Faint dots show eight chain means; diamonds show overall means.}
\label{fig:fork}
\end{figure}

Consider one run on primordial nucleosynthesis. The original program had risk $0.9405$ against a reference schedule. The first feedback winner improved it to $0.9202$. In the second round, a candidate reached $0.8330$, yet the program that won on feedback scored $1.0105$ on independent evaluation. The group would have done better to keep either earlier program. This example is unusual in its magnitude. The divergence in the averages recurs across two models (\fig{fig:fork}).

\begin{figure*}[t]
\centering
\includegraphics[width=\textwidth]{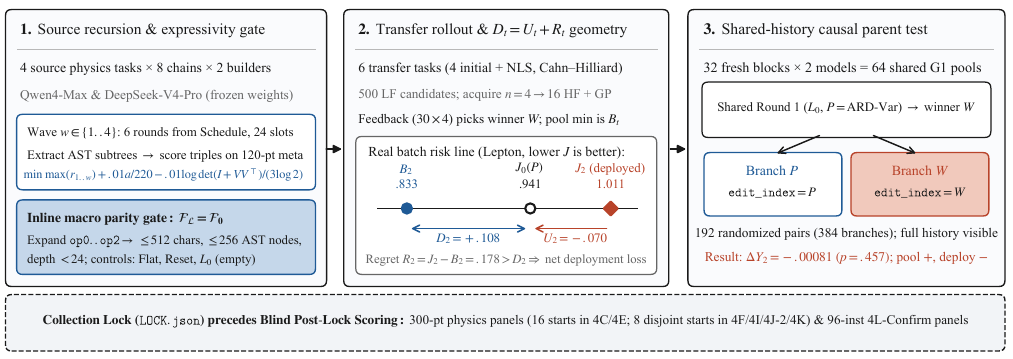}
\caption{\textbf{Controlled expressivity-matched RSI apparatus and dual-role winner evaluation.} (1)~Frozen-weight builders (\texttt{qwen4-max}, \texttt{deepseek-v4-pro}) distill four-wave operator libraries across four source tasks under inline expressivity parity ($\mathcal{F}_{\lib}=\mathcal{F}_0$). (2)~At transfer, candidate rules select 12 high-fidelity solves; $30\times4$ feedback picks winner $W$, separating discovery $D_t=J_0-B_t$ from realized gain $U_t=D_t-R_t$. (3)~Randomized parent editing ($P$ vs.\ $W$) and selective/finalist gates precede collection lock (\texttt{LOCK.json}) and blind evaluation.}
\label{fig:overview}
\end{figure*}

Reporting the best candidate ever visited (\emph{best-so-far} discovery) treats every generated improvement as if the agent recognized and kept it. Program search yields verifiable algorithms \citep{fun,alphaevolve}, and agents increasingly edit their own search harnesses \citep{dgm,hyper}. Under costly simulations or noisy instances, however, iterative search couples six quantities requiring separate measurement: \emph{candidate discovery}, \emph{feedback selection}, \emph{realized deployment}, \emph{parent quality}, \emph{subsequent discovery} from editing a chosen parent, and \emph{recursive transfer}.

We isolate these quantities in multifidelity experimental design (\fig{fig:overview}): given a cheap surrogate and four high-fidelity solves, each program selects twelve more points for a fixed-kernel residual Gaussian process. Unlike repository agents that confound tool growth with search skill, inline macro expansion enforces exact expressivity parity ($\mathcal{F}_{\lib}=\mathcal{F}_0$) and exact replay. Complementing physics—where online screens fail to observe baseline headroom—an online packing and scheduling benchmark tests selective updating when small screens track initial baseline loss.

We organize the paper around three research questions:
\textbf{RQ1.} \emph{Does recursive knowledge accumulation improve algorithm discovery beyond matched non-recursive baselines} (Sections~\ref{sec:library} and~\ref{sec:rq1})?
\textbf{RQ2.} \emph{When does better candidate discovery fail to translate into better deployed algorithms}, and how do generation rounds trade off against independent verification (Sections~\ref{sec:setup} and~\ref{sec:rq2})?
\textbf{RQ3.} \emph{Does editing the feedback-selected winner improve subsequent algorithm discovery} under matched search history (Section~\ref{sec:rq3})?
Positioned under ICML's \emph{Datasets, Evaluations, and Benchmarks} track, we contribute: (i)~two decompositions ($U_t=D_t-R_t$; $\Delta U_{\rm verify}=\mathrm{AH}-\mathrm{FG}$), finite-panel selection theory (\ap{app:math}), and a three-action selective-update objective; and (ii)~twelve locked runs across ten physics and two online combinatorial tasks (8,416 requests; 32,066/33,664 valid slots; code and data in \texttt{anc/}), diagnosing recursive and parent-selection limits while characterizing selective gating and domain heterogeneity.

\section{Related work}
\paragraph{What improves across generations?}
Learning to optimize learns update rules directly \citep{andrych,learnopt,lange}. Language agents revise outputs from feedback \citep{refine,reflexion}, optimize agent designs \citep{adas}, or edit their own harnesses \citep{hyper,improver}. RSI4S-Bench separates solution gains from agent improvement \citep{rsi4s}; Organon adapts scientific search procedures and MELD couples task assignment to team learning \citep{organon,meld}. Here recursion passes only an executable library between source tasks while keeping the language model and extractor fixed, allowing us to remove library feedback during source search while holding the extraction schedule constant.

\paragraph{Program search and reuse.}
FunSearch, EoH, and reflective hyper-heuristics alternate LLM proposals with program evaluation \citep{fun,eoh,reevo}, while DreamCoder and Stitch learn reusable abstractions by synthesis and compression \citep{dream,stitch}. Self-correction and code self-repair studies likewise show that iterative refinement stalls when feedback or self-diagnosis is noisy \citep{correct,olausson}. Our reference-example and pooled-library controls isolate whether inherited macros improve proposals once expressivity is held strictly equal.

\paragraph{Scientific agents, selection bias, and holdout reuse.}
Code repair, ML engineering and scientific discovery benchmarks measure task completion \citep{swe,mle,science,llmsrbench}. SimulCost tracks simulation cost \citep{simul} and LLAMBO guides Bayesian optimization \citep{llambo}. We evaluate reusable acquisition rules \citep{volpp,mf,kennedy}. Selection bias and adaptive holdout reuse inflate feedback gains unless guarded by thresholded checks \citep{smith,cawley,gao,dwork,reusable}, while test-time search separates oracle pools from practical selection \citep{snell,oracle,routing}. Janus co-evolves programs and proxy evaluators for expensive tests \citep{janus}; we hold the evaluator fixed and measure which true gains a limited review budget preserves or vetoes.

\section{Setting and measurements}
\label{sec:setup}
\subsection{An executable experiment-design task}
A block specifies one physical task, a set of parameters, and starting designs. For each of 500 candidate parameters $x$, the agent's environment has a low-fidelity output $y_L(x)$. Each start supplies four high-fidelity outputs $y_H(x)$. At design size $n=4,\ldots,15$, the program scores all unqueried points. The environment acquires the high-fidelity output at the maximum, then updates a Gaussian process (GP) on the vector residual $\log y_H-\log y_L$ \citep{gp}. All programs end with 16 points. A start here is a four-point design, distinct from the \emph{parent program} used to initialize code generation.

For a program $\pi$, start $s$, and evaluation point $x$, define
\begin{equation}
 e_s(x;\pi)=\max_j\left|\frac{\widehat y_{H,s,j}(x;\pi)}{y_{H,j}(x)}-1\right|.
\end{equation}
Let $T_q$ average the largest $\lceil q/10\rceil$ values among $q$ errors. On panel $\panel=(X,S)$ we report normalized risk (lower is better):
\begin{equation}
 \begin{aligned}
 \loss_{\panel}(\pi)&=\frac{1}{|S|}\sum_{s\in S} T_{|X|}\big((e_s(x;\pi))_{x\in X}\big),\\
 J_{\panel}(\pi)&=\frac{\loss_{\panel}(\pi)}{\loss_{\panel}(\sch)}.
 \end{aligned}
 \label{eq:j}
\end{equation}
The tail mean emphasizes worst-channel errors on difficult parameters against the block's \sch{} denominator; our high-fidelity reference is numerical (\ap{app:physics}).

\paragraph{Two panels, two decisions.}
Standard feedback uses 30 points and four starts (0--3; three tail errors/start). One logical \emph{read} scores one $(\text{program},\text{point},\text{start})$ triple ($120$ reads/program, distinct from shared candidate-pool solves; physics search serves as a testbed for expensive-evaluator dynamics, \ap{app:extension}). Lowest feedback risk determines \emph{deployment} (ties keep incumbent). Post-lock evaluation scores all programs on 300 separate points across 16 starts in early Qwen runs or eight disjoint starts in later physics runs (8--15, keeping 4--7 for checks; 4--11 of 12 in 4I; \tab{tab:design}).

\subsection{Separating discovery from deployment}
Write $P$ for the entering parent ($J_0=J_{\panel}(P)$), $\mathcal C_t$ for $P$ plus all valid proposals through round $t$, $J_t$ for the terminal risk of the feedback-selected program, and $B_t=\min_{\pi\in\mathcal C_t}J_{\panel}(\pi)$. Define
\begin{equation}
 D_t=J_0-B_t,\quad R_t=J_t-B_t,\quad U_t=J_0-J_t=D_t-R_t.
 \label{eq:du}
\end{equation}
Discovery $D_t\ge 0$ measures hindsight candidate gain; selection regret $R_t\ge 0$ measures shortfall from the pool optimum; realized gain $U_t$ can be negative (retaining $P$ gives $U_t=0$, and $R_t=0$ can also occur when $D_t=0$). Continuing one more round yields
\begin{equation}
 \Delta U_t=\underbrace{B_{t-1}-B_t}_{Y_t}
             -\underbrace{(R_t-R_{t-1})}_{\Delta R_t},
 \label{eq:marg}
\end{equation}
where $Y_t\ge0$ by nesting. Deployment improves iff $Y_t>\Delta R_t$. Equations~\eqref{eq:du}--\eqref{eq:marg} have algebraic rank two (\ap{app:math}).

\paragraph{What does review buy?}
For realized gains $u$ (raw) and $v$ (gated) on the same history, with $x_+=\max(x,0)$ and $x_-=(-x)_+$, avoided harm $\mathrm{AH}=\mathbb E[u_--v_-]$ and foregone gain $\mathrm{FG}=\mathbb E[u_+-v_+]$ give
\begin{equation}
 \Delta U_{\rm verify}=\mathbb E[v-u]=\mathrm{AH}-\mathrm{FG}.
 \label{eq:gate}
\end{equation}
\textsc{Keep-Baseline} earns zero. With approval rate $q_h$ in observable stratum $h$ ($0$ absent offers; \ap{app:extension}), \textsc{Random-Matched} earns $q_h u$ (\textsc{Random-Pilot} uses frozen prior rates). Given screen state $x=(s,z)$ (parent loss $s$, standardized margin $z$), selective updating targets $a^*(x)=\arg\max_{a\in\{\mathrm{Accept,Review,Keep}\}}\mathbb E[U_a-\lambda(-U_a)_+-\eta C_a\mid x]$, partitioning $(s,z)$ into direct acceptance, review, and retention (\ap{app:4l}).

\subsection{Learning a library under a fixed grammar}
\label{sec:library}
The model writes one vector expression over twelve features. Nine rank remaining candidates by uncertainty, estimated residual, local variation and related statistics. Three describe progress and observed residuals. An expression can use scalar arithmetic and a small set of array operations. We supply up to three named subexpressions as optional macros. The evaluator expands them and enforces 512 characters, 256 syntax-tree nodes and expression depth below 24. Each admitted expanded expression passes the primitive checker. Every primitive program can ignore the library. Thus the two interfaces have the same executable class under the common checks (\ap{app:grammar}). They can induce quite different proposal probabilities.

\paragraph{Source recursion.}
Each of eight chains visits four source tasks in a balanced order. At wave $w$, the model starts from \sch, uses library $\lib_{w-1}$ for six rounds and generates 24 slots. A deterministic procedure extracts subexpressions, including compositions of inherited expressions. It scores triples on separate 120-point panels from the source tasks visited so far. The resulting $\lib_w$ becomes available to the next search. Only this library crosses the wave boundary as generator input. We call the snapshots $I_1,\ldots,I_4$. Model weights remain fixed.

To score a triple, we evaluate the seven nonempty subsets as simple acquisition rules, averaging ranks within each multi-expression subset. Let $r_d$ be their mean normalized risk on source task $d$, $a$ the total node count and $V$ the matrix of standardized probe rankings of the three expressions. The sequential procedure minimizes
\begin{equation}
 \max_{d\leq w} r_d + .01\,a/220
 - .01\,\frac{\log\det(I+VV^\top)}{3\log 2}.
 \label{eq:lib}
\end{equation}
This score favors triples that work across the visited tasks and rank points differently. It measures how well the components act as simple policies. It need not predict how well a language model will compose them.

\paragraph{Controls.}
\base{} has no library. \flatlib{} pools four waves of programs generated without macros and distills one library. \reset{} uses the same unconditioned source programs as \flatlib{}, but updates its library after each wave. Comparing \rec{} with \reset{} retains the sequential schedule and changes whether the library informs later source generation. Both Qwen4-Max and DeepSeek-V4-Pro run this eight-chain source procedure independently on disjoint parameter draws, evaluating $1{,}163/2{,}048/1{,}280$ (Qwen) and $1{,}185/2{,}048/1{,}280$ (DeepSeek) triple--task combinations for \rec{}, \flatlib{} and \reset{}, respectively. Different eligible triple counts and task prefixes prevent a strict compute match (\ap{app:build}).

\subsection{Experimental design}
Four source tasks cover nucleosynthesis, growth with drag, Burgers, and Allen--Cahn; transfer adds scalar/lepton nucleosynthesis (AlterBBN \citep{alter}), freeze-out, KdV--Burgers, NLS, and Cahn--Hilliard (\ap{app:physics}). Separately, polynomial rules ($+,-,*$, $\le96$ chars over normalized state $a,b,c,d$) score 32-item capacity-100 bin packing (excess bins over $\lceil\sum x_j/100\rceil$) and 32-job five-machine scheduling (excess makespan over $\frac{1}{5}\sum_j\min_u x_{ju}$) across three parent tiers, screening on 6 instances for $(s,z)$, reviewing on 24 ($\bar u-1.645\,\mathrm{SE}>0$), and scoring $U_{\rm rel}=(J_0-J(W))/J_0$ on 96 post-lock instances (\ap{app:4l}).

\begin{table}[t]
\centering
\caption{\textbf{Target-domain and confirmation studies.} Q: Qwen4-Max; D: DeepSeek-V4-Pro. Source builds (4B-Fix, 4J-1; 384 each), offline replays (4D, 4E-Diag+, 4G, 4H, 4N-Offline), and pilots/probes (4K-Pilot 320, 4L 576, 4L-Probe 128) are in \ap{app:ledger}, \ap{app:4l}.}
\label{tab:design}
\small
\begin{tabular}{@{}llrr@{}}
\toprule
Design & Models & Calls & Starts\\\midrule
Six-round transfer, 10 arms (4C) & Q & 1,920 & 16\\
Matched parents, 9 arms (4E) & Q & 1,152 & 16\\
Matched parents, 4 arms (4F) & D & 512 & 8\\
Randomized parent edit (4I) & Q, D & 448 & 8\\
Cross-model $2\times2$ PDEs (4J-2) & Q, D & 960 & 8\\
Four-round online gate (4K) & Q, D & 480 & 8\\
Selective gate (4L-Confirm) & Q, D & 1,152 & 96$^\ast$\\\bottomrule
\end{tabular}
\end{table}

Transfer resets program and history. Starts in \tab{tab:design} count terminal four-point physics designs ($^\ast$4L-Confirm scores on 96 post-lock instances per block across 64 blocks and three tiers).

Paired library contrasts average across tasks and starting rules within each chain before two-sided exact sign tests ($7/8$ concordant signs give $p=.0703$; chain $\mathrm{MDE}_{80}\approx .020\text{--}.026$, bounding small-effect power; \ap{app:tests}). Secondary families use Holm adjustment \citep{holm}. The three questions organize the evidence while preserving each study's preregistered primary test.

\section{RQ1: Recursive vs.\ Non-Recursive Discovery}
\label{sec:rq1}
\begin{table}[t]
\caption{\textbf{Six rounds from a common schedule.} Each row averages 32 Qwen trajectories. Area is mean trapezoidal risk from G0 through G6. $B_6$ uses terminal scores unavailable during selection. Lower values are better.}
\label{tab:c}
\centering\small
\begin{tabular}{@{}lrrrr@{}}
\toprule Library & $J_6$ & Area & $B_6$ & $R_6$\\\midrule
L0 & .9747 & .9822 & .9321 & .0427\\
Recursive & .9469 & .9591 & .9256 & .0213\\
Flat & .9444 & .9525 & .9142 & .0302\\
Frozen & .9577 & .9642 & .9244 & .0333\\
ERM & .9416 & .9476 & .9114 & .0302\\
Reset & .9523 & .9616 & .9199 & .0324\\
Depth-1 & .9511 & .9571 & .9155 & .0356\\\midrule
\ard{} (fixed) & .9159 & .9159 & -- & --\\
 
\bottomrule
\end{tabular}
\end{table}

\paragraph{The feedback loop operated in both builders.}
In waves 2--4, Qwen explicitly invoked an inherited macro in 527/573 valid recursive proposals ($92.0\%$, $6/8$ chains with higher-order reuse or retention, 162 later calls) and DeepSeek in 494/563 ($87.7\%$, $8/8$ chains, 300 later calls; \ap{app:build}). Every final recursive library differed from \flatlib{} and \reset{}, confirming multi-wave inheritance across both builders.

\paragraph{Recursive search closed an early gap without a detected terminal advantage.}
Over six transfer rounds, \rec{} reduced mean risk from $1$ to $0.94691$ and \flatlib{} to $0.94439$ (\tab{tab:c}; \fig{fig:curves}, \ap{app:transfer}), winning $5/8$ chains ($\Delta=-0.00252$, 95\% CI $[-0.0172,+0.0120]$, $p=0.7266$). Risk fell by $0.02783$ over \base{} ($6/8$ chains, CI $[+0.0036,+0.0525]$, descriptive $p=0.2891$) vs.\ fixed \ard{} at $0.91589$. Most of the \rec{}--\flatlib{} gap arose in G1 ($0.03648$ vs.\ $0.04871$), followed by post-G1 gains of $0.01661$ and $0.00690$: viewing late rounds alone mistakes early-deficit recovery for superior discovery ($B_6$ trailed by $0.01136$, offset by $0.00883$ less regret).

\paragraph{Candidate-union headroom and behavioral overlap.}
Pooling all ten arms post hoc (240 slots per block) averaged $0.88442$ and beat \ard{} in 29 of 32 blocks, compared with $55.94\%$ across intact 24-slot trajectories (mean $0.92155$; \ap{app:transfer}). Expanded recursive programs were slightly longer than \flatlib{} ($156.8$ vs.\ $135.7$ AST nodes) with pairwise selected-point Jaccard overlap $0.437$ vs.\ $0.401$, well within the $0.152$ mean absolute overlap gap observed between two natural identical-library pairs.

\paragraph{Matching the parent changes the comparison.}
Giving all methods identical starting code—\sch{}, Hybrid, or \ard{}—for one four-slot round plus a second round editing the first \ard{} winner, Qwen's \rec{} differed from \flatlib{} on $D_1$ by $+0.00295$ ($5/8$ chains, 95\% CI $[-0.0103,+0.0148]$, $p=0.7266$; $+0.00608$ vs.\ \reset{}, Holm $p=1.000$) and on $U_1$ by $-0.00114$. Discovery rose across snapshots $I_1\to I_4$ ($0.02959\to 0.03713$) while realized gain plateaued after $I_2$ (\ap{app:transfer}, 16 starts).

\paragraph{Cross-model transfer and independent recursion.}
Transferring Qwen's \rec{} to DeepSeek on the initial suite gave $+0.00802$ over \base{} on \sch{} ($5\text{--}3$ chains, $p=0.7266$; Qwen disjoint $+0.03255$). Crossing Qwen- and DeepSeek-built libraries (\rec{}, \flatlib{}, \base{}) on prospective NLS and Cahn--Hilliard plus fresh non-nuclear blocks (\ap{app:cross4j}) showed no self-library preference on \sch{} ($\Delta_{\mathrm{self}}=-0.00340$, $3\text{--}5$ chains, $p=0.7266$; $-0.00637$ on fresh freeze-out and KdV--Burgers), no DeepSeek \rec{} edge over \flatlib{} on $D_1$ ($-0.00270$, Holm $p=0.7266$), and $-0.00913$ vs.\ \base{} (Holm $p=0.5781$).

\section{RQ2: The Discovery--Deployment Gap}
\label{sec:rq2}
\begin{figure*}[t]
\centering
\includegraphics[width=\textwidth]{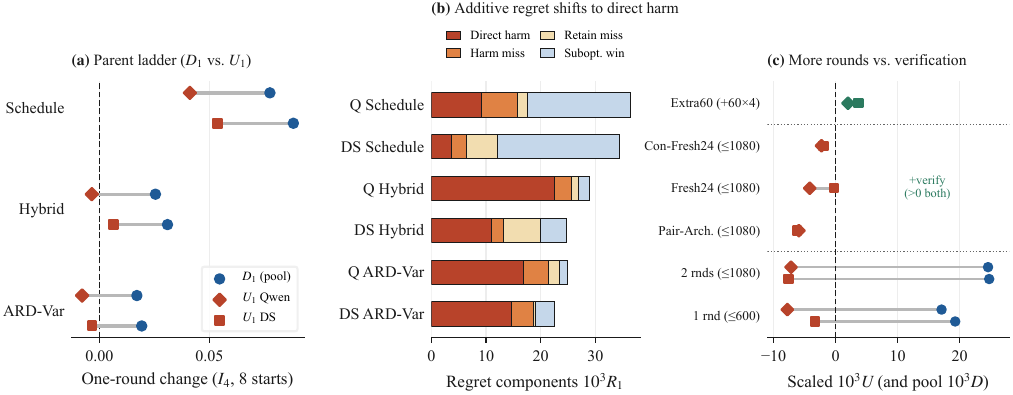}
\caption{\textbf{Discovery--deployment gap, additive regret, and verification scaling.} Matched-parent transfer on eight disjoint starts (32 blocks/parent, frozen source libraries): (a)~Round-1 discovery $D_1$ (circles) vs.\ realized gain $U_1$ for Qwen (diamonds) and DeepSeek (squares) with \rec{}; (b)~four nonnegative regret terms ($10^3 R_1$: direct harm, harm-switch miss, retain miss, suboptimal win; Eq.~\eqref{eq:parts}, \ap{app:math}); (c)~from \ard{} (\rec{}), Round~2 ($\le 1{,}080$ reads) raises $D_t$ while worsening $U_t$, equal-budget gates (\texttt{Pair-Archive}, \texttt{Fresh24}, \texttt{Con-Fresh24}) cut harm without turning both positive, and \texttt{Extra60} ($\le 1{,}560$) yields $U_2>0$ in both models.}
\label{fig:parent}
\end{figure*}
\begin{table}[t]
\centering
\caption{\textbf{Two rounds starting from \ard{}.} Counts show blocks with $D_2>0$ and $U_2>0$ out of 32 (eight disjoint starts; frozen source libraries, vs.\ self-built in \fig{fig:cross_regimes}).}
\label{tab:p}
\small
\begin{tabular}{@{}llrrrr@{}}
\toprule Model & Library & $D_2$ & $R_2$ & $U_2$ & Counts\\\midrule
DeepSeek & Flat & .0247 & .0232 & .0015 & 24/12\\
DeepSeek & I1 & .0336 & .0376 & -.0040 & 25/13\\
DeepSeek & I4 & .0248 & .0324 & -.0076 & 21/11\\
DeepSeek & L0 & .0374 & .0289 & .0085 & 26/16\\
Qwen & Flat & .0261 & .0309 & -.0048 & 25/12\\
Qwen & I1 & .0232 & .0455 & -.0223 & 21/7\\
Qwen & I4 & .0246 & .0318 & -.0072 & 21/14\\
Qwen & L0 & .0318 & .0457 & -.0139 & 25/14\\
 
\bottomrule
\end{tabular}
\end{table}

From \sch{}, both models realized a positive mean single-round gain with \rec{} (\fig{fig:parent}); from \ard{}, mean gain turned negative. Changing the starting program alters both visible code and remaining headroom, so parent quality cannot be isolated without within-task controls.

\paragraph{Two rounds reveal the gap.}
With \rec{}, each model beat \ard{} inside 21/32 two-round pools, yet Qwen deployed improvements in 14 blocks and DeepSeek in 11 (\tab{tab:p}), averaging $-0.00720$ and $-0.00760$ (DeepSeek \base{} averaged $+0.00846$). Harmful switches outweighed realized positive gains ($0.01906$ vs.\ $0.01186$ Qwen; $0.02042$ vs.\ $0.01282$ DeepSeek), whereas retaining $P$ zeroes both.

\paragraph{The evaluation starts affect the sign.}
Qwen's original 16-start two-round \rec{} estimate was $+0.00058$; restricting terminal scoring to the eight disjoint starts gave $-0.00720$. Because this shifts panel composition and size alongside start overlap, we do not attribute it to overlap alone. DeepSeek used the disjoint panel primarily. Excluding both nuclear tasks leaves $-0.00417$ and $-0.00715$; agreement across models checks a distinct generator on the shared testbed.

\begin{figure}[t]
\centering
\includegraphics[width=\columnwidth]{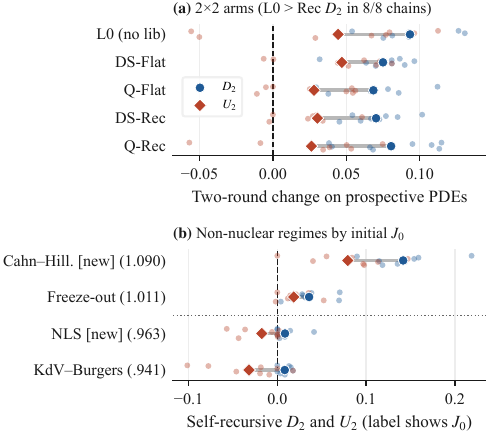}
\caption{\textbf{Prospective $2\times2$ library exchange and parent-strength regimes.} Two-round search from \ard{} on eight disjoint starts: (a)~prospective PDE cohort (NLS and Cahn--Hilliard) pooled across generators, where library-free \base{} exceeds self-built recursive discovery $D_2$ in $8/8$ chains post hoc; (b)~self-built recursive $D_2$ (circles) and $U_2$ (diamonds) across four non-nuclear tasks ordered by initial \ard{} risk $J_0$, turning from positive deployment where $J_0>1$ to negative deployment where $J_0<1$.}
\label{fig:cross_regimes}
\end{figure}

\paragraph{Parent-dependent regimes within and across tasks.}
Baseline rank flips across tasks: on scalar nucleosynthesis \ard{} beats Hybrid ($0.8044$ vs.\ $0.8768$) and Round-1 \rec{} is negative from \ard{} yet positive from Hybrid (Qwen: $-.0006/+.0249$; DeepSeek: $-.0143/+.0273$), whereas on lepton asymmetry Hybrid beats \ard{} ($0.8284$ vs.\ $0.8921$) and loss flips to Hybrid (Qwen: $-.0599/-.0113$; DeepSeek: $-.0083/+.0147$). In the $2\times2$ study (\fig{fig:cross_regimes}; \ap{app:cross4j}), two-round recursive search from \ard{} gained where \ard{} trailed \sch{} (Cahn--Hilliard $J_0=1.0904$: $D_2=.1417, U_2=+.0793$; freeze-out $J_0=1.0107$: $U_2=+.0186$; mean $+.03088$, $7\text{--}1$ chains, Holm $p=.2109$) yet lost where \ard{} beat \sch{} (NLS $J_0=.9628$: $U_2=-.0176$; KdV--Burgers $J_0=.9414$: $U_2=-.0318$). Because parent code, headroom, and $J_0$ co-vary, this reflects initial-state dependence; post hoc on prospective PDEs, \base{} beat self-recursive $D_2$ in $8/8$ chains ($.09338$ vs.\ $.07520$, $U_2=+.04443$ vs.\ $+.03088$).

\begin{figure*}[t]
\centering
\includegraphics[width=\textwidth]{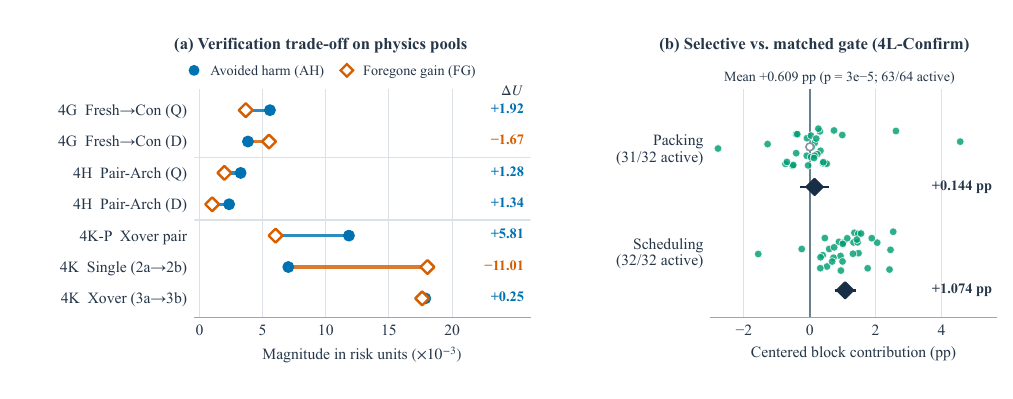}
\caption{\textbf{Verification trade-offs in physics versus confirmed selective gating.} (a)~Avoided harm ($\mathrm{AH}$, circles) versus foregone gain ($\mathrm{FG}$, diamonds) across offline physics replays (4G, 4H) and online PDE/ODE runs (4K-P, 4K); right column lists $\Delta U_{\rm verify}=\mathrm{AH}-\mathrm{FG}$ ($10^{-3}$ risk units). (b)~In the 64-block online packing and scheduling confirmation (4L-Confirm), centered block contributions (pp) for frozen selective gating minus 8-stratum rate-matched acceptance (63/64 active blocks; diamonds and bars show family means $\pm1.96$~SE).}
\label{fig:trade}
\end{figure*}
\subsection{Which improvements does review protect?}
\paragraph{Offline physics archive replays.}
Quadrupling Qwen's Round-1 panel ($30\times4\to60\times8$) cut direct harm by 38.6\% ($U_1=-.00345$, nuclear-driven; \ap{app:replay}). Over two \ard{} rounds, \texttt{Extra60} ($\le1{,}560$ reads) turned both models positive ($+.00199/+.00366$). At 1,080 reads, \texttt{Con-Fresh24} helped Qwen ($+.00192$) yet hurt DeepSeek ($-.00167$), while \texttt{Pair-Archive} netted $+.00128/+.00134$ (\fig{fig:trade}(a)) yet stayed negative ($-.00592/-.00626$).

\paragraph{Four-round online physics search.}
In an 8-block pilot, uniform pairs beat \texttt{Lexicase+LF} on discovery ($p=.03125$) and review netted $+.00581$. Across 20 fresh PDE/ODE blocks from \ard{} (4K; shared 17,800-point cache, $192.7\text{--}199.8$ vs.\ $214.2$ on-demand candidate HF solves/path plus $90$ panel solves; \ap{app:extension}), $20\times3$ screens funded a $60\times4$ check in 1,920 reads vs.\ 2,160 greedy ($+.02380$ overall; 45\% harm where $J_0<1$). Crossover plus review cut harm from 35\% to 2.5\% and downside by 98\% ($.01380\to.00027$; S1, $p_{\rm Holm}=.0146$), trailing greedy by $-.01755$ (H1, $p=.178$; crossover vs.\ single $D_4$: $-.01116$, $p_{\rm Holm}=.0560$; \ap{app:online4k}); review blocked 12/13 losses ($\mathrm{AH}=.01788$) and 17/24 gains ($\mathrm{FG}=.01763$), beating \textsc{Random-Matched} by $+.00416$ ($41.2\%$ harm cut, $58.8\%$ upside; single review $-.01101$). Exploratory cross-block checks within the same domains cut downside by $71\%$ ($.0130\to.0037$, mean $+.0134$ vs.\ raw $+.0205$), driven by Cahn--Hilliard ($+.0532$ vs.\ $+.0002$ elsewhere; \ap{app:extension}, \tab{tab:amortize}). Headroom $J_0$ stayed unobservable ($20\times3$ $r=-.056$; LF $r=.116$; task-demeaned 4-point GP LOO $r=-.348\text{ to }-.071$).

\paragraph{Confirmed selective gating in online optimization.}
In online packing and scheduling, six-instance screens tracked initial loss $J_0$ (within-tier $r=.722\text{--}.899$ in confirmation, $.59\text{--}.78$ in 4L). After 4L hit 295/576 five-item replies under pipe inputs ($44.1\%$ valid, 8/32 active; exploratory $+.092$~pp matched, $+.240$~pp vs.\ \textsc{Random-Pilot}, \ap{app:4l}) and a 64-call probe passed a closing four-item contract ($64/64$), a preregistered 64-block confirmation (\texttt{4L-Confirm}; 1,152 calls, 768 paths, 32,256 hashes, frozen thresholds) reached $99.4\%$ four-item arrays ($97.5\%$ valid), $8/8$ mixed strata, and $63/64$ active blocks (\fig{fig:trade}(b), \tab{tab:deploy}). All $5/5$ tests passed: selective gating beat 8-stratum \textsc{Random-Matched} by $+.6090$~pp (H1, CI $[+.363,+.838]$, $p=3\times10^{-5}<\alpha=.025$; $+.329$~pp within-tier, $p=.0045$, $+$ $+.280$~pp cross-tier; scheduling $+1.074$~pp, $p=10^{-5}$, vs.\ sparse packing $+.144$~pp, $p=.514$) and \textsc{Random-Pilot} by $+.5753$~pp (S2, $p_{\rm Holm}=.0020$), cut matched and raw downside by $+.1670$~pp (S1, $p_{\rm Holm}=.0020$) and $+.3519$~pp (S3, $-77.0\%$ mass, $p_{\rm Holm}=4\times10^{-5}$) while keeping $90.0\%$ of raw gain, and beat \textsc{Always-Verify} by $+.3306$~pp (S4, $p_{\rm Holm}=.0314$, $-68.6\%$ reviews). \textsc{Risk-Only} matched mean gain ($2.031\%$ vs.\ $2.026\%$, $p=.978$) with higher downside ($+.089$~pp exploratory mass cut, $p=.0316$; harms $45\to34$, $p=.125$; post-hoc anchor scale-drift ablation in \ap{app:4l}, \tab{tab:anchornorm}).

\begin{table}[t]
\centering\small\setlength{\tabcolsep}{3.6pt}
\caption{\textbf{Confirmed deployment in 4L-Confirm (64 blocks, 768 paths).} Mean percentage gain and avoided harm ($\mathrm{AH}$) relative to initial loss, harmful updates (out of 344 offers), and online reads. Last two rows use terminal information.}
\label{tab:deploy}
\begin{tabular}{@{}lrrrr@{}}
\toprule Policy & Gain (\%) & $\mathrm{AH}$ (\%) & Harm & Reads\\\midrule
Always-Raw & 2.250 & .000 & 83.0 & 27,276\\
Always-Verify & 1.695 & .457 & 2.0 & 43,788\\
Random-Matched & 1.417 & .185 & 49.6 & 27,276\\
Random-Pilot & 1.450 & .146 & 54.6 & 27,276\\
Risk-Only ($z$-only) & 2.031 & .263 & 45.0 & 27,276\\
\textbf{Adaptive-Verify} & \textbf{2.026} & \textbf{.352} & \textbf{34.0} & \textbf{32,460}\\\midrule
Oracle-Verify & 2.123 & .317 & 39.0 & 32,892\\
Perfect-Pair & 2.707 & .457 & 0.0 & 27,276\\\bottomrule
\end{tabular}
\end{table}

\section{RQ3: Editing the Feedback Winner}
\label{sec:rq3}
\subsection{A randomized second request}
A feedback winner may deploy poorly yet still seed a better edit, a counterfactual invisible in observational trajectories where unchosen parents leave no shared-history descendants. On fresh blocks of the four transfer tasks, each model runs a library-free first round from $P=\ard{}$ ($64$ model--block histories), proposing four slots and picking feedback winner $W\in\{P\}\cup A_1$. In 48 cases $W\neq P$; terminal scoring later showed 18 beneficial and 30 harmful switches (mean Round-1 gain $-0.00692$).

Each first round yields three request pairs (frozen source \rec{}, \reset{}, \flatlib{}) seeing identical $P$, $A_1$, feedback scores, and library while \texttt{edit\_index} randomly assigns $P$ ($A_2(P)$) or $W$ ($A_2(W)$), identifying explicit parent-pointer assignment under shared visible history. When $W=P$ ($16/64$ histories, 48 pairs), identical prompts benchmark sampling noise. Deployment selects over $\{P\}\cup A_1\cup A_2(\cdot)$, keeping $W$ eligible in both branches. We test $W$ vs.\ $P$ on $Y_2$ across 192 pairs via 99,999 within-pair sign flips (+1 correction; \citealp{permut}).

\begin{table}[t]
\centering
\caption{\textbf{Editing the winner gave no clear average advantage.} Primary and secondary contrasts on fresh blocks. The last two columns give two-sided $p$-values, Holm-adjusted for the three secondary rows. The alternative analysis keeps the first four programs from one malformed reply.}
\label{tab:random}
\small
\begin{tabular}{@{}lrrr@{}}
\toprule Contrast & Difference & Main & First four\\\midrule
$W-P$ on $Y_2$ & $-.000809$ & .45719 & .53306\\
$W-P$ on $U_2$ & $+.000995$ & 1.000 & 1.000\\
\rec{} vs.\ \reset{} on $Y_2$ & $-.001141$ & 1.000 & 1.000\\
Interaction on $Y_2$ & $-.003975$ & .02344 & .21094\\\bottomrule
\end{tabular}
\end{table}

\subsection{The average effect and its limits}
Mean additional discovery was $0.00809$ for $P$ and $0.00728$ for $W$ (\tab{tab:random}; \fig{fig:bifurcation}, \ap{app:fork}), showing no discovery gain from editing $W$ ($-0.00081$, $p=0.457$, 64-cluster CI $[-0.00317,+0.00178]$, $\mathrm{MDE}_{80}=0.00364$, LOCO $[-0.00124,-0.000014]$; deployment $+0.00100$, $p_{\mathrm{Holm}}=1.000$). Identical-prompt pairs ($W=P$, 48 pairs) had $|\Delta Y_2|=0.00985$. Switched histories ($W\neq P$, 144 pairs) gave $\Delta Y_2=-0.00126$ ($p=0.316$; $+0.00090$, $p=0.758$ on $50$ pairs with zero $W$-unique subtree overlap in $A_2(P)$), and restricting $P$-branch deployment to $\{P\}\cup A_2(P)$ gave $U=-0.01677$. When $W$ caused immediate harm (90 pairs, $-0.03745$), editing $W$ neither acted as a stepping stone ($Y_W=0.00513$ vs.\ $Y_P=0.00687$) nor recovered deployment ($U_W=-0.03528$; \ap{app:fork}).

\paragraph{Task-mix and parser sensitivity.}
The paired discovery effect was $+0.00018$ for Qwen and $-0.00180$ for DeepSeek ($-0.00251$ on freeze-out and KdV--Burgers, where deployment contrast was $-0.00379$). One DeepSeek reply returned six programs; under a pre-terminal collection rule counting all four slots invalid, the library-by-parent interaction was negative across all eight chains (Holm $p=0.02344$), whereas retaining the first four programs flipped one chain and raised adjusted $p$ to $0.21094$ (\tab{tab:random}). We treat this interaction as unstable. The primary contrast remained statistically non-significant under both rules (\ap{app:fork}).

\subsection{Where the second round lost value}
\begin{table}[t]
\centering
\caption{\textbf{Pool refresh and deployment change.} Counts across 384 branches. Change is relative to the first selected program. Rows share first-round histories.}
\label{tab:joint}
\small
\begin{tabular}{@{}lrrrr@{}}
\toprule New pool best & Better & Equal & Worse & Total\\\midrule
Yes & 41 & 70 & 27 & 138\\
No & 35 & 141 & 70 & 246\\\midrule
Total & 76 & 211 & 97 & 384\\\bottomrule
\end{tabular}
\end{table}
Comparing round two against round one explains \fig{fig:fork}: pool records refreshed in $74/192$ ($38.5\%$) $P$-branches and $64/192$ ($33.3\%$) $W$-branches ($138/384=35.9\%$), yet mean $\Delta U_2$ was $-0.00764$ and $-0.00665$, with $27/384$ branches setting a record while losing value (\tab{tab:joint}). Among 246 \emph{non-refreshing} branches ($Y_2=0$, distinct from Theorem~\ref{thm:select}'s strictly stagnant pool, \ap{app:math}), 105 switched deployment: 35 beat $W$ and 70 degraded it ($72.2\%=70/97$ of downward switches; $81.1\%$ of negative mass $\sum(-\Delta U_2)_+$). Candidate scores split these 246 branches into 130 \emph{strictly stagnant} batches where all proposals trailed $W$ ($0$ gains, $52/130=40.0\%$ harm, $\Delta U_2=-0.02722$, $69.3\%$ of negative mass; cumulatively 82 pools had $D_2=0$ vs.\ $P$ with $67/82=81.7\%$ false replacement) and 116 non-refreshing batches with a proposal beating $W$ below $B_1$ (all 35 recoveries, $18/116=15.5\%$ harm; \ap{app:fork}).

\section{Discussion}
\paragraph{Balancing upside, downside, and review cost.}
In the opening batch, $.08723$ discovery came with $.17756$ regret; best-so-far curves hide that loss, whereas \textsc{Keep-Baseline} vetoes progress. Equation~\eqref{eq:gate} explains both regimes: in physics, uniform review blocks $98\%$ of downside while cancelling mean gain ($\mathrm{FG}\approx\mathrm{AH}$) as screens fail to observe headroom; in online scheduling and packing, selective gating retains $90\%$ of raw gain, cuts raw downside by $77\%$, and saves $68.6\%$ of reviews, governed by offer density and block-scale stability.

\paragraph{Scope of inheritance and anchor mismatch.}
Explicit macro calls ($87.7\%\text{--}92.0\%$) confirm transmission \citep{waiting,skill} with rare 256-node truncation ($3/1{,}536=0.20\%$ recursive slots over cap in 4J-2, $99.0\%\text{--}99.9\%$ valid, mean $100\text{--}115$ nodes; \ap{app:grammar}), yet six-round gain over \base{} flipped from $+.02783$ to $-.00781$ without nuclear tasks ($N=8$ $\mathrm{MDE}_{80}\approx.020\text{--}.026$). Distilling standalone policies from weak \sch{} (\ap{app:build}) biased macros toward $f_7,f_8,f_9$, so \base{} beat self-recursive $D_2$ from \ard{} in $8/8$ prospective PDE chains (\ap{app:catalog}), showing weak-anchor standalone distillation fails to transfer into strong-incumbent marginal edits.

\paragraph{Limits.}
Single-expression DSLs (12 physics features, four combinatorial inputs) guarantee exact parity ($\mathcal{F}_{\lib}=\mathcal{F}_0$) and deterministic replay, without testing multi-function compression. Data cover non-thinking generation in two frozen-weight models ($T\le6$); reasoning chains, repository agents, and multi-wave selective-update training \citep{scientist,monkeys,dwork} require dedicated tests.

\section{Conclusion}
Discovery improved deployment only when outpacing selection regret, and review helped only when avoided harm beat foregone gain beyond random abstention. Benchmarks should report $(D_t,R_t,U_t)$ on disjoint panels, test gates via $\Delta U_{\rm verify}=\mathrm{AH}-\mathrm{FG}$ against rate-matched abstention, and test parent catalysis on shared histories.

\clearpage
\section*{Impact Statement}
Automated search can save simulations yet miss rare physical regimes when candidate revisions are ranked on small, noisy feedback panels. Researchers deploying language-model-driven algorithm discovery should report the performance of the rule actually selected by feedback alongside retrospective candidate-pool optima and track whether a selected program improves downstream edits. Our simplified cosmological and partial-differential-equation benchmarks serve strictly as controlled numerical testbeds for evaluating search dynamics and do not support physical parameter inference or autonomous operation of physical apparatus.

\paragraph{AI Use Disclosure.}
The experiments evaluated \texttt{qwen4-max} and \texttt{deepseek-v4-pro} as program generators. Codex and Gemini assisted with harness engineering, verification scripts, figures, adversarial auditing, and prose editing. All statistics and figures derive from locked archives verified by the authors (\ap{app:ledger}, \ap{app:extension}, \ap{app:4l}).

\clearpage
\appendix
\onecolumn
\section*{Guide to the evidence}
\begin{center}
\begin{tabular}{@{}lp{.57\textwidth}l@{}}
\toprule
Question & Contents & Section\\\midrule
What is measured? & Accounting lemmas, finite-panel selection theory (Theorem~\ref{thm:select}) and counting rules & \ref{app:math}\\
Which physics? & Domains, equations, fidelity levels and numerical warnings & \ref{app:physics}\\
What may change? & State construction, executable class, prompts and isolation & \ref{app:grammar}\\
What was inherited? & Extraction algorithm, controls, source orders and compute & \ref{app:build}\\
What transferred? & Complete trajectories, fixed rules and matched parents & \ref{app:transfer}\\
What did the tests ask? & Direction conventions, original families and sensitivity & \ref{app:tests}\\
Can selection recover gains? & Panel size, budgets, replay rules, archive variants and four-round online checks & \ref{app:replay}, \ref{app:online4k}\\
What does randomization identify? & Assignment, branch breakdown, exclusions and sensitivity & \ref{app:fork}\\
Which records count? & Run accounting, protocol amendments and audit boundaries & \ref{app:ledger}\\
What exact prompts ran? & Verbatim system instructions, macro contracts and JSON schemas & \ref{app:prompts}\\
Which operators emerged? & Distilled symbolic expressions, AST sizes and builder profiles & \ref{app:catalog}\\
How do failures look in code? & Complete trajectory walkthroughs on NLS, Cahn--Hilliard and Lepton & \ref{app:cases}\\
What does review reject? & Conditional random acceptance, exploratory cross-block checks, task-demeaned GP LOO, and 4N-Offline & \ref{app:extension}\\
When does gating succeed? & Exploratory 4L, probes, 64-block 4L-Confirm, and post-hoc scale-drift ablation & \ref{app:4l}\\
\bottomrule
\end{tabular}
\end{center}
We distinguish a \emph{wave} of source training, a \emph{round} of program generation and a \emph{step} in one program's acquisition trajectory. A request proposes four programs in one round. Evaluating one program requires twelve sequential acquisition steps for each starting design. A block matches methods within a source chain and target task. A paired edit request in the last experiment additionally specifies a model and library. \tab{tab:glossary} summarizes the mathematical notation and study identifiers used throughout the main text and appendices.

\begin{table}[!htbp]
\centering\small
\caption{\textbf{Summary of mathematical notation and archived study stages.} All risk quantities are normalized by the block-level \sch{} baseline on the identical evaluation panel (lower $J$ is better; higher $D,U,Y$ and lower $R$ are better).}
\label{tab:glossary}
\begin{tabular}{@{}lp{.74\textwidth}@{}}
\toprule
Symbol / Stage & Definition and experimental role\\\midrule
$\panel=(X,S)$, $J_{\panel}(\pi)$ & Panel of evaluation points $X$ and four-point initial designs $S$; tail-error risk normalized by \sch{} (Eq.~\eqref{eq:j}).\\
$P$, $W$, $J_0$, $J_t$ & Entering parent program ($J_0=J_{\panel}(P)$), feedback-selected winner $W$, and terminal-panel risk $J_t$ of round-$t$ choice.\\
$\mathcal{C}_t$, $B_t$ & Cumulative valid candidate pool $\{P\}\cup\bigcup_{r=1}^t A_r$ and retrospective pool minimum $B_t=\min_{\pi\in\mathcal{C}_t} J_{\panel}(\pi)$.\\
$D_t$, $R_t$, $U_t$ & Cumulative discovery $J_0-B_t\ge 0$, selection regret $J_t-B_t\ge 0$, and realized gain $J_0-J_t=D_t-R_t$ (Eq.~\eqref{eq:du}).\\
$Y_t$, $\Delta R_t$, $\Delta U_t$ & Marginal round-$t$ pool discovery $B_{t-1}-B_t\ge 0$, regret change $R_t-R_{t-1}$, and deployment change $Y_t-\Delta R_t$ (Eq.~\eqref{eq:marg}).\\
$\mathrm{AH}$, $\mathrm{FG}$, $\Delta U_{\rm verify}$ & Avoided harm $\mathbb{E}[u_--v_-]$, foregone gain $\mathbb{E}[u_+-v_+]$, and net gate gain $\mathrm{AH}-\mathrm{FG}$ vs.\ \textsc{Random-Matched} (Eq.~\eqref{eq:gate}).\\
$\mathcal{F}_0$, $\mathcal{F}_{\lib}$, $I_1\ldots I_4$ & Admissible primitive vs.\ macro-expanded program classes ($\mathcal{F}_{\lib}=\mathcal{F}_0$); wave-$1\ldots 4$ recursive library snapshots (Recursive, denoted \rec{}).\\
4A, 4J-0 & Retired CPU numerical calibrations for the initial 8-task suite (Tasks 0--7) and prospective PDE extension (Tasks 8--9).\\
4B-Fix, 4J-1 & Independent 8-chain, 4-wave source library training runs in Qwen4-Max and DeepSeek-V4-Pro ($384$ requests each).\\
4C, 4D & Six-round Qwen transfer from \sch{} across 10 library arms ($1{,}920$ requests) and offline 240-slot union/path diagnostics.\\
4E, 4F, 4E-Diag+, 4G/4H & Matched-parent transfer in Qwen ($1{,}152$ requests) and DeepSeek ($512$ requests), plus fixed-pool panel and selector replays.\\
4I & Randomized shared-history parent-editing intervention ($P$ vs.\ $W$) on 32 fresh blocks ($448$ requests, 192 request pairs).\\
4J-2 & Cross-model $2\times2$ library transfer across Qwen and DeepSeek on prospective NLS, Cahn--Hilliard, and fresh non-nuclear blocks ($960$ requests).\\
4K-Pilot, 4K & Four-round online multi-parent pilot ($320$ requests, 8 blocks, 5 tracks) and preregistered confirmatory check of two-stage verification and archive crossover ($480$ requests, 20 fresh non-nuclear PDE/ODE blocks, 3 tracks).\\
4L, 4L-Probe & Exploratory 32-block online packing/scheduling run ($576$ requests, $8/32$ active blocks) and two isolated 64-call format probes (\texttt{scope=51,52}; $128$ requests, validating $64/64$ four-item output).\\
4N-Offline, 4L-Confirm & Zero-call out-of-fold selective-update frontier across 4G/4H/4K/4L and preregistered 64-block online confirmation ($1{,}152$ requests, $97.5\%$ valid slots, $63/64$ active blocks, $5/5$ confirmed tests).\\\bottomrule
\end{tabular}
\end{table}

\section{Accounting identities and finite-panel selection theory}\label{app:math}
We separate exact accounting lemmas—which define our evaluation coordinates without distributional assumptions—from stochastic selection theory under finite feedback panels.

\begin{lemma}[Cumulative and marginal discovery--regret accounting]\label{prop:du}
Fix a block and terminal evaluation panel $\panel$ with $\loss_{\panel}(\textup{\sch{}})>0$. For any entering parent $P\in\mathcal{C}_0=\{P\}$ and nested valid candidate pools $\mathcal{C}_0\subseteq\mathcal{C}_1\subseteq\cdots\subseteq\mathcal{C}_T$ with feedback-selected deployed programs $\pi_t\in\mathcal{C}_t$, let $J_0=J_{\panel}(P)$, $J_t=J_{\panel}(\pi_t)$, and $B_t=\min_{\pi\in\mathcal{C}_t}J_{\panel}(\pi)$. Then for every round $t\ge 1$:
\begin{enumerate}
\item $D_t=J_0-B_t\ge 0$, $R_t=J_t-B_t\ge 0$, and $U_t=J_0-J_t=D_t-R_t$;
\item $Y_t=B_{t-1}-B_t\ge 0$ and $\Delta U_t=J_{t-1}-J_t=Y_t-(R_t-R_{t-1})$, which telescopes to $U_T=\sum_{t=1}^T Y_t - R_T$ since $R_0=0$;
\item For any paired contrast $\Delta(\cdot)$ between two arms evaluated on the same entering parent and panel, $\Delta U_t=\Delta D_t-\Delta R_t$, so the vector $(\Delta D_t,\Delta R_t,\Delta U_t)$ has algebraic dimension at most two.
\end{enumerate}
\end{lemma}
\begin{proof}
Because $P\in\mathcal{C}_t$ and $\pi_t\in\mathcal{C}_t$, minimizing over $\mathcal{C}_t$ gives $B_t\le\min(J_0,J_t)$, establishing $D_t\ge 0$ and $R_t\ge 0$. Subtracting $R_t=J_t-B_t$ from $D_t=J_0-B_t$ cancels $B_t$ on the common panel $\panel$ and denominator $\loss_{\panel}(\sch)$, giving $U_t=D_t-R_t$. Monotonicity $\mathcal{C}_{t-1}\subseteq\mathcal{C}_t$ implies $B_t\le B_{t-1}$, hence $Y_t\ge 0$, and subtracting $U_{t-1}=D_{t-1}-R_{t-1}$ from $U_t=D_t-R_t$ gives $\Delta U_t=(D_t-D_{t-1})-(R_t-R_{t-1})=Y_t-\Delta R_t$. Since $\mathcal{C}_0=\{P\}$ has $B_0=J_0$ and $R_0=0$, summing $\Delta U_t$ from $t=1$ to $T$ yields $U_T=D_T-R_T=\sum_{t=1}^T Y_t-R_T$. Linearity of paired differences gives $\Delta U_t=\Delta D_t-\Delta R_t$. While $(J_0-B)-(J_t-B)=J_0-J_t$ cancels any common scalar $B$ algebraically, computing $B_t$ on feedback rather than on $\panel$ breaks the inclusion bound $B_t\le\min(J_0,J_t)$, forfeiting nonnegativity ($D_t\ge 0, R_t\ge 0$), panel commensurability, and the hindsight-regret interpretation.
\end{proof}

\paragraph{Four terms across three disjoint outcome regimes.}
\begin{lemma}[Four-term additive regret decomposition]\label{prop:parts}
Write $z_+=\max(z,0)$. Under the conditions of Lemma~\ref{prop:du}, the three mutually exclusive outcome events $\{U<0\}$, $\{U=0\}$, and $\{U>0\}$ induce the exact four-term additive decomposition
\begin{equation}
 R=(-U)_+ + D\,\mathbf{1}\{U<0\} + D\,\mathbf{1}\{U=0\}
           +(D-U)\,\mathbf{1}\{U>0\},
 \label{eq:parts}
\end{equation}
where each term is nonnegative: under deployment degradation ($U<0$), regret splits into two additive components—direct harm $(-U)_+>0$ below $P$ and forgone discovery $D\mathbf{1}\{U<0\}\ge 0$ above $P$ (both strictly positive whenever $U<0$ and $D>0$); under tie or retention ($U=0$), only missed discovery $D\mathbf{1}\{U=0\}$ is active; and under net gain ($U>0$), only partial-realization shortfall $(D-U)\mathbf{1}\{U>0\}$ is active.
\end{lemma}
\begin{proof}
Because $\{U<0\}$, $\{U=0\}$, and $\{U>0\}$ form a disjoint partition of $\mathbb{R}$, we evaluate Equation~\eqref{eq:parts} on each event using $D\ge 0$ and $R=D-U\ge 0$: if $U<0$, $(-U)_+=-U>0$ and the first two terms sum to $-U+D=D-U=R$ while the last two vanish; if $U=0$, $(-U)_+=0$ and only the third term can be nonzero with value $D=D-0=R$; if $U>0$, $(-U)_+=0$ and only the fourth term can be nonzero with value $D-U=R\ge 0$.
\end{proof}
Equality of scores alone does not establish identity of programs; we retain canonical program identifiers to separate actual parent retention from a distinct challenger tying $J_0$ on $\panel$.

\paragraph{Aggregation.}
Averages include retained programs and blocks with no improving proposal. When $\sum D>0$, $\sum U/\sum D$ measures aggregate realization. It can be negative. A version conditional on $D>0$ discards harmful replacements where no improvement was available. When the denominator vanishes the ratio is undefined. We keep both raw counts $N_D=\#\{D>0\}$ and $N_U=\#\{U>0\}$ because reporting regret alone can reward a search that never finds an improvement. The latter count cannot exceed the former on a common pool.

\paragraph{Local and path regret.}
For a new batch $A_t$, the available local gain is $J_{t-1}-\min(\{J_{t-1}\}\cup\{J(\pi):\pi\in A_t\})$. Compare this minimum with $B_t$, which also includes previously discarded programs. Suppose a first batch has best risk $0.8$ and the incumbent stays at $1$. A second batch with best risk $0.9$ could then improve deployment by $0.1$ with no new record. This constructed example explains how 35 actual changes in \tab{tab:joint} can improve the deployed rule without refreshing the pool. Only the deployed increments telescope. Summing local regrets generally does not give terminal path regret.

\subsection{Finite-panel ranking noise, false replacement and budget allocation}
To formalize why expanding candidate generation can degrade deployment near strong baselines while independent finalist verification recovers gains, consider a pool $\mathcal{C}=\{\pi_0,\pi_1,\ldots,\pi_K\}$ containing fixed entering parent $\pi_0=P$ and $K\ge 1$ valid challengers evaluated on an effective feedback panel of size $m>0$. Write $J(\pi)=J_{\panel}(\pi)$ for terminal risk and suppose the feedback estimator satisfies $\widehat{J}_m(\pi)=J(\pi)+\bar{\xi}_m+\eta_m(\pi)$, where $\bar{\xi}_m$ is any common block-level panel shift (canceling in all pairwise comparisons) and conditioned on the candidate pool $\mathcal{C}$ and true risks $\{J(\pi_k)\}_{k=0}^K$ (evaluated on an independent feedback panel not previously used to adapt $\mathcal{C}$), each marginal error $\eta_m(\pi)$ is conditionally zero-mean ($\mathbb{E}[\eta_m(\pi)\mid\mathcal{C}]=0$) with conditional sub-Gaussian variance proxy $\tau(m)^2=\sigma_0^2/m$ ($\mathbb{E}[\exp(\lambda\eta_m(\pi))\mid\mathcal{C}]\le\exp(\lambda^2\tau(m)^2/2)$ for all $\lambda\in\mathbb{R}$, $\sigma_0>0$; multi-round adaptive reuse of a shared panel can break conditional centering, motivating the independent Stage-2 panel in part~(3)). Because candidates scored on a shared feedback panel can exhibit correlated errors, we distinguish two dependence regimes for pairwise differences $\eta_m(\pi_0)-\eta_m(\pi_k)$: (a)~\emph{general arbitrary correlation}, under which marginal $\tau(m)$-sub-Gaussianity implies sub-Gaussian variance proxy $(2\tau(m))^2=4\tau(m)^2$ (exponent constant $\kappa=8$, scaling constant $c_\kappa=2$), and (b)~\emph{conditional independence across candidates} (conditioned on the candidate pool), under which $\eta_m(\pi_0)-\eta_m(\pi_k)$ has variance proxy $2\tau(m)^2$ (exponent constant $\kappa=4$, scaling constant $c_\kappa=\sqrt{2}$). Greedy feedback selection deploys $\hat{\pi}\in\arg\min_{\pi\in\mathcal{C}}\widehat{J}_m(\pi)$ (breaking ties toward $\pi_0$).

\begin{theorem}[Finite-panel false replacement, regret envelope and generation--verification trade-off]\label{thm:select}
Under the feedback-discrepancy model above, let $\delta_k=J(\pi_k)-J(\pi_0)$ denote challenger $k$'s true terminal deficit relative to $P$, $B=\min_{\pi\in\mathcal{C}}J(\pi)$, $D=J(\pi_0)-B$, $R=J(\hat{\pi})-B$, and $U=D-R$.
\begin{enumerate}
\item \textbf{(Stagnant-pool false replacement, lower-bound monotonicity and homogeneous-deficit corollary.)} In any strictly stagnant pool where no challenger improves on $P$ ($\delta_k>0$ for all $k=1,\ldots,K$, so $D=0$), the false-replacement probability satisfies
\begin{equation}
 \mathbb{P}(U<0)\le\sum_{k=1}^K \exp\!\left(-\frac{\delta_k^2}{\kappa\,\tau(m)^2}\right),
 \qquad
 \kappa=\begin{cases}
  8 & \text{(general arbitrary correlation)},\\
  4 & \text{(conditional independence across candidates)}.
 \end{cases}
 \label{eq:false_upper}
\end{equation}
Conversely, for nested stagnant pools $\mathcal{C}_1\subset\mathcal{C}_2\subset\cdots$ ($\mathcal{C}_K=\{\pi_0,\pi_1,\ldots,\pi_K\}$ with $\delta_k>0$) under independent Gaussian errors $\{\eta_m(\pi_k)\}_{k\ge 0}\stackrel{\mathrm{i.i.d.}}{\sim}\mathcal{N}(0,\tau(m)^2)$, write $\hat{\pi}_K$ and $U_K=J(\pi_0)-J(\hat{\pi}_K)$ for the pool-$\mathcal{C}_K$ deployment outcome. Then the exact false-replacement probability
\begin{equation}
 \mathbb{P}(U_K<0) = 1 - \mathbb{E}_{Z\sim\mathcal{N}(0,1)}\!\left[\prod_{k=1}^K \Phi\!\left(\frac{\delta_k}{\tau(m)}+Z\right)\right]
 \label{eq:false_exact}
\end{equation}
strictly increases in $K$. If $0<\underline{\delta}\le\delta_k\le\bar{\delta}$ for all $k\ge 1$, then
\begin{equation}
 \mathbb{P}(U_K<0) \ge L_{\mathrm{prob}}(K) \coloneqq 1 - \mathbb{E}_{Z\sim\mathcal{N}(0,1)}\!\left[\Phi\!\left(\frac{\bar{\delta}}{\tau(m)}+Z\right)^K\right]
 \ge \frac{1}{2}\!\left(1-\Phi\!\left(\frac{\bar{\delta}}{\tau(m)}\right)^K\right),
 \label{eq:false_rep}
\end{equation}
where $L_{\mathrm{prob}}(K)$ strictly increases in $K$ and converges to $1$ as $K\to\infty$ at fixed $m$ (while the closed-form half-line bound strictly increases to $1/2$), and expected deployment loss satisfies $\mathbb{E}[(-U_K)_+]=-\mathbb{E}[U_K]\ge\underline{\delta}\,L_{\mathrm{prob}}(K)>0$. Under independent Gaussian feedback noise, expanding a nested stagnant candidate pool strictly increases the false-replacement probability and yields a strictly increasing lower bound on expected deployment loss. Under heterogeneous deficits $\delta_k$, actual expected loss $\mathbb{E}[(-U_K)_+]$ need not increase monotonically because a mildly suboptimal new challenger can displace a high-deficit challenger; however, if challengers have homogeneous deficit $\delta_k\equiv\delta>0$ (or, more generally, nondecreasing deficits $\delta_{K+1}\ge\max_{1\le k\le K}\delta_k$), then actual expected deployment loss $\mathbb{E}[(-U_K)_+]$ itself strictly increases with $K$ (with $\mathbb{E}[(-U_K)_+]=\delta\,\mathbb{P}(U_K<0)\to\delta$ in the homogeneous case).
\item \textbf{(Arbitrary-correlation selection-regret envelope and net-loss condition.)} For arbitrary true risks $\{J(\pi_k)\}_{k=0}^K$ (conditioned on the pool) and arbitrary correlation among the marginal $\tau(m)$-sub-Gaussian errors, expected selection regret satisfies the upper envelope
\begin{equation}
 \mathbb{E}[R] \le \tau(m)\sqrt{2\log(K+1)} = \frac{\sigma_0\sqrt{2\log(K+1)}}{\sqrt{m}}.
 \label{eq:regret_bound}
\end{equation}
Expected realized gain $\mathbb{E}[U]=\mathbb{E}[D]-\mathbb{E}[R]$ is strictly negative whenever $\mathbb{E}[D]<\mathbb{E}[R]$, and is guaranteed strictly positive whenever $\mathbb{E}[D]>\sigma_0\sqrt{2\log(K+1)}/\sqrt{m}$ (because~\eqref{eq:regret_bound} is an upper envelope, widening of the right-hand side bounds worst-case regret rather than forcing $\mathbb{E}[R]$ itself to grow monotonically on every pool; in multi-start panels $m=|X||S|$, empirical variance decomposes into start-design and evaluation-point terms $\sigma_{\mathrm{start}}^2/|S|+\sigma_{\mathrm{point}}^2/(|X||S|)$, explaining why increasing starts outperforms increasing points at fixed reads in \tab{tab:panel}).
\item \textbf{(Fixed-budget generation vs.\ two-stage finalist verification.)} Under a single-stage integer evaluation budget $B_{\mathrm{eval}}=(K+1)m$ with $1\le K\le B_{\mathrm{eval}}-1$ ($m=B_{\mathrm{eval}}/(K+1)\ge 1$), the regret envelope in~\eqref{eq:regret_bound} scales as $\sigma_0\sqrt{2(K+1)\log(K+1)/B_{\mathrm{eval}}}$, growing across feasible $K$ whenever pool discovery saturates ($D(K)\le D_{\max}$). By contrast, a two-stage procedure that screens $K$ challengers on $m_1\ge 1$ reads to pick $\tilde{\pi}\in\arg\min_{1\le k\le K}\widehat{J}_{m_1}(\pi_k)$ and compares only $\{\pi_0,\tilde{\pi}\}$ on an independent confirmation panel of size $m_2\ge 1$ (total cost $(K+1)m_1+2m_2$) eliminates the $\sqrt{\log(K+1)}$ multiplicity factor from direct-harm protection: conditional on any Stage-1 selection $\tilde{\pi}$ with $\tilde{\delta}=J(\tilde{\pi})-J(\pi_0)>0$,
\begin{equation}
 \mathbb{P}\big(\widehat{J}_{m_2}(\tilde{\pi})<\widehat{J}_{m_2}(\pi_0)\,\big|\,\tilde{\pi}\big)
 \le \exp\!\left(-\frac{\tilde{\delta}^2 m_2}{\kappa\,\sigma_0^2}\right),
 \qquad
 \mathbb{E}[(-U)_+] \le \frac{c_\kappa\,\sigma_0}{\sqrt{e\,m_2}},
 \label{eq:twostage_bound}
\end{equation}
giving tail denominator $\kappa=8$ and direct-harm bound $2\sigma_0/\sqrt{e\,m_2}$ under general correlation between $\eta_{m_2}(\pi_0)$ and $\eta_{m_2}(\tilde{\pi})$ on the shared confirmation panel, and $\kappa=4$ with $\sqrt{2}\sigma_0/\sqrt{e\,m_2}$ under conditional independence across distinct candidate trajectories. (Total net review utility follows Equation~\eqref{eq:gate}, $\Delta U_{\rm verify}=\mathrm{AH}-\mathrm{FG}$, where Stage-1 screening misses and Stage-2 false rejections determine foregone gain $\mathrm{FG}$.)
\end{enumerate}
\end{theorem}
\begin{proof}
For~(1), $\hat{\pi}\neq\pi_0$ requires $\widehat{J}_m(\pi_k)<\widehat{J}_m(\pi_0)$ for some $k\ge 1$, i.e., $\Delta\eta_k\coloneqq\eta_m(\pi_0)-\eta_m(\pi_k)>\delta_k$. Under general correlation, Cauchy--Schwarz gives $\mathbb{E}[\exp(\lambda\Delta\eta_k)]\le(\mathbb{E}[\exp(2\lambda\eta_m(\pi_0))]\,\mathbb{E}[\exp(-2\lambda\eta_m(\pi_k))])^{1/2}\le\exp(2\lambda^2\tau(m)^2)=\exp(\lambda^2(2\tau(m))^2/2)$, so $\Delta\eta_k$ is $2\tau(m)$-sub-Gaussian and the Chernoff bound yields $\mathbb{P}(\Delta\eta_k>\delta_k)\le\exp(-\delta_k^2/(8\tau(m)^2))$; under conditional independence across candidates, $\mathbb{E}[\exp(\lambda\Delta\eta_k)]=\mathbb{E}[\exp(\lambda\eta_m(\pi_0))]\,\mathbb{E}[\exp(-\lambda\eta_m(\pi_k))]\le\exp(\lambda^2(\sqrt{2}\tau(m))^2/2)$, giving $\mathbb{P}(\Delta\eta_k>\delta_k)\le\exp(-\delta_k^2/(4\tau(m)^2))$. Summing over $k=1,\ldots,K$ proves~\eqref{eq:false_upper}. Under i.i.d.\ $\mathcal{N}(0,\tau^2)$ noise ($\tau=\tau(m)$), continuous distributions exclude ties a.s.; conditioning on $\eta_m(\pi_0)=-\tau Z$ ($Z\sim\mathcal{N}(0,1)$), $\pi_0$ beats all $K$ challengers iff $\eta_m(\pi_k)>-\tau Z-\delta_k$ for all $1\le k\le K$, which by independence has conditional probability $\prod_{k=1}^K(1-\Phi(-\delta_k/\tau-Z))=\prod_{k=1}^K\Phi(\delta_k/\tau+Z)$, proving~\eqref{eq:false_exact}. Since $\Phi(\delta_{K+1}/\tau+Z)\in(0,1)$ for all $Z\in\mathbb{R}$, $\prod_{k=1}^{K+1}\Phi(\delta_k/\tau+Z)<\prod_{k=1}^K\Phi(\delta_k/\tau+Z)$ a.s., so taking expectations proves $\mathbb{P}(U_{K+1}<0)>\mathbb{P}(U_K<0)$. When $\delta_k\le\bar{\delta}$, $\Phi(\delta_k/\tau+Z)\le\Phi(\bar{\delta}/\tau+Z)$ yields the first inequality in~\eqref{eq:false_rep}; since $\Phi(\bar{\delta}/\tau+Z)^K\downarrow 0$ pointwise and is bounded by $1$, bounded convergence gives $L_{\mathrm{prob}}(K)\uparrow 1$, while restricting the expectation of $1-\Phi(\bar{\delta}/\tau+Z)^K\ge 0$ to $\{Z\le 0\}$ (probability $1/2$, where $\Phi(\bar{\delta}/\tau+Z)\le\Phi(\bar{\delta}/\tau)$) gives $\frac{1}{2}(1-\Phi(\bar{\delta}/\tau)^K)\uparrow 1/2$. Because $D=0$ implies $(-U_K)_+=(J(\hat{\pi}_K)-J(\pi_0))\mathbf{1}\{U_K<0\}\ge\underline{\delta}\,\mathbf{1}\{U_K<0\}$, $\mathbb{E}[(-U_K)_+]\ge\underline{\delta}\,\mathbb{P}(U_K<0)\ge\underline{\delta}\,L_{\mathrm{prob}}(K)$. Finally, if $\delta_{K+1}\ge\max_{1\le k\le K}\delta_k$ (which includes homogeneous deficits $\delta_k\equiv\delta>0$), either $\widehat{J}_m(\pi_{K+1})\ge\min_{0\le k\le K}\widehat{J}_m(\pi_k)$, in which case $\hat{\pi}_{K+1}=\hat{\pi}_K$ and $(-U_{K+1})_+=(-U_K)_+$, or $\widehat{J}_m(\pi_{K+1})<\min_{0\le k\le K}\widehat{J}_m(\pi_k)$, in which case $\hat{\pi}_{K+1}=\pi_{K+1}$ and $(-U_{K+1})_+=\delta_{K+1}\ge(-U_K)_+$; moreover, on the positive-probability Gaussian event $\{\widehat{J}_m(\pi_{K+1})<\widehat{J}_m(\pi_0)<\min_{1\le k\le K}\widehat{J}_m(\pi_k)\}$, $(-U_{K+1})_+=\delta_{K+1}>0=(-U_K)_+$, proving $\mathbb{E}[(-U_{K+1})_+]>\mathbb{E}[(-U_K)_+]$.

For~(2), let $\pi^\star\in\arg\min_{\pi\in\mathcal{C}}J(\pi)$ so $J(\pi^\star)=B$. By optimality of $\hat{\pi}$ on $\widehat{J}_m$, $\widehat{J}_m(\hat{\pi})\le\widehat{J}_m(\pi^\star)$, which rearranges to
\[
 R = J(\hat{\pi})-J(\pi^\star) \le \big(\widehat{J}_m(\pi^\star)-J(\pi^\star)-\bar{\xi}_m\big) - \big(\widehat{J}_m(\hat{\pi})-J(\hat{\pi})-\bar{\xi}_m\big)
 = \eta_m(\pi^\star)-\eta_m(\hat{\pi}) \le \eta_m(\pi^\star)+\max_{\pi\in\mathcal{C}}(-\eta_m(\pi)).
\]
Conditioned on $(\mathcal{C},\{J(\pi_k)\})$, $\pi^\star$ is deterministic and conditional centering gives $\mathbb{E}[\eta_m(\pi^\star)\mid\mathcal{C}]=0$, while the conditional sub-Gaussian maximal inequality holds without independence across $\pi\in\mathcal{C}$: $\mathbb{E}[\max_{\pi\in\mathcal{C}}(-\eta_m(\pi))\mid\mathcal{C}]\le\tau(m)\sqrt{2\log(K+1)}$, proving~\eqref{eq:regret_bound} upon taking outer expectations. Taking expectations in Lemma~\ref{prop:du} gives $\mathbb{E}[U]=\mathbb{E}[D]-\mathbb{E}[R]$ and the stated threshold.

For~(3), substituting $m=B_{\mathrm{eval}}/(K+1)$ ($1\le K\le B_{\mathrm{eval}}-1$) into~\eqref{eq:regret_bound} yields $\sigma_0\sqrt{2(K+1)\log(K+1)/B_{\mathrm{eval}}}$. In the two-stage confirmation step, because the confirmation panel of size $m_2$ is independent of the Stage-1 data and hence of $\tilde{\pi}$, conditional on $\tilde{\pi}$ with $\tilde{\delta}=J(\tilde{\pi})-J(\pi_0)>0$, the single difference $\eta_{m_2}(\pi_0)-\eta_{m_2}(\tilde{\pi})$ is $c_\kappa\tau(m_2)$-sub-Gaussian ($c_8=2$ under arbitrary correlation, $c_4=\sqrt{2}$ under conditional independence, $\kappa=2c_\kappa^2$), so $\mathbb{P}(\widehat{J}_{m_2}(\tilde{\pi})<\widehat{J}_{m_2}(\pi_0)\mid\tilde{\pi})=\mathbb{P}(\eta_{m_2}(\pi_0)-\eta_{m_2}(\tilde{\pi})>\tilde{\delta}\mid\tilde{\pi})\le\exp(-\tilde{\delta}^2/(\kappa\tau(m_2)^2))=\exp(-\tilde{\delta}^2 m_2/(\kappa\sigma_0^2))$. Since $(-U)_+=0$ whenever $\tilde{\delta}\le 0$, and for $\tilde{\delta}>0$ we have $\mathbb{E}[(-U)_+\mid\tilde{\pi}]=\tilde{\delta}\,\mathbb{P}(\widehat{J}_{m_2}(\tilde{\pi})<\widehat{J}_{m_2}(\pi_0)\mid\tilde{\pi})\le\tilde{\delta}\exp(-\tilde{\delta}^2 m_2/(\kappa\sigma_0^2))$, maximizing $x\exp(-x^2 m_2/(\kappa\sigma_0^2))$ over $x>0$ at $x^\star=\sqrt{\kappa/2}\,\sigma_0/\sqrt{m_2}=c_\kappa\sigma_0/\sqrt{m_2}$ yields $\mathbb{E}[(-U)_+\mid\tilde{\pi}]\le c_\kappa\sigma_0/\sqrt{e\,m_2}$ uniformly in $K$, and taking expectations over $\tilde{\pi}$ completes the proof.
\end{proof}

\section{Physical domains and numerical fidelity}\label{app:physics}
We map independent Latin hypercube coordinates affinely onto the intervals below \citep{lhs}. Separate calibration draws preceded the initial eight-task suite and the prospective two-PDE extension. At each of 20 parameters per task, two evaluations at each of three fidelity levels agreed bitwise within level. This checks repeatability of the sampled computations, while high and finer levels still differed (\tab{tab:cal}). Calibration cohorts were retired immediately after technical screening, without filtering tasks by privileged headroom. The ten tasks share one experimental-design interface; we make no population claim about ten independent physical families.

\begin{table}[htbp]
\caption{\textbf{Retired calibration cohorts.} Each design experiment used 96 candidate parameters, 30 feedback points, 60 diagnostic points and four starts. Time is observed high-fidelity seconds per point. Discrepancy is the largest reported relative difference between high and finer outputs on the 20-point numerical check. Tasks 8 and 9 were calibrated before the $2\times2$ cross-model extension (which also re-verified fresh draws on tasks 6 and 7 at $<.0001\%$ and $.3383\%$ max discrepancy; median high-versus-finer output discrepancy across tasks 6--9 was $1.1\times10^{-5}\%$, $.074\%$, $.058\%$, and $.212\%$, whereas worst-10\% tail risk remains sensitive to maximum single-point discretization differences up to $.78\%\text{--}.99\%$ absent full finer-grid trajectory rescoring).}
\label{tab:cal}
\centering\small
\begin{tabular}{@{}llrrlrr@{}}
\toprule ID & Task & Seconds & Discrepancy & Best fixed & $J$ & Privileged $J$\\\midrule
0 & Standard nucleosynthesis &1.2635&0.9949\%&ARD-Var&.7974&.6023\\
1 & Growth with drag &.0495&$<.0001\%$&Schedule&1.0000&.8085\\
2 & Viscous Burgers &.0502&.8641\%&ARD-Var&.6827&.5031\\
3 & Allen--Cahn &.0084&.1671\%&Maximin&.7979&.5811\\
4 & Scalar &1.2650&.8730\%&ARD-Var&.7625&.6259\\
5 & Lepton &2.2686&.9318\%&ARD-Var&.6270&.4881\\
6 & Freeze-out &.0641&$<.0001\%$&Hybrid&.8983&.6736\\
7 & KdV--Burgers &.0193&.2466\%&ARD-Var&.9686&.6924\\
8 & Nonlinear Schr\"odinger (NLS) &.0039&.1487\%&ARD-Var&.9462&.5582\\
9 & Cahn--Hilliard &.0075&.7762\%&Hybrid&.9738&.7097\\\bottomrule
\end{tabular}
\end{table}

\begin{figure}[!htbp]
\centering
\includegraphics[width=\textwidth]{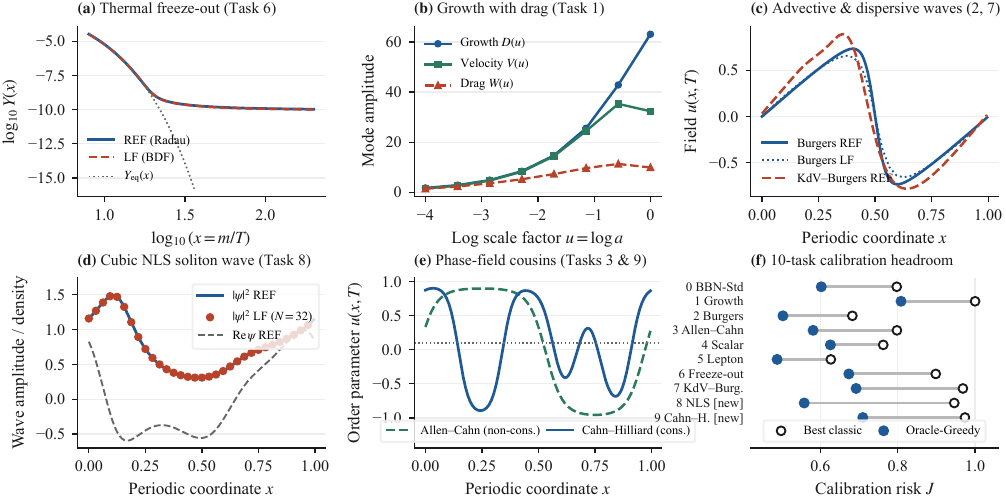}
\caption{\textbf{Ten-task deterministic multifidelity physics testbed and calibration headroom.} Representative trajectories and spatial fields comparing finer reference solves (REF) against low-fidelity surrogates (LF): (a)~thermal freeze-out abundance $Y(x)$ departing equilibrium $Y_{\mathrm{eq}}(x)$ (Task~6); (b)~coupled cosmological growth, velocity, and drag modes across $u=\log a$ (Task~1); (c)~viscous Burgers steepening (Task~2) versus dispersive KdV--Burgers wave structure (Task~7); (d)~prospective cubic NLS complex envelope density $|\psi|^2$ and real part $\mathrm{Re}\,\psi$ (Task~8); (e)~non-conserved Allen--Cahn (Task~3) versus conserved fourth-order Cahn--Hilliard phase separation around $\bar u=0.10$ (Task~9); and (f)~retired 20-point calibration risk $J$ comparing the strongest fixed classical policy (open circles) against privileged one-step Oracle-Greedy (blue circles) across all ten tasks.}
\label{fig:physics_gallery}
\end{figure}

\subsection{Nucleosynthesis}
Tasks 0, 4 and 5 use the same AlterBBN v2.2 implementation \citep{alter}. To make the mapping unambiguous we give the native interface coordinates. Set $\eta=273.3036\,10^{-10}a$ and the nominal neutrino count to $3.044$. In task 0, $a\in[.018,.026]$, the extra radiation parameter is $b\in[-.4,.4]$ and the neutron lifetime is $c\in[876,884]$ seconds. Tasks 4 and 5 use $a\in[.020,.024]$, zero extra radiation in the common initialization and a lifetime of $879.4$ seconds.
In task 4 we call \texttt{Init\_scalarfield} with arguments $(b,T_{\rm init}K_{\rm to\,eV},10^{-3}c,0,d)$ before the parameter structure, with $b\in[.01,.18]$, $c\in[.5,1.7]$ and $d\in[2.8,3.2]$. In task 5 the three degeneracy arguments are $(b,c,c)$ with $b\in[-.1,.1]$ and $c\in[.01,.18]$. Unused degeneracy arguments are zero. We set the error flag to zero, call \texttt{nucl\_single}, and retain output indices $(3,6,5,8)$ in that order. The three numerical modes use \texttt{failsafe} values $0,31,32$. Mode 31 is the operational high-fidelity target. The close relationship between these tasks motivates the two-task analyses that remove both nuclear targets.

\subsection{Reduced cosmological dynamics}
The growth and freeze-out models are simplified numerical tasks. We use BDF with relative tolerance $.002$ at low fidelity and Radau at $10^{-7}$ and $10^{-10}$ at high and finer fidelity. Absolute tolerance is $10^{-3}$ times the relative tolerance. The solver must return success and finite states. We check positivity of the quantities passed to logarithms.

\paragraph{Growth.}
For $\Omega\in[.23,.37]$, $w\in[-1.2,-.8]$, $b\in[.01,.15]$, $q\in[.15,.7]$, let $u=\log a$, $f=[1+(1-\Omega)a^{-3w}/\Omega]^{-1}$, $h=-1.5[1+w(1-f)]$, and $C=b(.1/a)^2(V-W)$. We integrate
\[
 D'=V,\qquad V'=1.5 fD-(2+h)V-C,\qquad W'=-(1+h)W+C/q
\]
from $(D,V,W)=(1,1,0)$ at $u=-4.6$ to $u=0$. The output stacks all three states at eight equally spaced values of $u$ from $-4$ to $0$. A two-step-size local Jacobian check passed at all 20 calibration points. Local sensitivity does not establish global identifiability.

\paragraph{Thermal freeze-out.}
With $x=m/T$, $y=\log Y$, $l\in[9.5,11.2]$, $r\in[.05,.7]$ and $g\in[65,100]$, set
\[
 Y_{\rm eq}(x)=\frac{90 x^2 K_2(x)}{4\pi^4 g},\qquad
 y'=-10^l\sqrt{g}\,(1+6r/x)x^{-2}\left(e^y-Y_{\rm eq}^2e^{-y}\right).
\]
We start at equilibrium at $x=8$ and return $Y$ at $16,22,32,200$. The early transfer run emitted an exponential overflow warning. Stored inputs and outputs were finite. Five warnings on fresh blocks in the edit study and five in the $2\times2$ extension occurred in low-fidelity solves. Rechecking with an analytic Jacobian gave a maximum relative difference of $4.54\,10^{-9}$ for BDF (and $1.39\,10^{-9}$ against high-precision Radau on calibration points) and about $3.85\%$ against tighter Radau at low-fidelity warning points. We preserved the original outputs. Agreement between two low-fidelity implementations cannot rule out discretization bias.

\subsection{Periodic fields}
All fields use a periodic unit interval with $N=32,96,192$ equally spaced points for the three levels. We return the root mean square of the final field, the mean of $g_i=N|u_{i+1}-u_i|$, and the mean of its largest $N/8$ values. These are grid-dependent summaries, including the tail statistic.

\paragraph{Viscous Burgers.}
We solve $u_t=-(u^2/2)_x+\nu u_{xx}$ to time $.32$ from $a\sin(2\pi x)+b\sin(4\pi x)$. The intervals for $(\nu,a,b)$ are $[.015,.035]$, $[.8,1.15]$, $[-.15,.15]$. The flux at states $l,r$ is $(l^2+r^2)/4-\max(|l|,|r|)(r-l)/2$. We use centered diffusion and $\lceil .32[N(a+|b|)+2\nu N^2]/.68\rceil$ steps. Low fidelity uses piecewise constants and Euler stepping. Finer levels use minmod slopes and two-stage explicit trapezoidal integration.

\paragraph{Allen--Cahn.}
For $u_t=\nu u_{xx}+g(u-u^3)$, we evolve $a\sin(2\pi x)+b\cos(4\pi x)$ to $.65$. Parameters $(\nu,g,a,b)$ lie in $[.001,.007]$, $[1.2,3.2]$, $[.28,.68]$, $[-.18,.18]$. All levels use centered diffusion, two-stage explicit trapezoidal integration and $\lceil .65(2\nu N^2+3g)/.65\rceil$ steps.

\paragraph{KdV--Burgers.}
We solve $u_t=-(u^2/2)_x+\nu u_{xx}-d u_{xxx}$ to $.19$ from $a\sin(2\pi x)+b\sin(4\pi x+.4)$. The ranges for $(\nu,d,a,b)$ are $[.018,.045]$, $[.0005,.002]$, $[.65,1.1]$, $[-.18,.18]$. Fourier differentiation uses the linear multiplier $idk^3-\nu k^2$, the nonlinear flux retains $|k|<2\pi N/3$, and integrating-factor fourth-order Runge--Kutta uses 14, 100 or 300 steps. We check mean conservation to $10^{-8}$ for both Burgers systems.

\paragraph{Cubic nonlinear Schr\"odinger (NLS).}
On the same periodic unit interval with $N=32,96,192$, we evolve the complex wave envelope $i\psi_t+\frac{\beta}{2}\psi_{xx}+\gamma|\psi|^2\psi=0$ to time $.22$ from $\psi(x,0)=a(1+b\cos 2\pi x)\exp(i[2\pi x+.35\sin 4\pi x])$, with $(\beta,\gamma,a,b)\in[.008,.028]\times[1.5,4.5]\times[.55,1.05]\times[.10,.45]$. Second-order Strang split-step Fourier integration uses 12, 96 or 288 steps and checks discrete $L^2$ norm conservation $\frac{1}{N}\sum_j|\psi_j|^2$ to $10^{-10}$. With $\rho=|\psi|^2$ and $g_j=N|\psi_{j+1}-\psi_j|$, we return four positive summaries: $\sqrt{\overline{\rho^2}}$, the mean of the largest $N/8$ values of $\rho$, $\bar g$, and the mean of the largest $N/8$ values of $g$.

\paragraph{Conserved Cahn--Hilliard.}
We evolve $u_t=M(u^3-u-\gamma^2 u_{xx})_{xx}$ to $.45$ from $b+a(.7\cos 4\pi x+.5\sin(6\pi x+.3))$, with $(\gamma,M,a,b)\in[.024,.052]\times[.010,.032]\times[.22,.58]\times[-.28,.28]$. Using linear split $\lambda_k=-M(2k^2+\gamma^2 k^4)$ and $2/3$-dealiased nonlinear term $-Mk^2\widehat{(u^3-3u)}$, second-order exponential time-differencing Runge--Kutta (ETDRK2) uses 18, 120 or 360 steps and checks spatial mean conservation $\bar u=b$ to $10^{-10}$. We return $\sqrt{\overline{u^2}}$, $\bar g$, the top-$N/8$ mean of $g$, and discrete Ginzburg--Landau free energy $\frac{1}{N}\sum_j[\frac{1}{4}(1-u_j^2)^2+\frac{\gamma^2}{2}g_j^2]$. Cahn--Hilliard shares the double-well phase-field family with source Allen--Cahn under fourth-order conservation; our three-level calibration verifies numerical consistency on sampled points rather than global convergence order or discrete energy monotonicity across the full domain.

\section{Acquisition programs and information flow}\label{app:grammar}
\subsection{State construction}
Let $X$ be all normalized candidate coordinates, $L$ the matrix of low-fidelity log outputs and $O$ the ordered observed indices. For the length scales, center $X$ and regress standardized $L$ on it by least squares. Floor each standard deviation at $10^{-12}$. For coefficient row $i$ set $s_i=\|\beta_i\|_2+.25$ and $\ell_i=\mathrm{clip}(.45\sqrt{\bar s/s_i},.2,1)$. The length scales remain fixed throughout a block. We use a unit-variance Mat\'ern kernel $K(x,x')=(1+u+u^2/3)e^{-u}$ at $u=\sqrt{5}\|(x-x')/\ell\|_2$. Fixing $\ell_i$ from low-fidelity outputs makes \ard{} ($f_0$) a deterministic non-adaptive LF-ARD space-filling anchor whose acquisition path does not depend on observed residuals $Z$, isolating generated acquisition code from per-step kernel-refitting confounders.
With observed log residual matrix $Z$, define
\[
 M=(K_{OO}+10^{-6}I)^{-1},\quad A=MZ,\quad
 \mu(x)=K_{xO}A,\quad v(x)=\max(0,1-K_{xO}M K_{Ox}).
\]
Predictions on evaluation points add the fitted residual to their low-fidelity log outputs. The alternate mean $\widetilde\mu$ uses $1.7\ell$ and a separate fit. For $w_i(x)=\exp(-\|x-X_i\|^2/.09)$ let $h_i=w_i/\sum_{j\in O} w_j$. The features in \tab{tab:features} are computed before each acquisition. The first nine use average ranks over remaining rows, shifted down by $.5$ and divided by the row count.

\begin{table}[htbp]
\caption{\textbf{Twelve state columns.} Maxima over outputs use absolute values. For the gradient we take a Euclidean norm over parameter dimensions before maximizing across outputs. The final three entries are constant across candidates at a step.}
\label{tab:features}
\centering\small
\begin{tabular}{@{}rll@{}}
\toprule Index & Meaning & Before ranking or broadcast\\\midrule
0 & Uncertainty & $\sqrt{v(x)}$\\
1 & Estimated discrepancy & $\|\mu(x)\|_\infty$\\
2 & Gradient $g(x)$ & $\max_j\|\nabla\mu_j(x)\|_2$\\
3 & Nearest observation & $\min_{i\in O}\|x-X_i\|_2$\\
4 & Coverage $c(x)$ & $(.1+\sum_{i\in O}w_i)^{-1}$\\
5 & Disagreement & $\|\mu(x)-\widetilde\mu(x)\|_\infty$\\
6 & Curvature & $\max_j|\nabla^2\mu_j(x)|$ (Laplacian)\\
7 & Error priority & $\sqrt{v(x)}\sum_{i\in O}h_i\|A_{i:}/M_{ii}\|_\infty$\\
8 & Gain proxy & $v(x)c(x)(1+g(x)/\max(10^{-16},\max_{X}g))$\\
9 & Progress & $n/16$\\
10 & Typical observed discrepancy & $\mathrm{median}_{i\in O}\|Z_{i:}\|_\infty$\\
11 & Largest observed discrepancy & $\max_{i\in O}\|Z_{i:}\|_\infty$\\\bottomrule
\end{tabular}
\end{table}

Let $f_j$ denote column $j$ after transformation. \ard{}, Maximin and ErrorRank maximize $f_0$, $f_3$ and $f_7$, respectively. Hybrid maximizes $f_0+f_2+f_3$. \sch{} maximizes $(1-t)f_8+tf_7$ with $t=(n-4)/11$. The highest score wins, breaking ties by the first remaining index. Each program observes the same type of state regardless of parameter dimension and number of physical channels. Transfer to a different dimension needs no change to this signature.

\subsection{What the macro equivalence means}
The model supplies a function with the signature \texttt{score(features: np.ndarray) -> np.ndarray} and a single return expression. The interpreter supports arithmetic, unary minus, absolute value, hyperbolic tangent, square root, square, minimum and maximum. Constants have magnitude at most $10^4$. The prompt advertises a subset of these operations. The parser accepts whole columns and scalar access at row zero for the three broadcast features. Only a finite vector matching the remaining candidate count can participate. Malformed or invalid slots stay empty. If all four fail, the incumbent survives.

\begin{proposition}[Inline macro executable expressivity parity]\label{prop:parity}
Let $\mathcal{G}_0$ be the primitive acquisition grammar over Table~\ref{tab:features} subject to canonical verification bounds $B_{\mathrm{char}}=512$ ASCII characters, $B_{\mathrm{node}}=256$ AST nodes, expression depth $B_{\mathrm{depth}}<24$, constant bound $|c|\le 10^4$, and finite candidate-length vector output. For any operator library $\lib=(\texttt{op0},\ldots,\texttt{op}_{k-1})$ ($k\le 3$) of valid expressions over $\mathcal{G}_0$, let $\mathrm{Expand}_{\lib}$ substitute each macro identifier inline by its parenthesized primitive AST and apply the identical canonical verifier to $\mathrm{Expand}_{\lib}(p)$. Then the induced executable function classes satisfy $\mathcal{F}_{\lib}=\mathcal{F}_0$.
\end{proposition}
\begin{proof}
If $f\in\mathcal{F}_{\lib}$, there exists a macro-referencing source $p$ such that $q=\mathrm{Expand}_{\lib}(p)$ passes the primitive AST whitelist, length, node, depth, and finiteness checks; since evaluation executes the expanded AST $q\in\mathcal{G}_0$, $f$ is realized by $q\in\mathcal{F}_0$, giving $\mathcal{F}_{\lib}\subseteq\mathcal{F}_0$. Conversely, any valid primitive source $q\in\mathcal{G}_0$ contains zero macro tokens (`op0`--`op2`), so $\mathrm{Expand}_{\lib}(q)=q$ satisfies the identical bounds unchanged under the macro interface, yielding $\mathcal{F}_0\subseteq\mathcal{F}_{\lib}$.
\end{proof}
Proposition~\ref{prop:parity} guarantees admissibility parity so that differences between \rec{}, \flatlib{}, \reset{}, and \base{} cannot stem from privileged solver primitives or larger effective AST budgets; however, macros substantially alter token length and the conditional proposal distribution $\mathbb{P}_\theta(p\mid \lib,\text{history})$. Across locked runs, post-expansion 256-node truncation occurred rarely rather than starving macro execution: valid-slot compliance reached $764/768$ ($99.5\%$, mean $156.8$ expanded nodes) for \rec{} in 4C and $760/768$ ($99.0\%$, mean $114.8$, 90th percentile $165.0$, max admitted $216$) for \texttt{Q-Rec} and $767/768$ ($99.9\%$, mean $100.3$, max admitted $251$) for \texttt{DS-Rec} in 4J-2, with exactly $3/1{,}536$ ($0.20\%$) raw recursive proposals exceeding 256 expanded nodes ($258$ in \texttt{DS-Rec} track 34 slot 1; $300$ and $286$ in \texttt{Q-Rec} track 522 slots 0 and 3; \texttt{AST\_4J2\_AUDIT.csv}, \texttt{AST\_4J2\_REJECTED\_OVER256.csv}), isolating search-prior guidance from multi-function description-length compression. Full verbatim prompt templates and schemas appear in \ap{app:prompts}.

\paragraph{Prompt and response.}
The following excerpt reproduces the common acquisition instruction in the matched-parent experiments. Line breaks have been reflowed. The model also receives the permitted operations, bounds, history and library when present.
\begin{quote}\small\ttfamily
Design four different vector scores to minimize the relative tail error (mean worst 10\%) of a surrogate with 4 to 16 sampled pairs. Each trial uses 30 feedback points and 4 starts. Lower feedback is better, Schedule=1. The candidate of maximum score is sampled at each step. Improve the given parent. Its feedback is relative to Schedule. History is empty initially. When present it contains the last four [source,feedback] pairs. Null means invalid. Return ONLY a JSON array of four complete Python function strings.
\end{quote}
The paired intervention appends a pointer instruction, reproduced in \ap{app:fork}. A model cannot request high-fidelity labels through the generated expression. A trusted process computes the policy path internally. For cached transfer runs the search worker receives scores before terminal data become available to the scoring process. A collection lock binds the request and program records. The procedural separation prevents a search decision from using a terminal label through the scoring interface. It does not undo knowledge of earlier study-level results during subsequent experiment design.

\section{Construction of the source libraries}\label{app:build}
\paragraph{Wave design.}
We use all cyclic shifts of the forward and reversed task sequence (\tab{tab:waves}). The training Latin hypercube for chain $c$ and task $d$ uses seed $714127+100c+d$, with 650 rows split into 500 candidate points, 30 feedback points and 120 library-scoring points. The first sixteen indices of a random permutation with seed vector $(70407,c,d)$ give four starts of four points. The last two parameter sets are disjoint but use the same designs. A transferred operator has no access to either point set. At each wave we initialize the program to \sch{}, retain the incumbent's unexpanded source across the six rounds and rank replacements using the feedback panel. We generate a second stream without macros for the pooled and reset controls.

\begin{table}[htbp]
\centering
\caption{\textbf{Eight source chains.} Task indices follow \tab{tab:cal}. Valid counts cover all four waves, 96 slots per chain in the recursive stream. Use counts valid slots with an explicit macro, Parent counts post-selection rounds with a macro-bearing parent, and Swap counts changes to one. The final four columns give maximum expression lineage depth in each library.}
\label{tab:waves}
\begin{tabular}{@{}rlrrrrrrrr@{}}
\toprule Chain & Order & Valid & Use & Parent & Swap & $w=1$ & $w=2$ & $w=3$ & $w=4$\\\midrule
0 & 0123 & 93 & 69 & 18 & 11 & 1 & 1 & 1 & 2\\
1 & 1230 & 96 & 70 & 18 & 10 & 1 & 2 & 2 & 2\\
2 & 2301 & 96 & 72 & 18 & 6 & 1 & 1 & 1 & 2\\
3 & 3012 & 96 & 72 & 18 & 3 & 1 & 2 & 2 & 1\\
4 & 3210 & 96 & 69 & 18 & 12 & 1 & 2 & 2 & 2\\
5 & 2103 & 96 & 47 & 12 & 4 & 1 & 2 & 2 & 2\\
6 & 1032 & 96 & 56 & 10 & 5 & 1 & 2 & 1 & 1\\
7 & 0321 & 96 & 72 & 17 & 9 & 1 & 2 & 2 & 2\\

\bottomrule
\end{tabular}
\end{table}

\paragraph{Pilot and revision.}
The initial source run produced no explicit macro calls in 576 eligible slots. The next version explicitly listed the macro names in the allowed vocabulary and raised the single-operator limit from 64 to 104 nodes and from 120 to 180 characters. It added joint triple constraints, a redundancy filter and reciprocal extraction. The complete program limits stayed fixed. Both generation streams were rerun with the revised instruction. The two interventions changed together, so the before--after difference cannot isolate either one. The pilot informed the interface and is excluded from transfer inference.

\paragraph{Extraction and filtering.}
Within each source trajectory take valid proposals from the best half by feedback, including boundary ties and surviving parents. Extract non-root arithmetic and function subtrees. Include reciprocal expressions formed from division denominators. Preserve the identity of references before expanding them. Previous operators are also candidates. Require 7 to 104 nodes per expression. Nine synthetic probe matrices have 36 rows and 12 columns each (seed 3345). The first has tied rank columns. The remaining eight supply concatenated, centered output ranks normalized to unit length. At least six probes must vary by more than $10^{-10}$ within the panel. Exclude near-aliases of a single rank feature at absolute inner product $\geq .98$. A single-parent wrapper of essentially identical positive ordering (inner product $>.9999$) is ineligible.

We order candidates by inherited status, frequency, best source rank and lexical order. We remove repeated rank vectors after rounding to ten decimals. A triple must use at most 220 nodes and 420 characters in total and have pairwise absolute rank inner products below $.95$. If there are too few triples, widen the feedback prefix to $75\%$ and then all valid programs. Exhaust the distinct triples if necessary. An empty feasible set preserves the previous library, initially empty. This rule prevents silent resampling of the program generator.

\paragraph{Search budget and objective.}
For each sequential library we screen at most 24 single operators and score at most 16 triples per wave. Rank single operators by worst task risk for the main objective. Prioritize triples within the first ten ranks, then widen by the worst member's rank with seeded tie ordering. A single member uses its raw score. Two or three members vote by the mean of their within-state ranks. The task risk $r_d$ in Equation~\eqref{eq:lib} averages all three singleton scores, all three pairs and the full triple, normalized by the source task's own meta-panel schedule. Equation~\eqref{eq:lib} uses the prefix of tasks seen by the chain. We report actual evaluations in \tab{tab:work}. Single evaluations are reused when scoring triples.

\begin{table}[htbp]
\caption{\textbf{Library work across eight chains.} Singles and triples count screened items. The next two columns weight each by the number of source tasks at that wave. Logical evaluations count task--policy scores before memoization, including the four multi-member subsets per scored triple. MDL selects by syntax without scoring the triple on tasks.}
\label{tab:work}\centering\small
\begin{tabular}{@{}lrrrrr@{}}
\toprule Method & Singles & Triples & Singles $\times$ tasks & Triples $\times$ tasks & Logical evaluations\\\midrule
Depth1 & 292 & 420 & 670 & 1027 & 4778\\
ERM & 395 & 475 & 956 & 1163 & 5608\\
Flat & 330 & 512 & 1320 & 2048 & 9512\\
Flat60 & 330 & 320 & 1320 & 1280 & 6440\\
MDL & 0 & 8 & 0 & 32 & 0\\
Recursive & 383 & 475 & 914 & 1163 & 5566\\
Redistill & 257 & 512 & 1028 & 2048 & 9220\\
Redistill60 & 257 & 320 & 1028 & 1280 & 6148\\
Reset & 430 & 512 & 1095 & 1280 & 6215\\

\bottomrule
\end{tabular}
\end{table}

\paragraph{Library variants.}
Frozen uses the first recursive library. Example shows the same final expressions in the same order as anonymous examples, permits all primitive operations including scalar features and removes callable macros. ERM replaces the worst-task objective and penalties with mean subset risk. Depth-1 permits inheritance but rejects new compositions referring to old macros. Both use the recorded recursive source stream, so the intervention changes distillation without regenerating the source trajectories. Redistill processes the combined recursive stream at the end. Flat uses the combined unconditioned stream. Each pooled procedure screens at most 96 singles and scores up to 64 triples over all four tasks. Flat60 and Redistill60 use caps of 60 and 40 for offline cost checks and have no additional transfer arm. MDL uses the recursive stream to maximize a compression score $\sum_u[f_u(a_u-2)-a_u]$, with $a_u$ nodes and $f_u$ occurrences after discounting nested appearances in larger selected operators. It is a compression control inspired by library learning, not a reimplementation of DreamCoder.

\begin{figure}[!htbp]
\centering
\includegraphics[width=\textwidth]{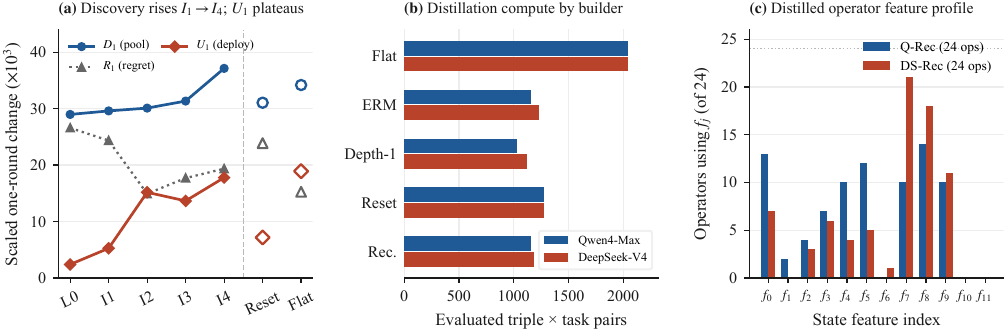}
\caption{\textbf{Multi-wave discovery progression, distillation workload, and operator feature profiles.} (a)~Matched-parent single-round Qwen transfer across recursive wave snapshots ($L_0\to I_1\to I_2\to I_3\to I_4$, 16 starts) alongside \reset{} and \flatlib{}: candidate-pool discovery $D_1$ rises monotonically across waves while realized deployment $U_1$ plateaus due to selection regret $R_1$. (b)~Evaluated triple$\times$task pairs across eight chains in independent Qwen4-Max (4B-Fix) and DeepSeek-V4-Pro (4J-1) source builds (\tab{tab:work}). (c)~Number of distinct operators (out of 24 final recursive macros: $8\text{ chains}\times 3\text{ macros}$) referencing each state column $f_0\ldots f_{11}$ in Qwen4-Max and DeepSeek-V4-Pro (\ap{app:catalog}).}
\label{fig:library_evolution}
\end{figure}

\paragraph{Lineage.}
We track a previously defined expression as direct inheritance. A new expression referring to one named parent is a mutation, and a reference to two or more distinct parents is a recombination. A primitive expression with no explicit ancestry is novel under this token-based convention. Losing an expression from the next library counts as extinction. We cannot infer ancestry when a model silently copies an expanded expression. All eight final recursive libraries differed from both their pooled and reset counterparts. Seven differed from their depth-restricted counterparts. Six chains met the early inheritance and subsequent reuse or retention condition, with 162 later program calls in the source logs. An operator first entering the last library cannot qualify on that basis alone. Final depth and earlier inheritance answer different questions (Algorithm~\ref{alg:distill}, \fig{fig:library_evolution}).

\begin{algorithm}[!htb]
\caption{Multi-wave source library distillation with progressive prefix fallback}\label{alg:distill}
\begin{algorithmic}[1]
\REQUIRE Source chain $c$ with balanced 4-task order $(d_1,d_2,d_3,d_4)$, initial library $\lib_0=\varnothing$, 9 synthetic $36\times 12$ probe matrices.
\FOR{wave $w=1,2,3,4$ on source task $d_w$}
\STATE Initialize incumbent $P_0\leftarrow\sch{}$ and run 6 feedback rounds (24 slots) conditioned on $\lib_{w-1}$ on the 500-point candidate pool and $30\times 4$ feedback panel.
\FOR{feedback prefix threshold $\tau\in\{50\%, 75\%, 100\%\}$ (including boundary ties and surviving parents)}
\STATE Extract non-root arithmetic/function subtrees and division reciprocals with $7\le\text{nodes}\le 104$ and $\le 180$ chars (after inline expansion), adjoining $\lib_{w-1}$.
\STATE Filter expressions requiring variation $>10^{-10}$ on $\ge 6/9$ probes, single-column correlation $<0.98$, single-parent wrapper inner product $\le 0.9999$, and deduplicate 10-decimal probe rank vectors.
\STATE Screen up to 24 prioritized singletons on the 120-point meta-panels of visited tasks $\{d_1,\ldots,d_w\}$ and form feasible triples ($\le 220$ total nodes, $\le 420$ chars, pairwise probe rank correlation $<0.95$).
\IF{at least 16 distinct feasible triples exist (or $\tau=100\%$)}
\STATE \textbf{break}
\ENDIF
\ENDFOR
\IF{no feasible triple exists}
\STATE $\lib_w\leftarrow\lib_{w-1}$ \COMMENT{Fallback preserves previous snapshot without resampling}
\ELSE
\STATE Score up to 16 prioritized triples across $\{d_1,\ldots,d_w\}$ using all 7 nonempty rank-voting subsets and set $\lib_w$ to minimize Equation~\eqref{eq:lib}.
\ENDIF
\ENDFOR
\end{algorithmic}
\end{algorithm}

\paragraph{Independent DeepSeek source construction.}
For the $2\times2$ cross-model extension, DeepSeek-V4-Pro independently executed the identical eight-chain, four-wave source protocol on fresh disjoint parameter draws (seed $2714127+100c+d$, start permutation seed $(270407,c,d)$; \tab{tab:waves_ds}). Across 1,536 total source slots, 1,504 were valid ($97.92\%$): 753 of 768 in the recursive stream and 751 of 768 in the unconditioned stream. In waves 2--4, 494 of 563 valid recursive proposals ($87.74\%$) explicitly invoked \texttt{op0}--\texttt{op2}. All eight chains produced final recursive libraries distinct from both their pooled \flatlib{} and sequential \reset{} counterparts, all eight selected macro-bearing winners in waves 2--4, and all eight minted higher-order depth~$\geq 2$ operators (22 mutations and 5 multi-parent recombinations across waves, generating 300 later-wave program calls and surviving to wave~4 in six of eight chains). DeepSeek screened $1{,}065/1{,}524/1{,}167$ single--task and $1{,}185/2{,}048/1{,}280$ triple--task evaluations ($5{,}805/9{,}716/6{,}287$ logical subset scores) for \rec{}, \flatlib{} and \reset{}, respectively.

\begin{table}[htbp]
\centering\small
\caption{\textbf{Eight independent DeepSeek source chains (4J-1).} Columns match \tab{tab:waves}. All eight chains invoked inherited macros in waves 2--4 and achieved depth $\geq 2$ operator lineage.}
\label{tab:waves_ds}
\begin{tabular}{@{}rlrrrrrrrr@{}}
\toprule Chain & Order & Valid & Use & Parent & Swap & $w=1$ & $w=2$ & $w=3$ & $w=4$\\\midrule
0 & 0123 & 96 & 59 & 10 & 3 & 1 & 2 & 2 & 3\\
1 & 1230 & 96 & 56 & 10 & 5 & 1 & 1 & 2 & 1\\
2 & 2301 & 95 & 54 & 5 & 2 & 1 & 1 & 2 & 2\\
3 & 3012 & 91 & 59 & 15 & 7 & 1 & 2 & 2 & 2\\
4 & 3210 & 96 & 71 & 18 & 11 & 1 & 2 & 3 & 3\\
5 & 2103 & 96 & 68 & 12 & 5 & 1 & 1 & 2 & 2\\
6 & 1032 & 92 & 67 & 16 & 8 & 1 & 2 & 3 & 3\\
7 & 0321 & 91 & 60 & 16 & 4 & 1 & 2 & 2 & 3\\

\bottomrule
\end{tabular}
\end{table}

\section{Transfer results and complementary diagnostics}\label{app:transfer}
\subsection{Six-round generation}
Each chain--task block has a 530-row Latin hypercube (seed $809133+100c+d$). The first 500 rows form the available pool and the last 30 supply feedback. We sample sixteen distinct indices without replacement (seed vector $(832202,c,d)$), forming four initial designs. Twelve further designs draw 48 indices from the remainder using $(494112,c,d)$. A separate 360-row draw with seed $975123+100c+d$ provides 300 evaluation and 60 diagnostic points. The original evaluation uses all sixteen starts. The later disjoint evaluation uses starts 8 through 15, indexed from zero. Evaluating two policies may still lead them to acquire some of the same candidate points.

\begin{figure}[!htbp]
\centering
\includegraphics[width=\textwidth]{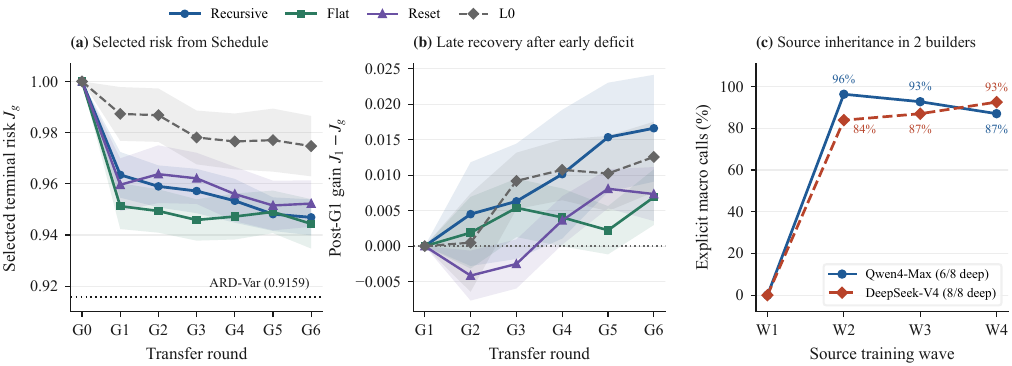}
\caption{\textbf{Multi-wave operator inheritance and six-round transfer dynamics.} (a)~Mean selected terminal risk $J_g$ across transfer rounds from \sch{} on 16 evaluation starts, alongside no-library \base{} and the fixed classical anchor \ard{} (dotted). (b)~Post-round-one improvement ($J_1-J_g$), with shaded bands spanning one standard error across eight source-chain means; \rec{} gains more after G1 primarily by recovering from an early deficit. (c)~Explicit macro invocation rate across the four source-training waves in independent Qwen4-Max ($92.0\%$ in waves 2--4, $6/8$ deep chains) and DeepSeek-V4-Pro ($87.7\%$, $8/8$ deep chains) builders.}
\label{fig:curves}
\end{figure}

\fig{fig:curves} and \tab{tab:allc} show the full set of six-round searches. Area is $(J_0/2+\sum_{g=1}^5 J_g+J_6/2)/6$. The early and late columns are $J_0-J_1$ and $J_1-J_6$. The final pool includes the initial program. Local regret compares only the incoming parent and the current batch. \tab{tab:bytask} gives task-specific risk, including the reference policies.

\begin{table}[htbp]
\caption{\textbf{All six-round arms.} Each row has 32 trajectories and 768 available program slots. Local denotes mean one-round regret.}
\label{tab:allc}\centering\small
\begin{tabular}{@{}lrrrrrrrr@{}}
\toprule Library & $J_6$ & Area & Early & Late & $B_6$ & $R_6$ & Local & Valid\\\midrule
L0 & .97474 & .98221 & .01268 & .01257 & .93207 & .04267 & .01989 & 768\\
Recursive & .94691 & .95913 & .03648 & .01661 & .92557 & .02134 & .01359 & 764\\
Flat & .94439 & .95251 & .04871 & .00690 & .91422 & .03017 & .01575 & 766\\
Frozen & .95768 & .96416 & .03460 & .00772 & .92437 & .03331 & .01779 & 759\\
Example & .96394 & .96875 & .02980 & .00627 & .92239 & .04155 & .02016 & 767\\
ERM & .94163 & .94763 & .05840 & -.00004 & .91139 & .03024 & .01276 & 758\\
MDL & .95477 & .96044 & .04190 & .00333 & .92675 & .02802 & .01411 & 768\\
Reset & .95230 & .96155 & .04036 & .00734 & .91993 & .03237 & .01574 & 753\\
Redistill & .94859 & .95410 & .04288 & .00853 & .92327 & .02532 & .01330 & 760\\
Depth-1 & .95105 & .95710 & .03629 & .01266 & .91550 & .03555 & .01669 & 756\\

\bottomrule
\end{tabular}
\end{table}
\begin{table}[htbp]
\caption{\textbf{Evaluation risk by task.} Each task column averages eight chains. The first six rows are fixed or privileged reference procedures. Generated rows report final selected risk. Oracle-Greedy minimizes immediate error on a separate diagnostic panel.}
\label{tab:bytask}\centering\small
\begin{tabular}{@{}lrrrrr@{}}
\toprule Procedure & Scalar & Lepton & Freeze-out & KdV--Burgers & Mean\\\midrule
ARD-Var & .80442 & .89211 & .98479 & .98224 & .91589\\
ErrorRank & 1.05112 & 1.06458 & 1.00196 & 1.01894 & 1.03415\\
Hybrid & .87677 & .82838 & 1.00282 & 1.03594 & .93598\\
Maximin & .85253 & .87588 & .99960 & .97695 & .92624\\
Oracle-Greedy & .96213 & .98691 & .93722 & .87351 & .93994\\
Schedule & 1.00000 & 1.00000 & 1.00000 & 1.00000 & 1.00000\\
Depth-1 & .88661 & .91830 & .98562 & 1.01368 & .95105\\
ERM & .87330 & .90332 & .99016 & .99976 & .94163\\
Example & .92198 & .95264 & .98223 & .99889 & .96394\\
Flat & .87478 & .92339 & .99226 & .98712 & .94439\\
Frozen & .89648 & .94388 & .99285 & .99752 & .95768\\
L0 & .93875 & .98407 & .98064 & .99552 & .97474\\
MDL & .91779 & .92853 & .99071 & .98204 & .95477\\
Recursive & .90680 & .88907 & .98481 & 1.00697 & .94691\\
Redistill & .88367 & .92533 & .98961 & .99575 & .94859\\
Reset & .90556 & .91166 & .98632 & 1.00565 & .95230\\

\bottomrule
\end{tabular}
\end{table}

\paragraph{Why a privileged greedy rule can lose.}
At every step Oracle-Greedy accesses all remaining high-fidelity candidate outputs and chooses the one that minimizes the mean of the six largest errors on 60 diagnostic points after one update. It optimizes a one-step objective on different points from terminal scoring. It can therefore lose to a nonprivileged rule on the final panel. In an offline check, direct GP refits and the rank-one update agreed within $4.01\,10^{-14}$ over 18,432 comparisons, including both ends of the candidate list and the diagnostic winner, with possible repeated indices. Replaying 7,619 valid programs gave a maximum absolute difference in terminal risk of $4.22\,10^{-15}$.

\paragraph{Retrospective discovery.}
The union comparison samples 24 of 240 slots without replacement 2,000 times per block, leaves invalid slots ineligible and retains \sch{}. Against the best of \ard{}, Maximin and Hybrid chosen separately in hindsight for each block (mean $0.89287$), the full union wins 22 of 32 comparisons. The resampled pool wins $48.04\%$ on average and intact arms win $34.06\%$. This analysis uses terminal outcomes for comparison only. It cannot choose the best program or best baseline during search.

\paragraph{Where the late gain came from.}
In rounds two through six the frequency of new pool records was $0.21875$ for \rec{} and $0.28125$ for \flatlib{}. Mean local discovery was $0.01454$ and $0.01686$, local regret $0.01122$ and $0.01548$, and local net gain $0.00332$ and $0.00138$. The drop in path regret from G1 to G6 was $0.00407$ for \rec{} and $-0.01308$ for \flatlib{}. The initial regret difference of $0.00831$ accounts arithmetically for about $48.5\%$ of that contrast. Conditioning on an incoming parent already affected by the method would change the interpretation of a comparison.

\begin{figure}[!htbp]
\centering
\includegraphics[width=\textwidth]{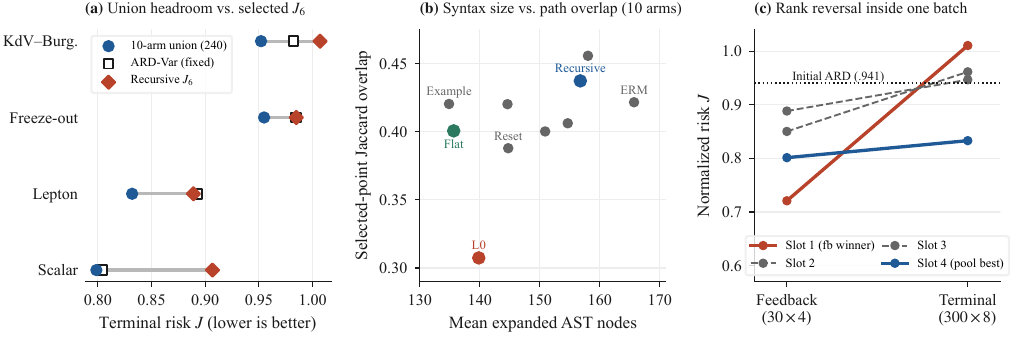}
\caption{\textbf{Retrospective candidate-union headroom, structural-behavioral coupling, and within-batch rank reversal.} (a)~Terminal risk $J$ across the four initial transfer tasks comparing the retrospective 10-arm candidate union (240 slots per block, blue circles), fixed classical \ard{} (open squares), and six-round selected \rec{} ($J_6$, red diamonds). (b)~Mean expanded syntax-tree nodes versus pairwise selected-point Jaccard overlap across the ten six-round arms; natural identical-library pairs span $0.152$ in overlap difference, exceeding the \rec{}--\flatlib{} gap ($0.037$). (c)~Feedback ($30\times 4$) versus disjoint terminal ($300\times 8$) normalized risk for all four second-round proposals in the worked Lepton batch (\tab{tab:worked}), showing how feedback winner Slot~1 degrades above initial \ard{} while unselected Slot~4 achieves the pool optimum.}
\label{fig:acquisition_behavior}
\end{figure}

\paragraph{Behavioral diagnostics.}
We compare the twelve new acquisition indices across candidates on each start. Identical sequences at all sixteen starts define an exact path repeat. The share of new paths relative to earlier generations was $.9322$ for \rec{} and $.9479$ for \flatlib{}. We also evaluated candidate ranks on common states and computed $\exp(-\sum_i p_i\log p_i)$ for the normalized spectrum $p$ of the Gram matrix of centered rankings. The resulting effective ranks were $1.0665$ and $1.0919$. On Scalar, 187 of 191 valid recursive programs referenced uncertainty, compared with 174 of 192 pooled programs. Mean Jaccard overlap with the pure uncertainty rule was only $.1244$ and $.1479$. Access to the feature therefore coexists with very different acquisition paths. These statistics do not establish a causal effect of feature coupling (\fig{fig:acquisition_behavior}).

\subsection{Matched parents}
The Qwen design has $9\times8\times4\times3=864$ trajectories. The DeepSeek design has $4\times8\times4\times3=384$. Only the third parent, \ard{}, receives a second batch. Both use the earlier parameter blocks. \tab{tab:alle} retains the original nine-arm first-round analysis. \tab{tab:parents} puts both models on the common eight-start panel and \tab{tab:split} decomposes the two-round result. Rounding follows aggregation on full-precision scores.

\begin{table}[htbp]
\centering\small
\caption{\textbf{First round on all three parents.} Original Qwen analysis with sixteen starts. Discovery, regret and realized gain average 96 matched instances per row. Counts give opportunities, actual gains and harmful outcomes. The last two columns count valid and macro-using slots out of 384.}
\label{tab:alle}
\begin{tabular}{@{}lrrrrrrrr@{}}
\toprule Library & $D_1$ & $R_1$ & $U_1$ & $N_D$ & $N_U$ & Harm & Valid & Use\\\midrule
Depth-1 & .03902 & .02510 & .01392 & 71 & 46 & 29 & 384 & 312\\
Flat & .03418 & .01526 & .01892 & 71 & 50 & 24 & 384 & 308\\
I1 & .02959 & .02434 & .00525 & 63 & 40 & 32 & 384 & 305\\
I2 & .03009 & .01492 & .01517 & 63 & 52 & 23 & 383 & 299\\
I3 & .03134 & .01769 & .01365 & 61 & 46 & 31 & 384 & 299\\
I4 & .03713 & .01936 & .01777 & 67 & 50 & 28 & 384 & 312\\
L0 & .02897 & .02658 & .00239 & 73 & 51 & 27 & 384 & 0\\
Reset & .03105 & .02388 & .00717 & 65 & 49 & 25 & 383 & 319\\
V-Lib & .03538 & .02316 & .01222 & 64 & 42 & 29 & 384 & 325\\

\bottomrule
\end{tabular}
\end{table}
\paragraph{Exploratory source ranking.}
V-Lib reranks previously evaluated final-wave triples using source logs alone. A leave-one-chain-out model predicts positive feedback improvement, controlling for parent feedback, round, wave, task and operator exposure. A second ridge model predicts residuals from expression structure and feature usage. Predictions and column entropy receive rank weights $.8$ and $.2$. There were 66 exposure units and out-of-fold rank correlation was $.157$. Six of eight libraries changed. This exercise did not regenerate earlier source waves or establish the causal contribution of an operator.

\begin{table}[htbp]
\centering\small
\caption{\textbf{Matched starting programs under disjoint evaluation.} Each row comprises 32 blocks. Two denotes the whole two-round path relative to the initial program. Harm counts negative realized gains. Keep counts retained parents as recorded in the trajectory analysis. Qwen uses a retrospective panel and DeepSeek its planned panel.}
\label{tab:parents}
\setlength{\tabcolsep}{4pt}
\begin{tabular}{@{}llllrrrrrrr@{}}
\toprule Model & Library & Parent & Rounds & $D$ & $R$ & $U$ & $N_D$ & $N_U$ & Harm & Keep\\\midrule
DeepSeek & Flat & ARD-Var & One & .01735 & .01905 & -.00169 & 18 & 8 & 12 & 12\\
DeepSeek & Flat & ARD-Var & Two & .02466 & .02315 & .00151 & 24 & 12 & 12 & 8\\
DeepSeek & Flat & Hybrid & One & .03192 & .02354 & .00839 & 23 & 17 & 11 & 4\\
DeepSeek & Flat & Schedule & One & .08240 & .03000 & .05240 & 30 & 22 & 8 & 2\\
DeepSeek & I1 & ARD-Var & One & .02725 & .03475 & -.00750 & 21 & 9 & 13 & 10\\
DeepSeek & I1 & ARD-Var & Two & .03363 & .03763 & -.00400 & 25 & 13 & 12 & 7\\
DeepSeek & I1 & Hybrid & One & .03704 & .02612 & .01092 & 25 & 13 & 12 & 7\\
DeepSeek & I1 & Schedule & One & .08115 & .03242 & .04873 & 26 & 20 & 8 & 4\\
DeepSeek & I4 & ARD-Var & One & .01928 & .02260 & -.00332 & 19 & 12 & 13 & 7\\
DeepSeek & I4 & ARD-Var & Two & .02476 & .03236 & -.00760 & 21 & 11 & 16 & 5\\
DeepSeek & I4 & Hybrid & One & .03100 & .02473 & .00627 & 27 & 16 & 9 & 7\\
DeepSeek & I4 & Schedule & One & .08819 & .03435 & .05384 & 29 & 22 & 7 & 3\\
DeepSeek & L0 & ARD-Var & One & .02933 & .06006 & -.03072 & 21 & 12 & 10 & 10\\
DeepSeek & L0 & ARD-Var & Two & .03738 & .02892 & .00846 & 26 & 16 & 13 & 3\\
DeepSeek & L0 & Hybrid & One & .03565 & .02438 & .01127 & 27 & 13 & 14 & 5\\
DeepSeek & L0 & Schedule & One & .08304 & .03721 & .04582 & 29 & 19 & 9 & 4\\
Qwen & Flat & ARD-Var & One & .01414 & .02727 & -.01313 & 17 & 4 & 16 & 12\\
Qwen & Flat & ARD-Var & Two & .02609 & .03092 & -.00483 & 25 & 12 & 14 & 6\\
Qwen & Flat & Hybrid & One & .02600 & .02291 & .00309 & 23 & 14 & 12 & 6\\
Qwen & Flat & Schedule & One & .06562 & .02834 & .03728 & 31 & 21 & 7 & 4\\
Qwen & I1 & ARD-Var & One & .01457 & .02364 & -.00907 & 14 & 5 & 14 & 13\\
Qwen & I1 & ARD-Var & Two & .02318 & .04548 & -.02230 & 21 & 7 & 19 & 6\\
Qwen & I1 & Hybrid & One & .02328 & .02531 & -.00203 & 24 & 17 & 8 & 7\\
Qwen & I1 & Schedule & One & .05019 & .04341 & .00678 & 27 & 19 & 9 & 4\\
Qwen & I4 & ARD-Var & One & .01708 & .02487 & -.00779 & 17 & 9 & 14 & 9\\
Qwen & I4 & ARD-Var & Two & .02458 & .03178 & -.00720 & 21 & 14 & 13 & 5\\
Qwen & I4 & Hybrid & One & .02552 & .02892 & -.00340 & 22 & 15 & 10 & 7\\
Qwen & I4 & Schedule & One & .07753 & .03636 & .04117 & 30 & 22 & 8 & 2\\
Qwen & L0 & ARD-Var & One & .02031 & .04527 & -.02496 & 16 & 11 & 9 & 12\\
Qwen & L0 & ARD-Var & Two & .03177 & .04570 & -.01393 & 25 & 14 & 10 & 8\\
Qwen & L0 & Hybrid & One & .02383 & .02456 & -.00072 & 24 & 14 & 15 & 3\\
Qwen & L0 & Schedule & One & .05630 & .04768 & .00861 & 30 & 19 & 10 & 3\\

\bottomrule
\end{tabular}
\end{table}
\begin{table}[htbp]
\centering\small
\caption{\textbf{Two rounds with the final recursive library.} Q and DS identify the generators and the suffix gives the number of evaluation starts. The four central loss terms follow Equation~\eqref{eq:parts}. Numeric task identifiers are defined in \tab{tab:cal}. The nonBBN rows exclude both shared-network targets.}
\label{tab:split}
\begin{tabular}{@{}llrrrrrrr@{}}
\toprule Panel & Subset & $D$ & Direct & Harmful miss & Tied miss & Partial & $R$ & $U$\\\midrule
DS8 & all & .02476 & .02042 & .00729 & .00097 & .00368 & .03236 & -.00760\\
DS8 & nonBBN & .01751 & .01366 & .00316 & .00195 & .00589 & .02467 & -.00715\\
DS8 & 4 & .01193 & .01124 & .00667 & .00000 & .00000 & .01791 & -.00598\\
DS8 & 5 & .05209 & .04311 & .01617 & .00000 & .00292 & .06221 & -.01012\\
DS8 & 6 & .02201 & .00840 & .00569 & .00000 & .00848 & .02257 & -.00056\\
DS8 & 7 & .01302 & .01892 & .00064 & .00390 & .00331 & .02676 & -.01374\\
DS16 & all & .02365 & .01754 & .00765 & .00000 & .00176 & .02695 & -.00330\\
Q8 & all & .02458 & .01906 & .00300 & .00059 & .00912 & .03178 & -.00720\\
Q8 & nonBBN & .01869 & .01478 & .00313 & .00118 & .00377 & .02286 & -.00417\\
Q8 & 4 & .01888 & .00681 & .00000 & .00000 & .01057 & .01739 & .00149\\
Q8 & 5 & .04206 & .03988 & .00576 & .00000 & .01837 & .06401 & -.02195\\
Q8 & 6 & .01965 & .01444 & .00385 & .00000 & .00674 & .02503 & -.00538\\
Q8 & 7 & .01773 & .01511 & .00240 & .00236 & .00081 & .02069 & -.00297\\
Q16 & all & .02229 & .01218 & .00350 & .00046 & .00556 & .02171 & .00058\\

\bottomrule
\end{tabular}
\end{table}

\subsection{Cross-model \texorpdfstring{$2\times2$}{2x2} library transfer on non-nuclear PDEs}\label{app:cross4j}
To decouple library provenance from generator identity outside the shared AlterBBN solver, we crossed five library arms—\base{}, Qwen-built \texttt{Q-Rec} and \texttt{Q-Flat} (from 4B-Fix), and DeepSeek-built \texttt{DS-Rec} and \texttt{DS-Flat} (from 4J-1)—across both generators (\texttt{qwen4-max}, \texttt{deepseek-v4-pro}), eight chains, and four non-nuclear tasks: prospective new tasks NLS (ID~8) and Cahn--Hilliard (ID~9), plus fresh isolated parameter draws on freeze-out (ID~6) and KdV--Burgers (ID~7). Each chain--task block drew 530 search/feedback parameters (seed $2470921+100c+d$), 60 retired diagnostic parameters ($+1000$), and 300 terminal evaluation parameters ($+2000$), with sixteen disjoint four-point starts drawn from $(2470951,c,d)$ (starts 0--3 for feedback; disjoint starts 8--15 primary, 0--15 secondary). All new draws were verified to have zero overlap against all 157,248 historical parameter fingerprints (78,624 distinct historical points hashed with and without task prefix). Each model--block--arm cell ran one request from \sch{} and two sequential rounds from \ard{} ($960$ requests; $3{,}823/3{,}840$ valid slots, $99.56\%$), sealing \texttt{LOCK.json} $0.704$ seconds before terminal parameter materialization.

\begin{figure}[!htb]
\centering
\includegraphics[width=\textwidth]{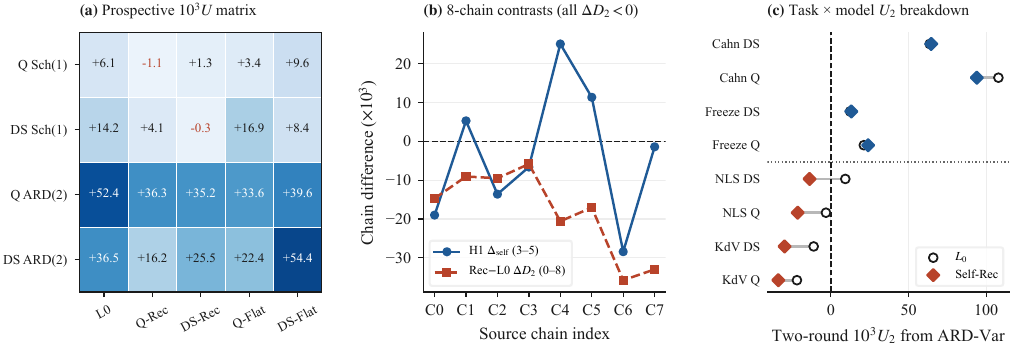}
\caption{\textbf{Cross-model $2\times2$ library transfer matrix and chain-level contrasts (4J-2, disjoint 8 starts).} (a)~Prospective PDE cohort (NLS and Cahn--Hilliard) $4\times 5$ matrix of scaled realized gain $10^3 U$ across both receivers (Qwen, DeepSeek), both stages (one round from \sch{}, two rounds from \ard{}), and all five library arms. (b)~Chain-by-chain ($c=0\ldots 7$) paired differences on the prospective cohort: primary confirmatory interaction $\mathrm{H1}\;\Delta_{\mathrm{self}}$ ($3\text{--}5$ signs, $p=0.727$) and post hoc two-round discovery contrast $\Delta D_2$ between self-built recursive libraries and \base{} (negative in $8/8$ chains). (c)~Per-task, per-receiver two-round realized gain $10^3 U_2$ from \ard{} comparing self-built recursive libraries (diamonds) against \base{} (open circles) across all four non-nuclear tasks.}
\label{fig:cross4j}
\end{figure}

\fig{fig:cross4j}, \tab{tab:cross4j} and \tab{tab:tasks4j} report the complete $2\times2$ matrix and task regimes. In a post hoc comparison on the prospective cohort from \ard{}, no-library \base{} achieved $D_2=.09338$, $R_2=.04895$, $U_2=+.04443$ versus self-built recursive $D_2=.07520$, $R_2=.04432$, $U_2=+.03088$ ($\Delta D_2=-.01818$, negative in $8/8$ chains; full 16-start panel: $D_2=.07149$ vs.\ $.05902$, also negative in $8/8$ chains). Positive $U_2$ on Cahn--Hilliard therefore reflects large optimization headroom above a weak initial \ard{} policy ($J_0=1.0904$) rather than a recursive library premium.

\begin{table}[!htb]
\centering\small\setlength{\tabcolsep}{4.5pt}
\caption{\textbf{Cross-model $2\times2$ transfer matrix and controls (4J-2, disjoint 8 starts).} Each row averages 16 chain--task blocks (two tasks $\times$ eight chains). Stage gives the starting rule and number of rounds.}
\label{tab:cross4j}
\begin{tabular}{@{}llllrrrrrr@{}}
\toprule Cohort & Stage & Receiver & Library & $D$ & $R$ & $U$ & $N_D$ & $N_U$ & Harm\\\midrule
Prospective & \sch{} (1) & Qwen & L0 & .05032 & .04425 & +.00607 & 15 & 10 & 4\\
Prospective & \sch{} (1) & Qwen & Q-Rec & .04188 & .04296 & -.00107 & 11 & 8 & 7\\
Prospective & \sch{} (1) & Qwen & DS-Rec & .03540 & .03411 & +.00129 & 13 & 11 & 5\\
Prospective & \sch{} (1) & Qwen & Q-Flat & .03719 & .03384 & +.00335 & 14 & 7 & 7\\
Prospective & \sch{} (1) & Qwen & DS-Flat & .03624 & .02666 & +.00958 & 14 & 7 & 6\\
Prospective & \sch{} (1) & DeepSeek & L0 & .04191 & .02774 & +.01417 & 11 & 8 & 7\\
Prospective & \sch{} (1) & DeepSeek & Q-Rec & .04290 & .03880 & +.00410 & 14 & 5 & 9\\
Prospective & \sch{} (1) & DeepSeek & DS-Rec & .03366 & .03401 & -.00035 & 12 & 8 & 6\\
Prospective & \sch{} (1) & DeepSeek & Q-Flat & .04908 & .03214 & +.01694 & 13 & 8 & 7\\
Prospective & \sch{} (1) & DeepSeek & DS-Flat & .03313 & .02476 & +.00837 & 12 & 12 & 4\\
Prospective & \ard{} (2) & Qwen & L0 & .10224 & .04988 & +.05237 & 15 & 10 & 5\\
Prospective & \ard{} (2) & Qwen & Q-Rec & .07968 & .04338 & +.03631 & 13 & 9 & 4\\
Prospective & \ard{} (2) & Qwen & DS-Rec & .06981 & .03464 & +.03517 & 14 & 10 & 3\\
Prospective & \ard{} (2) & Qwen & Q-Flat & .06788 & .03433 & +.03355 & 14 & 8 & 3\\
Prospective & \ard{} (2) & Qwen & DS-Flat & .07494 & .03535 & +.03959 & 14 & 10 & 3\\
Prospective & \ard{} (2) & DeepSeek & L0 & .08452 & .04803 & +.03649 & 13 & 8 & 5\\
Prospective & \ard{} (2) & DeepSeek & Q-Rec & .08133 & .06509 & +.01624 & 11 & 8 & 3\\
Prospective & \ard{} (2) & DeepSeek & DS-Rec & .07071 & .04526 & +.02546 & 9 & 6 & 3\\
Prospective & \ard{} (2) & DeepSeek & Q-Flat & .06900 & .04660 & +.02239 & 13 & 6 & 3\\
Prospective & \ard{} (2) & DeepSeek & DS-Flat & .07501 & .02059 & +.05442 & 12 & 9 & 2\\
Extension & \sch{} (1) & Qwen & L0 & .02482 & .01972 & +.00510 & 11 & 3 & 5\\
Extension & \sch{} (1) & Qwen & Q-Rec & .02799 & .02786 & +.00014 & 15 & 6 & 6\\
Extension & \sch{} (1) & Qwen & DS-Rec & .02495 & .02187 & +.00308 & 14 & 7 & 5\\
Extension & \sch{} (1) & Qwen & Q-Flat & .03013 & .02330 & +.00683 & 15 & 7 & 3\\
Extension & \sch{} (1) & Qwen & DS-Flat & .03246 & .02297 & +.00949 & 15 & 9 & 3\\
Extension & \sch{} (1) & DeepSeek & L0 & .02740 & .03345 & -.00605 & 14 & 8 & 3\\
Extension & \sch{} (1) & DeepSeek & Q-Rec & .02772 & .01407 & +.01366 & 14 & 11 & 2\\
Extension & \sch{} (1) & DeepSeek & DS-Rec & .02773 & .02386 & +.00387 & 14 & 6 & 6\\
Extension & \sch{} (1) & DeepSeek & Q-Flat & .02706 & .02496 & +.00210 & 13 & 6 & 5\\
Extension & \sch{} (1) & DeepSeek & DS-Flat & .02437 & .01487 & +.00950 & 14 & 9 & 3\\
Extension & \ard{} (2) & Qwen & L0 & .02891 & .02923 & -.00032 & 14 & 7 & 6\\
Extension & \ard{} (2) & Qwen & Q-Rec & .02283 & .02774 & -.00492 & 13 & 7 & 7\\
Extension & \ard{} (2) & Qwen & DS-Rec & .02060 & .02153 & -.00093 & 13 & 8 & 4\\
Extension & \ard{} (2) & Qwen & Q-Flat & .01979 & .03642 & -.01663 & 11 & 6 & 9\\
Extension & \ard{} (2) & Qwen & DS-Flat & .01644 & .02950 & -.01306 & 11 & 5 & 9\\
Extension & \ard{} (2) & DeepSeek & L0 & .02632 & .02565 & +.00067 & 14 & 9 & 5\\
Extension & \ard{} (2) & DeepSeek & Q-Rec & .02432 & .03301 & -.00869 & 9 & 6 & 7\\
Extension & \ard{} (2) & DeepSeek & DS-Rec & .02135 & .02970 & -.00834 & 12 & 8 & 4\\
Extension & \ard{} (2) & DeepSeek & Q-Flat & .02055 & .02635 & -.00580 & 12 & 6 & 7\\
Extension & \ard{} (2) & DeepSeek & DS-Flat & .01939 & .01378 & +.00561 & 11 & 6 & 7\\

\bottomrule
\end{tabular}
\end{table}

\begin{table}[!htb]
\centering\small\setlength{\tabcolsep}{4.5pt}
\caption{\textbf{Parent-dependent discovery--realization regimes across four non-nuclear tasks (4J-2, two rounds from \ard{}, disjoint 8 starts).} Tasks are ordered by initial \ard{} normalized risk $J_0$. Self-Rec averages $(\text{Qwen},\texttt{Q-Rec})$ and $(\text{DeepSeek},\texttt{DS-Rec})$; Cross-Rec averages the off-diagonal pairs; each row pools 16 trajectories ($2\text{ models}\times 8\text{ chains}$).}
\label{tab:tasks4j}
\begin{tabular}{@{}lrlrrrrrr@{}}
\toprule Task & $J_0$ & Arm group & $D_2$ & $R_2$ & $U_2$ & $N_D$ & $N_U$ & Harm\\\midrule
Cahn--Hilliard (new) & 1.0904 & Self-Rec (mean) & .14172 & .06241 & +.07931 & 16/16 & 13/16 & 0/16\\
Cahn--Hilliard (new) & 1.0904 & Cross-Rec (mean) & .13920 & .07210 & +.06710 & 16/16 & 14/16 & 0/16\\
Cahn--Hilliard (new) & 1.0904 & No library ($L_0$) & .16529 & .07950 & +.08579 & 16/16 & 13/16 & 3/16\\
Freeze-out (ext.) & 1.0107 & Self-Rec (mean) & .03581 & .01724 & +.01857 & 16/16 & 13/16 & 1/16\\
Freeze-out (ext.) & 1.0107 & Cross-Rec (mean) & .03701 & .02436 & +.01265 & 16/16 & 11/16 & 3/16\\
Freeze-out (ext.) & 1.0107 & No library ($L_0$) & .03982 & .02300 & +.01681 & 16/16 & 12/16 & 3/16\\
NLS (new) & 0.9628 & Self-Rec (mean) & .00868 & .02622 & -.01755 & 6/16 & 2/16 & 7/16\\
NLS (new) & 0.9628 & Cross-Rec (mean) & .01194 & .02763 & -.01569 & 9/16 & 4/16 & 6/16\\
NLS (new) & 0.9628 & No library ($L_0$) & .02147 & .01840 & +.00307 & 12/16 & 5/16 & 7/16\\
KdV--Burgers (ext.) & 0.9414 & Self-Rec (mean) & .00837 & .04020 & -.03183 & 9/16 & 2/16 & 10/16\\
KdV--Burgers (ext.) & 0.9414 & Cross-Rec (mean) & .00790 & .03018 & -.02227 & 6/16 & 3/16 & 8/16\\
KdV--Burgers (ext.) & 0.9414 & No library ($L_0$) & .01542 & .03188 & -.01646 & 12/16 & 4/16 & 8/16\\

\bottomrule
\end{tabular}
\end{table}

\section{Original contrasts and statistical interpretation}\label{app:tests}
\paragraph{Unit and direction.}
We pair libraries by source chain. For each chain we average the four task differences and, where specified, the three starting rules equally. Positive contrasts favor the named method, using comparator minus method for risk and regret, and method minus comparator for realized gain and discovery. We calculate a two-sided binomial sign test with success probability $1/2$ on nonzero differences. For the matched-parent and branch analyses the numerical tie band is $10^{-12}$. Conditional on independent balanced signs, eight concordant non-tied differences give $2/256=.0078125$. Seven give $18/256=.0703125$. These tests address direction across chains. They do not directly test whether the arithmetic mean is zero. Common tasks and fixed source orders limit the population interpretation. Intervals resample whole chains and indicate sensitivity of the magnitude at this small sample size.

\paragraph{Six-round transfer.}
The primary comparison is terminal $J_6$ against Flat. The four secondary comparisons are against Frozen, Example, ERM and MDL. \tab{tab:csign} reports the original family, leaving the shared-budget and depth diagnostics outside it. The signed-rank and mean sign-flip checks require additional symmetry for a location interpretation. We keep the sign test primary.

\begin{table}[!htb]
\caption{\textbf{Six-round comparison with Recursive.} Positive means lower terminal risk for Recursive. The two sensitivity columns use signed differences and signed ranks, respectively. The four adjusted values use Holm within the secondary family.}
\label{tab:csign}
\centering\small
\begin{tabular}{@{}llrrrrrrr@{}}
\toprule Role & Comparator & Wins & Difference & Median & Sign $p$ & Holm & Flip & Rank\\\midrule
diagnostic & L0 & 6 & .02783 & .02200 & .28906 & -- & .07812 & .10938\\
H1 & Flat & 5 & -.00252 & .00264 & .72656 & -- & .74219 & .84375\\
H2 & Frozen & 5 & .01077 & .01066 & .72656 & 1.00000 & .42969 & .64062\\
H3 & Example & 5 & .01702 & .01509 & .72656 & 1.00000 & .10156 & .10938\\
H4a & ERM & 4 & -.00528 & -.00243 & 1.00000 & 1.00000 & .54688 & .74219\\
H4b & MDL & 4 & .00786 & .00239 & 1.00000 & 1.00000 & .30469 & .54688\\
diagnostic & Reset & 3 & .00539 & -.00383 & .72656 & -- & .50000 & 1.00000\\
diagnostic & Redistill & 5 & .00168 & .01606 & .72656 & -- & .89062 & .54688\\
diagnostic & Depth1 & 5 & .00414 & .00962 & .72656 & -- & .71875 & .84375\\

\bottomrule
\end{tabular}
\end{table}

\paragraph{Matched-parent families.}
For Qwen, H1 is $D_1(I_4)-D_1(\mathrm{Flat})$. S1 and S2 measure regret reduction and realized gain on that same contrast. S3 changes the discovery comparator to Reset. S4 measures $U_2$ versus Flat from \ard{}. These are the 16-start tests. For DeepSeek, H1 is the $U_1$ difference of $I_4$ and $L_0$ from \sch{}. S1 subtracts the corresponding difference from \ard{}, S2 averages the $U_1$ difference over all three parents, and S3 compares $D_1$ with Flat across parents. These use eight disjoint starts. The interaction S1 changes parent code together with relative performance. Its mean and median have opposite signs. See \tab{tab:checks} for the two separate families.

\begin{table}[!htb]
\caption{\textbf{Matched-parent tests.} The two H1 rows are distinct primary outcomes. Positive and negative signs count chains. Flip gives the two-sided sign-flip sensitivity. The last two columns give limits of the chain bootstrap 95\% interval. The primary $p$ is unadjusted.}
\label{tab:checks}
\centering\small\setlength{\tabcolsep}{4pt}
\begin{tabular}{@{}llrrrrrrrrr@{}}
\toprule Model & Test & Mean & Median & $+$ & $-$ & Sign $p$ & Adj. & Flip & Lower & Upper\\\midrule
Qwen & H1 & .00295 & .00728 & 5 & 3 & .72656 & -- & .68750 & -.01038 & .01481\\
Qwen & S1 & -.00410 & -.00375 & 3 & 5 & .72656 & 1.00000 & .30469 & -.01105 & .00248\\
Qwen & S2 & -.00114 & -.00243 & 4 & 4 & 1.00000 & 1.00000 & .86719 & -.01242 & .01106\\
Qwen & S3 & .00608 & .00679 & 5 & 3 & .72656 & 1.00000 & .39844 & -.00603 & .01845\\
Qwen & S4 & -.00245 & -.00006 & 4 & 4 & 1.00000 & 1.00000 & .76562 & -.01712 & .01169\\
DeepSeek & H1 & .00802 & .00517 & 5 & 3 & .72656 & -- & .27344 & -.00335 & .02104\\
DeepSeek & S1 & -.01938 & .00929 & 5 & 3 & .72656 & 1.00000 & .77344 & -.07843 & .02083\\
DeepSeek & S2 & .01014 & .00467 & 5 & 3 & .72656 & 1.00000 & .62500 & -.00986 & .03776\\
DeepSeek & S3 & .00226 & -.00015 & 4 & 4 & 1.00000 & 1.00000 & .62500 & -.00552 & .01048\\

\bottomrule
\end{tabular}
\end{table}

\paragraph{Cross-model $2\times2$ extension family.}
In the 960-request non-nuclear extension (4J-2), the prospective cohort (NLS and Cahn--Hilliard, disjoint starts 8--15) was preregistered as the sole confirmatory family, keeping fresh freeze-out and KdV--Burgers blocks as a separate extension replication (\tab{tab:tests4j}). Primary H1 tests the $2\times2$ self-versus-cross interaction $\Delta_{\mathrm{self}}=\frac{1}{2}[(U_1(Q,\texttt{Q-Rec})-U_1(Q,\texttt{DS-Rec}))+(U_1(D,\texttt{DS-Rec})-U_1(D,\texttt{Q-Rec}))]$ from \sch{}. The Holm-adjusted secondary family comprises S1 (DeepSeek receiver \texttt{DS-Rec} minus \texttt{DS-Flat} on $D_1$ averaged equally over \sch{} and \ard{}), S2 (mean of the four recursive cells minus \base{} on \sch{} $U_1$), and S3 (mean self-built recursive $U_2$ from \ard{} against zero). Frozen code used deterministic incremental bootstrap seeds $2026122199,\ldots,2026122202$ across H1 and S1--S3 ($20{,}000$ chain resamples each). None of the four confirmatory tests rejected the null ($0/4$ supported; for S3 on prospective tasks, raw sign $p=.0703$, sign-flip $p=.0391$, exact Wilcoxon $p=.0547$, Holm-adjusted $p=.2109$).

\begin{table}[!htb]
\caption{\textbf{Cross-model $2\times2$ statistical tests (4J-2).} Prospective (tasks 8, 9) on disjoint starts is the preregistered confirmatory family; extension (tasks 6, 7) and full 16-start rows are prespecified replications/sensitivities. S1--S3 Adj.\ values use Holm within each four-test block.}
\label{tab:tests4j}
\centering\scriptsize\setlength{\tabcolsep}{3.2pt}
\begin{tabular}{@{}lllrrrrrrrr@{}}
\toprule Cohort & Panel & Contrast & Mean & Median & $+/-$ & Sign $p$ & Adj. & Flip & Lower & Upper\\\midrule
Prospective (8, 9) & Disjoint 8 & H1: $2\times 2$ self vs.\ cross ($U_1$, \sch{}) & -.00340 & -.00400 & 3--5 & .7266 & -- & .5859 & -.01451 & +.00792\\
Prospective (8, 9) & Disjoint 8 & S1: DeepSeek \texttt{DS-Rec} vs.\ \texttt{DS-Flat} ($D_1$) & -.00270 & -.00504 & 3--5 & .7266 & .7266 & .5625 & -.01059 & +.00603\\
Prospective (8, 9) & Disjoint 8 & S2: Recursive mean vs.\ \base{} ($U_1$, \sch{}) & -.00913 & -.00804 & 2--6 & .2891 & .5781 & .3906 & -.02672 & +.00756\\
Prospective (8, 9) & Disjoint 8 & S3: Self-built recursive vs.\ keep \ard{} ($U_2$) & +.03088 & +.03505 & 7--1 & .0703 & .2109 & .0391 & +.00968 & +.04985\\
Extension (6, 7) & Disjoint 8 & H1: $2\times 2$ self vs.\ cross ($U_1$, \sch{}) & -.00637 & -.00685 & 2--6 & .2891 & -- & .2969 & -.01664 & +.00475\\
Extension (6, 7) & Disjoint 8 & S1: DeepSeek \texttt{DS-Rec} vs.\ \texttt{DS-Flat} ($D_1$) & +.00128 & +.00329 & 5--3 & .7266 & 1.0000 & .6719 & -.00471 & +.00675\\
Extension (6, 7) & Disjoint 8 & S2: Recursive mean vs.\ \base{} ($U_1$, \sch{}) & +.00566 & +.00585 & 5--3 & .7266 & 1.0000 & .5000 & -.00788 & +.02015\\
Extension (6, 7) & Disjoint 8 & S3: Self-built recursive vs.\ keep \ard{} ($U_2$) & -.00663 & -.00212 & 4--4 & 1.0000 & 1.0000 & .4844 & -.02236 & +.00683\\
Prospective (8, 9) & Full 16 & H1: $2\times 2$ self vs.\ cross ($U_1$, \sch{}) & +.00128 & -.00360 & 3--5 & .7266 & -- & .8984 & -.01222 & +.01622\\
Prospective (8, 9) & Full 16 & S1: DeepSeek \texttt{DS-Rec} vs.\ \texttt{DS-Flat} ($D_1$) & +.00140 & +.00012 & 4--4 & 1.0000 & 1.0000 & .7734 & -.00766 & +.01035\\
Prospective (8, 9) & Full 16 & S2: Recursive mean vs.\ \base{} ($U_1$, \sch{}) & -.00352 & -.00770 & 3--5 & .7266 & 1.0000 & .7422 & -.02054 & +.01593\\
Prospective (8, 9) & Full 16 & S3: Self-built recursive vs.\ keep \ard{} ($U_2$) & +.02871 & +.03384 & 7--1 & .0703 & .2109 & .0312 & +.00957 & +.04529\\

\bottomrule
\end{tabular}
\end{table}

\paragraph{Statistical resolution, minimum detectable effects and power planning.}
To prevent non-significant $p$-values from being misread as equivalence proofs, \tab{tab:mde} reports effect sizes, standard errors, 20,000-draw chain/cluster/block bootstrap 95\% confidence intervals, leave-one-unit-out (LOCO) ranges, and two-sided 80\%-power minimum detectable effects ($\mathrm{MDE}_{80}$ at $\alpha=0.05$) across all headline contrasts. Three distinct inferential regimes operate in this paper:
\begin{enumerate}
\item \textbf{Eight-chain library comparisons (4C, 4E, 4F, 4J-2):} Pairing across the $N=8$ independent source-training chains accounts for task-order and library-construction dependence, but caps exact two-sided binomial sign-test resolution: only $8\text{--}0$ ($p=0.0078$) rejects at $\alpha=0.05$, whereas $7\text{--}1$ gives $p=0.0703$. Exact binomial power to detect a true per-chain win probability $p_{\mathrm{win}}\in\{0.75,0.80\}$ is $10.0\%$ and $16.8\%$ at $N=8$, rising to $61.7\%$ and $80.4\%$ at $N=20$, $60.7\%$ and $81.1\%$ at $N=24$, and $64.3\%$ and $84.4\%$ at $N=27$ (\texttt{anc/scripts/prospective\_experiments\_plan.py}). Continuous paired location sensitivity across eight chains has $\mathrm{MDE}_{80}=3.2606\,\mathrm{SE}\approx 0.020\text{--}0.026$ normalized risk units (excluding large effects $\gtrsim 0.025$, while leaving smaller effects unresolved).
\item \textbf{Randomized shared-history parent editing (4I):} Assignment of \texttt{edit\_index} $\in\{P,W\}$ is randomized within each of 192 request pairs (three libraries nested within 64 model--block first-round histories). Conditional on the realized histories, pair-level and 64-cluster analyses achieve high resolution ($\mathrm{MDE}_{80}=0.00304$ and $0.00364$ risk units—nearly three times smaller than the $0.00985$ mean $|\Delta Y_2|$ observed across the 48 identical-instruction $W=P$ pairs), ruling out average discovery gains above $+0.00178$ (upper 95\% cluster limit) on this testbed while remaining conditional on the frozen source libraries.
\item \textbf{Twenty-block prospective online confirmation (4K):} Because library-free (\base{}) four-round online search on fresh PDE/ODE blocks has no source-chain dependency, the $N=20$ independent physical blocks ($4$ non-nuclear tasks $\times 5$ isolated parameter replicates, averaging Qwen and DeepSeek within each block) support an exact $2^{20}=1{,}048{,}576$-state enumerative two-sided paired sign-flip permutation test ($\mathrm{MDE}_{80}=2.9540\,\mathrm{SE}\approx 0.014\text{--}0.037$ risk units; \ap{app:online4k}).
\end{enumerate}

\begin{table}[!htbp]
\centering\scriptsize\setlength{\tabcolsep}{3.4pt}
\caption{\textbf{Uncertainty, leave-one-chain-out (LOCO) stability, and 80\%-power minimum detectable effects ($\mathrm{MDE}_{80}$) for headline contrasts.} Every row uses deterministic seed $2026122301$ ($20{,}000$ unit resamples) and exact two-sided $t_{\nu}$ location $\mathrm{MDE}_{80}$; 4I randomization $p$-values use seed $470901$ ($99{,}999$ draws).}
\label{tab:mde}
\begin{tabular}{@{}llrrrrrrr@{}}
\toprule
Study / Contrast & Unit ($N$) & Effect & SE & 95\% Bootstrap CI & LOCO Range & Primary $p$ & $\mathrm{MDE}_{80}$\\\midrule
4C H1: \flatlib{} $-$ \rec{} on $J_6$ ($+$ favors \rec{}) & Chains (8) & $-.00252$ & .00802 & $[-.01721, +.01200]$ & $[-.00712, +.00168]$ & .7266 & .02615\\
4C desc.: \base{} $-$ \rec{} on $J_6$ ($+$ favors \rec{}) & Chains (8) & $+.02783$ & .01353 & $[+.00361, +.05250]$ & $[+.01954, +.03629]$ & .2891 & .04412\\
4E H1: \rec{} $-$ \flatlib{} on $D_1$ (16 starts) & Chains (8) & $+.00295$ & .00691 & $[-.01030, +.01480]$ & $[-.00041, +.00799]$ & .7266 & .02252\\
4E S3: \rec{} $-$ \reset{} on $D_1$ (16 starts) & Chains (8) & $+.00608$ & .00677 & $[-.00611, +.01840]$ & $[+.00202, +.00971]$ & .7266 & .02208\\
4F H1: DS \rec{} $-$ \base{} on \sch{} $U_1$ (8 starts) & Chains (8) & $+.00802$ & .00663 & $[-.00310, +.02118]$ & $[+.00292, +.01090]$ & .7266 & .02162\\
4E-Q8: Qwen \rec{} two-round \ard{} $U_2$ & Chains (8) & $-.00720$ & .00800 & $[-.02256, +.00654]$ & $[-.01095, -.00120]$ & .7266 & .02608\\
4F-DS8: DS \rec{} two-round \ard{} $U_2$ & Chains (8) & $-.00760$ & .01137 & $[-.02850, +.01276]$ & $[-.01459, -.00028]$ & .7266 & .03707\\
4I H1: $W-P$ on $Y_2$ (all pairs) & Pairs (192) & $-.00081$ & .00108 & $[-.00292, +.00137]$ & $[-.00124, -.00001]$ & .4572 & .00304\\
4I H1: $W-P$ on $Y_2$ (history clusters) & Clusters (64) & $-.00081$ & .00128 & $[-.00317, +.00178]$ & $[-.00124, -.00001]$ & .5344 & .00364\\
4I sens.: $W-P$ on $Y_2$ ($W\neq P$ switched) & Pairs (144) & $-.00126$ & .00124 & $[-.00362, +.00124]$ & -- & .3164 & .00351\\
4J-2 H1: Prospective $2\times2$ $\Delta_{\mathrm{self}}$ ($U_1$) & Chains (8) & $-.00340$ & .00612 & $[-.01436, +.00786]$ & $[-.00748, +.00017]$ & .7266 & .01995\\
4K H1: \texttt{Xover+60x4} $-$ \texttt{Greedy-30x4} ($U_4$) & Blocks (20) & $-.01755$ & .01254 & $[-.04186, +.00624]$ & $[-.02406, -.01265]$ & .1779 & .03706\\
4K S1: Direct harm cut (\texttt{30x4} $-$ \texttt{Xover+60x4}) & Blocks (20) & $+.01353$ & .00578 & $[+.00426, +.02602]$ & $[+.00866, +.01453]$ & .0146$^\dagger$ & .01708\\
4K S2: \texttt{Xover} $-$ \texttt{Single} $20\times3$ ($D_4$) & Blocks (20) & $-.01116$ & .00477 & $[-.02053, -.00236]$ & $[-.01289, -.00871]$ & .0560$^\dagger$ & .01408\\\bottomrule
\end{tabular}
\par\vspace{2pt}{\scriptsize $^\dagger$Holm-adjusted across the three-test 4K secondary family (raw $2^{20}$ exact sign-flip $p=.00488$ and $.02800$; seeds $6470901\ldots6470904$).}
\end{table}

\section{Selection replay under fixed and expanded budgets}\label{app:replay}
All analyses in this section condition on generated candidates. Counterfactual decisions alter the chosen program but leave subsequent proposals as recorded. We can compare final deployment decisions on one archive or estimate what a different scoring panel would have selected from a batch. We cannot infer which new batch would have followed a different choice. These analyses were designed after earlier aggregate results were known.

\subsection{Which part of regret responds to more feedback?}
For the Qwen first-round analysis with $I_4$ and \ard{}, we combine the 30 feedback and 60 diagnostic points and reserve the 300 terminal points. The first eight starts are available for feedback and the last eight for scoring. Within each block we take 32 seeded, nested subsamples without replacement, shared across methods. We average panels within block first. Repeated panels do not increase the chain count. At $90\times8$ the entire available panel is used. Since we hold the first-round proposals fixed, their available improvement $D_1$ stays constant.

\begin{table}[!htb]
\caption{\textbf{Changing the panel while fixing candidates.} All entries are average normalized risk differences. The four middle terms sum to $R$ before rounding. Points and starts jointly determine panel size.}
\label{tab:dose}
\centering\small
\begin{tabular}{@{}rrrrrrrrr@{}}
\toprule Points & Starts & $D$ & Direct & Harmful miss & Tied miss & Partial & $R$ & $U$\\\midrule
15 & 8 & .01708 & .01906 & .00390 & .00362 & .00321 & .02979 & -.01271\\
30 & 4 & .01708 & .01861 & .00513 & .00359 & .00259 & .02992 & -.01284\\
30 & 8 & .01708 & .01409 & .00360 & .00341 & .00265 & .02374 & -.00666\\
60 & 4 & .01708 & .01527 & .00559 & .00382 & .00199 & .02667 & -.00959\\
60 & 8 & .01708 & .01143 & .00288 & .00391 & .00230 & .02053 & -.00345\\
90 & 4 & .01708 & .01400 & .00597 & .00382 & .00161 & .02540 & -.00833\\
90 & 8 & .01708 & .01156 & .00186 & .00193 & .00090 & .01626 & .00082\\

\bottomrule
\end{tabular}
\end{table}

\tab{tab:dose} compares the resampled panels. Moving from $30\times4$ to $60\times8$ reduced direct loss by $38.57\%$ on average. The net difference in $U$ was $+.00939$ (seven positive chains, nominal sign $p=.0703$). Across the 32 panel draws the fifth and 95th percentiles of the suite-level change were $-.00083$ and $.02060$. This spread measures sensitivity to the panel. It is not a confidence interval over tasks. The corresponding mean changes by task were $.01587$ on Scalar, $.02153$ on Lepton, $.00002$ on freeze-out and $.00013$ on KdV--Burgers. The two related nuclear tasks account for nearly all of the mean improvement. Retaining the original ordering instead of random panels would yield a $56.91\%$ reduction in direct loss. We give both denominators because the original ordering is a single panel.

\subsection{Reallocating reads over rounds}
We define a read by the canonical program, point and start within a trajectory. This is a unit of evaluation work. Two distinct programs can acquire identical physical parameters, so reads cannot be converted directly to solver calls. The cap is $120+480T$ for $T$ rounds. Every assigned invalid or duplicate slot spends its screening allocation. Extending a valid program's panel charges only missing entries. We reserve future screening costs before any review. This comparison is related to adaptive resource allocation in best-arm identification \citep{halving}, with the additional feature that proposals have a common parent.

Uniform uses $30\times4$. Alternatives start at $24\times3$ and reserve a schedule reference for nonschedule parents. The pair of incumbent and top challenger can be extended to $30\times4$, $42\times4$, $42\times6$ or $60\times8$. Progressive asks for review in the second half and Reverse in the first half. Racing attempts $30\times4$ for the incumbent and up to two leading challengers, then $42\times4$ for the leading pair if affordable. Risk-Only reviews a close comparison or a disagreement across starts. The capability condition additionally requires normalized incumbent risk at most $.9046323808$. The close margin is an absolute relative difference at most $.0260735281$. These cutoffs came from the source stream's aggregate scores. The three-start screen was not separately calibrated. Matched-Shuffle varies the timing of review at matched expenditure. \tab{tab:panel} separates realized costs from caps.

\begin{table}[!htb]
\caption{\textbf{Seven allocation rules on Qwen histories.} The first entry of each pair covers six rounds from Schedule and the second two rounds from ARD-Var. The generated libraries are Recursive in both cases. Numbers average random panels. Direct denotes the first term in Equation~\eqref{eq:parts}.}
\label{tab:panel}\centering\small\setlength{\tabcolsep}{3.5pt}
\begin{tabular}{@{}lrrrrrrrr@{}}
\toprule & \multicolumn{2}{c}{$U$}&\multicolumn{2}{c}{Direct}&\multicolumn{2}{c}{Reads}&\multicolumn{2}{c}{Cap}\\
Method & Six & Two & Six & Two & Six & Two & Six & Two\\\midrule
Capability-Adaptive & .03935 & -.00956 & .00899 & .01953 & 2450.67 & 897.42 & 3000 & 1080\\
Matched-Shuffle & .03945 & -.01032 & .00901 & .01973 & 2450.67 & 897.42 & 3000 & 1080\\
Progressive & .04146 & -.00741 & .00898 & .01798 & 2961.34 & 1067.84 & 3000 & 1080\\
Racing & .03874 & -.00829 & .00942 & .01795 & 2669.34 & 1050.05 & 3000 & 1080\\
Reverse & .03988 & -.00910 & .00920 & .01858 & 2925.46 & 1071.00 & 3000 & 1080\\
Risk-Only & .03981 & -.00845 & .00903 & .01814 & 2938.68 & 1051.20 & 3000 & 1080\\
Uniform & .03627 & -.00913 & .01004 & .01850 & 2898.75 & 1065.00 & 3000 & 1080\\

\bottomrule
\end{tabular}
\end{table}

\paragraph{Early deterioration and code-structure proxies.}
On the original two-round trajectories reevaluated on disjoint starts, Qwen deteriorated in round one in 14 of 32 blocks and DeepSeek in 13. For each model, 12 of these blocks still had negative $U_2$, accounting for $87.6\%$ (Qwen) and $87.9\%$ (DeepSeek) of total terminal negative-return mass. The first-round winner's terminal risk and the next batch's best risk had rank correlations $.923$ and $.889$, whereas correlations with the nonnegative gain available over that winner were only $.220$ and $.341$. We also tested whether AST code-structure features predict next-batch improvement beyond scalar state variables via ridge regression trained on 320 source transitions: adding structural features degraded out-of-domain rank correlation on disjoint starts from $+.254$ to $-.084$ (Qwen) and from $+.379$ to $-.294$ (DeepSeek), offering no support for static syntax-based ancestor scoring.

\begin{figure}[!htb]
\centering
\includegraphics[width=\textwidth]{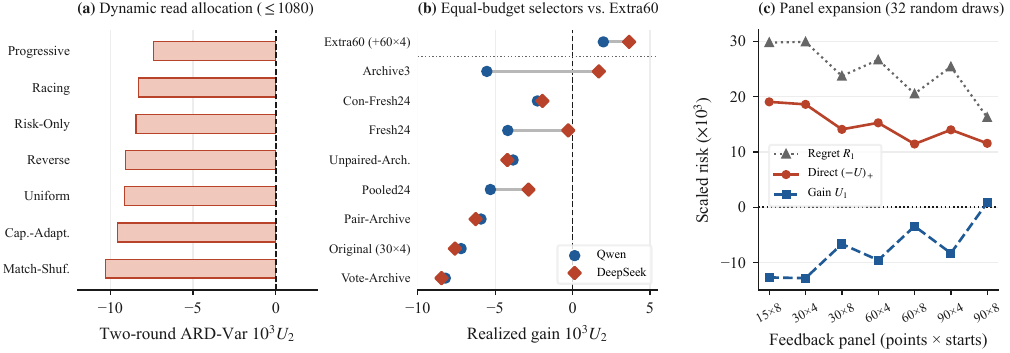}
\caption{\textbf{Fixed-budget allocation rules, archive selectors, and panel-expansion dose response.} (a)~Seven cross-round read-allocation schedules ($\le 1{,}080$ logical reads, \tab{tab:panel}) replayed on Qwen two-round \rec{} trajectories from \ard{} across 32 random disjoint panels; all equal-budget dynamic schedules average $U_2<0$. (b)~Terminal fresh-point (\tab{tab:g}) and bootstrap-archive (\tab{tab:h}) selectors across Qwen and DeepSeek: neither designated primary rule (\texttt{Fresh24}, \texttt{Pair-Archive}), nor our pre-specified conservative finalist gate (\texttt{Con-Fresh24}), nor any equal-budget ($\le 1{,}080$-read) selector achieved positive mean $U_2$ across both models (\texttt{Archive3} scored $+.0017$ on DeepSeek vs.\ $-.0055$ on Qwen; \texttt{Tail-Archive} scored $+.0006$ on Qwen vs.\ $-.0379$ on DeepSeek), whereas \texttt{Extra60} ($+60\times 4$ fresh finalist check, $\le 1{,}560$ reads) achieved positive mean $U_2$ in both models. (c)~Selection regret $R_1$, direct harm $(-U_1)_+$, and realized gain $U_1$ across 32 nested random disjoint panel draws from $15\times 8$ to $90\times 8$ (\tab{tab:dose}).}
\label{fig:repair_dose}
\end{figure}

\subsection{Fresh points and archive decisions}
In Fresh24 we screen the last batch with $24\times3$, including the incoming program, then compare the finalist with the initial rule on a separate $24\times4$ panel (24 diagnostic points across fresh starts 4--7, $192$ confirmation reads, staying within the $1{,}080$-read two-round cap). Pooled24 combines the two scores in a $3:4$ ratio. Screen omits the review. Overlap24 reuses the original starts 0--3 on fresh points. To test whether a stricter uncertainty-aware acceptance rule can turn equal-budget two-round search positive on both models without new reads, we also evaluated a zero-tuned post-archive exploratory conservative finalist gate (\texttt{Con-Fresh24}, fixed without parameter search on 4E/4F): if the $24\times 3$ contender fails to beat initial \ard{} on the $24\times 3$ screen itself, \ard{} is retained immediately with zero confirmation reads; otherwise \texttt{Con-Fresh24} accepts the contender on the $24\times 4$ fresh check if and only if it improves on at least $3$ of the $4$ independent fresh starts \emph{and} its one-standard-error lower confidence bound across the four starts exceeds zero ($\bar g-\mathrm{SE}(g)>0$). \texttt{Con-Fresh24} slashed harm rates from $40.6\%/50.0\%$ (\texttt{Original}) and $22.9\%/15.8\%$ (\texttt{Fresh24}) down to $9.1\%/6.6\%$ and cut direct loss magnitude by $78\%\text{--}80\%$ (to $.00420/.00408$), yet simultaneously rejected most genuine improvements on the noisy 24-point tail estimate (cutting positive gain from $.01186/.01282$ to $.00193/.00213$), leaving mean $U_2$ at $-.00227$ (Qwen, 8-chain 95\% CI $[-.00688, +.00210]$) and $-.00195$ (DeepSeek, $[-.00992, +.00387]$; and trimming six-round \sch{} gain from $+.05000$ to $+.01610$). The archive comparison (\texttt{Archive3}) checks the initial program, an earlier winner and the finalist on $16\times4$. Extra60 keeps the full $30\times 4$ two-round screen (cap $1{,}080$) and adds an independent $60\times4$ pair comparison between initial \ard{} and the final $30\times 4$ incumbent on 60 fresh diagnostic points across disjoint starts 4--7 ($+480$ reads when the incumbent changed, cap $1{,}560$; realized $1{,}470.0$ Qwen and $1{,}481.25$ DeepSeek), distinct from the first-round $60\times 8$ ($2{,}400$ reads, $U_1=-.00345$) and $90\times 8$ ($3{,}600$ reads, $U_1=+.00082$) five-program feedback-panel expansions in \tab{tab:dose}. Across the eight source chains ($20{,}000$ bootstrap resamples, seed $2026122301$), \texttt{Extra60} achieved mean $U_2=+.00199$ ($\mathrm{SE}=.00477$, 95\% CI $[-.00758, +.00990]$; $5/8$ positive chains) on Qwen and $+.00366$ ($\mathrm{SE}=.00723$, 95\% CI $[-.01034, +.01623]$; $5$ positive, $2$ zero-tied, $1$ negative chain) on DeepSeek, while the paired gain \texttt{Extra60} minus \texttt{Original} averaged $+.00919$ ($\mathrm{SE}=.00661$, 95\% CI $[-.00361, +.02059]$) on Qwen and $+.01126$ ($\mathrm{SE}=.00763$, 95\% CI $[-.00046, +.02677]$) on DeepSeek. Because eight-chain confidence intervals still span zero, \texttt{Extra60} demonstrates directional recovery from independent finalist verification on locked archives rather than a population-level guarantee of positive deployment. \tab{tab:repair} summarizes the six headline replay rules and \tab{tab:g} reports all fresh-point variants.

\begin{table}[!htb]
\centering
\caption{\textbf{Summary of headline terminal selectors on fixed two-round \rec{} trajectories from \ard{}.} Entries are mean $U_2$ and realized/cap logical reads on eight disjoint evaluation starts (retaining \ard{} gives $0$).}
\label{tab:repair}
\small
\begin{tabular}{@{}lrrrr@{}}
\toprule Selection & Qwen $U_2$ & DeepSeek $U_2$ & Realized reads (Q / D) & Read cap\\\midrule
Original ($30\times 4$ per round) & $-.00720$ & $-.00760$ & 1,065.0 / 1,076.3 & 1,080\\
Archive bootstrap (\texttt{Pair-Archive}) & $-.00592$ & $-.00626$ & 1,065.0 / 1,076.3 & 1,080\\
Pooled check (\texttt{Pooled24}) & $-.00531$ & $-.00285$ & 1,059.0 / 1,041.8 & 1,080\\
Fresh check (\texttt{Fresh24}, $24\times 4$) & $-.00419$ & $-.00028$ & 1,059.0 / 1,041.8 & 1,080\\
Conservative fresh gate (\texttt{Con-Fresh24}) & $-.00227$ & $-.00195$ & 1,053.0 / 1,041.8 & 1,080\\
Expanded fresh check (\texttt{Extra60}, $+60\times 4$) & $+.00199$ & $+.00366$ & 1,470.0 / 1,481.3 & 1,560\\\bottomrule
\end{tabular}
\end{table}

\begin{table}[!htb]
\caption{\textbf{Fresh-point decisions on two-round archives.} Q and D denote Qwen and DeepSeek. Harm is the fraction below the initial ARD-Var program. Never is the zero-read choice of keeping that program.}
\label{tab:g}\centering\small\setlength{\tabcolsep}{4pt}
\begin{tabular}{@{}lrrrrrrrr@{}}
\toprule Method & $U_Q$ & $U_D$ & Harm Q & Harm D & Reads Q & Reads D & Cap Q & Cap D\\\midrule
Archive3 & -.005539 & .001701 & .300781 & .200195 & 1029.00 & 1021.75 & 1080 & 1080\\
ArchiveAll & -.005539 & .001701 & .300781 & .200195 & 1029.00 & 1021.75 & 1080 & 1080\\
Con-Fresh24 & -.002270 & -.001946 & .090820 & .066406 & 1053.00 & 1041.75 & 1080 & 1080\\
Extra60 & .001993 & .003657 & .156250 & .125000 & 1470.00 & 1481.25 & 1560 & 1560\\
ExtraPool60 & -.000280 & .004673 & .250000 & .218750 & 1470.00 & 1481.25 & 1560 & 1560\\
Fresh24 & -.004185 & -.000276 & .228516 & .158203 & 1059.00 & 1041.75 & 1080 & 1080\\
Never & .000000 & .000000 & .000000 & .000000 & 0.00 & 0.00 & 1080 & 1080\\
Original & -.007201 & -.007602 & .406250 & .500000 & 1065.00 & 1076.25 & 1080 & 1080\\
Overlap24 & -.003990 & -.001423 & .291016 & .229492 & 1059.00 & 1041.75 & 1080 & 1080\\
Pooled24 & -.005308 & -.002845 & .338867 & .277344 & 1059.00 & 1041.75 & 1080 & 1080\\
Screen & -.016091 & -.031031 & .531250 & .406250 & 879.00 & 885.75 & 1080 & 1080\\

\bottomrule
\end{tabular}
\end{table}

\paragraph{Archive scoring.}
We separately consider the full archive, successive champions, just the final winner, and the last batch with its incoming program. The initial rule remains the fallback. Pair first requires raw feedback improvement over the initial program. It resamples four start indices and 30 point indices with replacement 512 times (PCG64, seed $470401+$ block index). Programs share both draws and starts share the point draw. Rank by the lower quartile of gain and require a positive value. This is a heuristic and carries no confidence coverage interpretation. Unpaired uses a separate draw for the initial program. Vote requires gains on at least three of four starts. Tail compares errors on the union of the programs' top-three sets per start. Raw uses the full feedback mean. Ties favor earlier entries. None of these rules purchases new physical data.

\begin{table}[!htb]
\caption{\textbf{Archive candidates and scoring rules.} The designated comparison was Pair-Archive. Other scopes and scores are sensitivity checks. Columns match \tab{tab:g}. Recomputing scores costs additional CPU time even when read counts match.}
\label{tab:h}\centering\small\setlength{\tabcolsep}{3.5pt}
\begin{tabular}{@{}lrrrrrrrr@{}}
\toprule Method & $U_Q$ & $U_D$ & Harm Q & Harm D & Reads Q & Reads D & Cap Q & Cap D\\\midrule
Fresh24 & -.004185 & -.000276 & .228516 & .158203 & 1059.00 & 1041.75 & 1080 & 1080\\
Never & .000000 & .000000 & .000000 & .000000 & 0.00 & 0.00 & 1080 & 1080\\
Original & -.007201 & -.007602 & .406250 & .500000 & 1065.00 & 1076.25 & 1080 & 1080\\
Pair-Archive & -.005917 & -.006261 & .312500 & .375000 & 1065.00 & 1076.25 & 1080 & 1080\\
Pair-Champions & -.005332 & -.005951 & .312500 & .375000 & 1065.00 & 1076.25 & 1080 & 1080\\
Pair-Final & -.007855 & -.005951 & .343750 & .375000 & 1065.00 & 1076.25 & 1080 & 1080\\
Pair-LastBatch & -.005005 & -.006261 & .312500 & .375000 & 1065.00 & 1076.25 & 1080 & 1080\\
Pooled24 & -.005308 & -.002845 & .338867 & .277344 & 1059.00 & 1041.75 & 1080 & 1080\\
Raw-Archive & -.007201 & -.007602 & .406250 & .500000 & 1065.00 & 1076.25 & 1080 & 1080\\
Raw-Champions & -.007201 & -.007602 & .406250 & .500000 & 1065.00 & 1076.25 & 1080 & 1080\\
Raw-Final & -.007201 & -.007602 & .406250 & .500000 & 1065.00 & 1076.25 & 1080 & 1080\\
Raw-LastBatch & -.007201 & -.007602 & .406250 & .500000 & 1065.00 & 1076.25 & 1080 & 1080\\
Tail-Archive & .000634 & -.037902 & .375000 & .531250 & 1065.00 & 1076.25 & 1080 & 1080\\
Tail-Champions & -.006524 & -.005527 & .375000 & .406250 & 1065.00 & 1076.25 & 1080 & 1080\\
Tail-Final & -.006182 & -.005527 & .375000 & .406250 & 1065.00 & 1076.25 & 1080 & 1080\\
Tail-LastBatch & .001167 & -.033749 & .375000 & .500000 & 1065.00 & 1076.25 & 1080 & 1080\\
Unpaired-Archive & -.003840 & -.004210 & .218750 & .250000 & 1065.00 & 1076.25 & 1080 & 1080\\
Unpaired-Champions & -.003622 & -.003877 & .187500 & .250000 & 1065.00 & 1076.25 & 1080 & 1080\\
Unpaired-Final & -.003622 & -.003877 & .187500 & .250000 & 1065.00 & 1076.25 & 1080 & 1080\\
Unpaired-LastBatch & -.003840 & -.004210 & .218750 & .250000 & 1065.00 & 1076.25 & 1080 & 1080\\
Vote-Archive & -.008223 & -.008467 & .375000 & .437500 & 1065.00 & 1076.25 & 1080 & 1080\\
Vote-Champions & -.007546 & -.009116 & .343750 & .437500 & 1065.00 & 1076.25 & 1080 & 1080\\
Vote-Final & -.007546 & -.009116 & .343750 & .437500 & 1065.00 & 1076.25 & 1080 & 1080\\
Vote-LastBatch & -.008223 & -.009116 & .375000 & .437500 & 1065.00 & 1076.25 & 1080 & 1080\\

\bottomrule
\end{tabular}
\end{table}

\subsection{Prospective four-round online verification and multi-parent crossover (4K-Pilot and 4K)}\label{app:online4k}
\begin{figure}[!htbp]
\centering
\includegraphics[width=\textwidth]{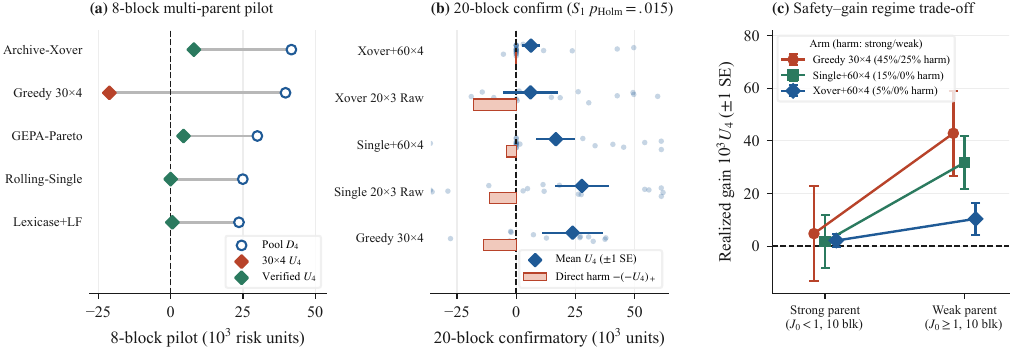}
\caption{\textbf{Online search from \ard{} on disjoint starts 8--15.} (a) Eight-block pilot. The paired $p=.03125$ compares only Lexicase with low-fidelity diversity against uniform two-parent sampling. (b) Confirmation on 20 new blocks. Points are block means, diamonds give means with one SE and bars give negative mean downside. For crossover plus review versus greedy, S1 showed a 98\% reduction in downside ($p_{\rm Holm}=.01465$) and H1 gave a gain difference of $-.01755$ ($p=.1779$). (c) Exploratory splits use terminal $J_0$ and are unavailable during search.}
\label{fig:online4k}
\end{figure}

Because offline archive replays condition on fixed candidates, we ran two prospective library-free (\base{}) four-round ($T=4$) online closed-loop studies starting from \ard{} across the four non-nuclear PDE/ODE tasks (Boltzmann freeze-out, KdV--Burgers, cubic NLS, and conserved Cahn--Hilliard) in both \texttt{qwen4-max} and \texttt{deepseek-v4-pro}, evaluating every locked trajectory on 300 separate terminal points across disjoint starts 8--15 (\fig{fig:online4k}). In standard single-stage search (\texttt{Greedy-30x4}), evaluating \sch{} and \ard{} plus 16 candidate slots on static $30\times 4$ feedback consumes up to $240+480\times 4=2{,}160$ \sch{}-inclusive reads ($2{,}040$ reads including the initial parent but excluding the schedule). In two-stage online tracks, rounds 1--2 screen on $20\times 3$ Panel~A (points 0--19, starts 0--2, exact $2/20=10\%$ tail quantile) and rounds 3--4 roll to overlapping $20\times 3$ Panel~B (points 10--29, starts 0--2, re-evaluating \ard{} and the top two Panel-A archive survivors across the 30-point union; $\le 1{,}200$ screening reads), reserving points 30--89 across fresh starts 4--7 ($60\times 4$, $+720$ reads including \sch{}, total $\le 1{,}920\le 2{,}040$ reads) for the finalist check using the \texttt{Con-Fresh24} decision rule on 60 points ($\ge 3/4$ confirmation starts and $\bar g-\mathrm{SE}(g)>0$, else retain \ard{}). All multi-parent prompts cap visible context at five programs (\ard{} anchor, two breeding parents with scalar and per-start risks, and up to two non-duplicate recent proposals) while the identities and history shown depend on the generator (\ap{app:prompts}).

\paragraph{Stage-1 exploratory multi-parent pilot (4K-Pilot, 320 calls, 8 blocks).}
On eight fresh blocks ($4$ tasks $\times 2$ replicates, zero collisions against $251{,}968$ prior parameter hashes; $1{,}275/1{,}280=99.61\%$ valid slots), we compared five online tracks yielding nine raw/verified arms (\tab{tab:online4k_arms}, Panel~A): \texttt{Greedy-30x4}, single-parent \texttt{Rolling-Single}, uniform two-parent \texttt{Archive-Xover} (sampling two distinct valid archive parents at random; Slots 1--2 crossover, Slots 3--4 mutation), \texttt{GEPA-Pareto} (3-start nondominated Pareto specialists), and \texttt{Lexicase+LF} ($\kappa=0.75$ MAD $\epsilon$-lexicase specialist paired with a zero-HF 500-point low-fidelity 12-step $\mathrm{Jaccard}<0.65$ minimax-gain specialist). Crossover slots 1--2 achieved $72.2\%$ objective dual-parent AST/feature inheritance ($54.9\%$ unique AST subtrees vs.\ $39.6\%$ in mutation slots 3--4), yet fitness-filtered multi-parent selectors failed the preregistered pilot discovery gate: $D_4$ ordered inversely to Stage-1 selection pressure (\texttt{Archive-Xover} $.04179 > \texttt{GEPA-Pareto}\ .03001 > \texttt{Rolling-Single}\ .02497 > \texttt{Lexicase+LF}\ .02364$; paired \texttt{Lexicase+LF} minus \texttt{Archive-Xover} $-.01814$, $1\text{--}7$ blocks, sign-flip $p=.03125$). Per pilot stopping rules, heuristic multi-parent selectors were retired rather than scaled.

\begin{table}[!htbp]
\centering\scriptsize\setlength{\tabcolsep}{3.4pt}
\caption{\textbf{Prospective four-round online closed-loop studies from \ard{} on disjoint evaluation starts 8--15.} Panel~A summarizes all nine arms of the 8-block, 5-track pilot ($320$ calls, $n=16$ trajectories/arm). Panel~B summarizes the preregistered 20-block, 3-track confirmatory study ($480$ calls, $n=40$ trajectories/arm overall, $n=20$ per model and per initial-strength regime). Reads include all \sch{} reference evaluations on visited cells.}
\label{tab:online4k_arms}
\begin{tabular}{@{}llrrrrrrrrr@{}}
\toprule
Stratum & Evaluation arm & $n$ & $J_0$ & $D_4$ & $R_4$ & $U_4$ & Direct & Harm & Win & Reads (Cap)\\\midrule
\multicolumn{11}{@{}l}{\emph{Panel A: Eight-block exploratory multi-parent pilot (4K-Pilot, 320 requests, 1,275/1,280 valid slots)}}\\
Pilot (8 blk) & \texttt{A\_Greedy\_Fixed30x4} & 16 & .98115 & .03975 & .06096 & $-.02121$ & .02713 & 75.0\% & 18.8\% & 2,145.0 (2,160)\\
Pilot (8 blk) & \texttt{B\_RollingGreedy\_Raw} & 16 & .98115 & .02497 & .03527 & $-.01029$ & .02034 & 56.3\% & 37.5\% & 1,185.0 (1,200)\\
Pilot (8 blk) & \texttt{C\_RollingGreedy\_Verify} & 16 & .98115 & .02497 & .02497 & $+.00000$ & .00000 & 0.0\% & 0.0\% & 1,860.0 (1,920)\\
Pilot (8 blk) & \texttt{D\_ArchiveXover\_Raw} & 16 & .98115 & .04179 & .03956 & $+.00223$ & .01183 & 37.5\% & 56.3\% & 1,185.0 (1,200)\\
Pilot (8 blk) & \texttt{E\_ArchiveXover\_Verify} & 16 & .98115 & .04179 & .03375 & $+.00804$ & .00000 & 0.0\% & 18.8\% & 1,860.0 (1,920)\\
Pilot (8 blk) & \texttt{F\_GEPAPareto\_Raw} & 16 & .98115 & .03001 & .04241 & $-.01240$ & .02477 & 50.0\% & 37.5\% & 1,186.9 (1,200)\\
Pilot (8 blk) & \texttt{G\_GEPAPareto\_Verify} & 16 & .98115 & .03001 & .02556 & $+.00445$ & .00227 & 6.3\% & 18.8\% & 1,816.9 (1,920)\\
Pilot (8 blk) & \texttt{H\_LexicaseLF\_Raw} & 16 & .98115 & .02364 & .04540 & $-.02176$ & .03240 & 37.5\% & 43.8\% & 1,192.5 (1,200)\\
Pilot (8 blk) & \texttt{I\_LexicaseLF\_Verify} & 16 & .98115 & .02364 & .02305 & $+.00060$ & .00000 & 0.0\% & 6.3\% & 1,777.5 (1,920)\\\midrule
\multicolumn{11}{@{}l}{\emph{Panel B: Twenty-block preregistered three-track confirmatory study (4K, 480 requests, 1,912/1,920 valid slots)}}\\
All 20 blk & \texttt{Arm1\_Greedy\_30x4} & 40 & .99817 & .06213 & .03834 & $+.02380$ & .01380 & 35.0\% & 65.0\% & 2,136.0 (2,160)\\
All 20 blk & \texttt{Arm2a\_Single\_20x3\_Raw} & 40 & .99817 & .06437 & .03663 & $+.02774$ & .01128 & 25.0\% & 70.0\% & 1,182.0 (1,200)\\
All 20 blk & \texttt{Arm2b\_Single\_20x3\_Verify} & 40 & .99817 & .06437 & .04764 & $+.01673$ & .00425 & 7.5\% & 32.5\% & 1,866.0 (1,920)\\
All 20 blk & \texttt{Arm3a\_ArchiveXover\_Raw} & 40 & .99817 & .05321 & .04721 & $+.00600$ & .01815 & 32.5\% & 60.0\% & 1,197.0 (1,200)\\
All 20 blk & \texttt{Arm3b\_ArchiveXover\_Verify} & 40 & .99817 & .05321 & .04697 & $+.00625$ & .00027 & 2.5\% & 17.5\% & 1,863.0 (1,920)\\\midrule
Qwen4-Max & \texttt{Arm1\_Greedy\_30x4} & 20 & .99817 & .05886 & .03727 & $+.02159$ & .01069 & 30.0\% & 70.0\% & 2,112.0 (2,160)\\
Qwen4-Max & \texttt{Arm2b\_Single\_20x3\_Verify} & 20 & .99817 & .06365 & .04842 & $+.01523$ & .00506 & 10.0\% & 35.0\% & 1,899.0 (1,920)\\
Qwen4-Max & \texttt{Arm3b\_ArchiveXover\_Verify} & 20 & .99817 & .06045 & .05635 & $+.00410$ & .00054 & 5.0\% & 15.0\% & 1,881.0 (1,920)\\
DeepSeek-V4 & \texttt{Arm1\_Greedy\_30x4} & 20 & .99817 & .06541 & .03940 & $+.02601$ & .01692 & 40.0\% & 60.0\% & 2,160.0 (2,160)\\
DeepSeek-V4 & \texttt{Arm2b\_Single\_20x3\_Verify} & 20 & .99817 & .06508 & .04686 & $+.01822$ & .00343 & 5.0\% & 30.0\% & 1,833.0 (1,920)\\
DeepSeek-V4 & \texttt{Arm3b\_ArchiveXover\_Verify} & 20 & .99817 & .04597 & .03758 & $+.00839$ & .00000 & 0.0\% & 20.0\% & 1,845.0 (1,920)\\\midrule
Strong ($J_0<1$) & \texttt{Arm1\_Greedy\_30x4} & 20 & .97002 & .04268 & .03793 & $+.00475$ & .01933 & 45.0\% & 55.0\% & 2,142.0 (2,160)\\
Strong ($J_0<1$) & \texttt{Arm2b\_Single\_20x3\_Verify} & 20 & .97002 & .03375 & .03204 & $+.00171$ & .00849 & 15.0\% & 15.0\% & 1,839.0 (1,920)\\
Strong ($J_0<1$) & \texttt{Arm3b\_ArchiveXover\_Verify} & 20 & .97002 & .02971 & .02760 & $+.00212$ & .00054 & 5.0\% & 10.0\% & 1,879.5 (1,920)\\
Weak ($J_0\ge 1$) & \texttt{Arm1\_Greedy\_30x4} & 20 & 1.02632 & .08159 & .03874 & $+.04285$ & .00828 & 25.0\% & 75.0\% & 2,130.0 (2,160)\\
Weak ($J_0\ge 1$) & \texttt{Arm2b\_Single\_20x3\_Verify} & 20 & 1.02632 & .09499 & .06325 & $+.03174$ & .00000 & 0.0\% & 50.0\% & 1,893.0 (1,920)\\
Weak ($J_0\ge 1$) & \texttt{Arm3b\_ArchiveXover\_Verify} & 20 & 1.02632 & .07671 & .06633 & $+.01038$ & .00000 & 0.0\% & 25.0\% & 1,846.5 (1,920)\\\bottomrule
\end{tabular}
\end{table}

\paragraph{Stage-2 preregistered 20-block confirmation (4K, 480 calls, 20 blocks).}
On 20 fresh isolated blocks ($4$ tasks $\times 5$ replicates, $17{,}800$ points verified disjoint from all $266{,}208$ historical and pilot parameter fingerprints; $1{,}912/1{,}920=99.58\%$ valid slots; $72.1\%$ dual-parent AST/feature inheritance and $50.8\%$ unique AST subtrees in crossover slots 1--2 vs.\ $37.1\%$ in slots 3--4), \tab{tab:online4k_arms} (Panel~B) and \tab{tab:online4k_tests} establish three results:
\begin{enumerate}
\item \textbf{Reduction in direct harm ($S_1$):} Reallocating online reads to fund an independent $60\times 4$ confirmation gate cut harmful deployments from $35.0\%$ (\texttt{Greedy-30x4}) to $7.5\%$ (\texttt{Single-20x3-Verify}) and $2.5\%$ (\texttt{ArchiveXover-20x3-Verify}: $0/20$ DeepSeek, $1/20$ Qwen), reducing mean direct harm $(-U_4)_+$ by $98.0\%$ ($.01380\to .00027$, $\Delta=+.01353$, $10\text{--}1$ with $9$ zero-harm ties, raw $2^{20}$ sign-flip $p=.00488$, Holm-adjusted $p=.01465$; Holm sign-test $p=.03516$), while achieving $U_4>0$ in both models under $12.6\%\text{--}12.8\%$ fewer mean reads ($1{,}866/1{,}863$ vs.\ $2{,}136$).
\item \textbf{Mean deployment and exploratory strata.} H1 compares 3b against greedy ($-.01755$, 8 wins and 12 losses, $p=.1779$). The single-parent contrast was $-.00707$ ($p=.4986$). The two terminal strata each contain ten physical blocks and twenty model paths. For $J_0<1$, raw single and pair gains were $-.00501$ and $-.02790$. Review yielded $+.00171$ for 2b (15\% harm, mean downside $.00849$) and $+.00212$ for 3b (5\%, $.00054$). Greedy gave $+.00475$ with 45\% harm. For $J_0\ge1$, raw gains were $+.06049$ and $+.03990$, falling to $+.03174$ and $+.01038$ for 2b and 3b, both with zero observed harm. Greedy yielded $+.04285$. This split conditions on terminal information.
\item \textbf{Discovery and verification contrasts.} Crossover discovery trailed single-parent discovery in 14/20 blocks (S2, $-.01116$, 95\% interval $[-.02053,-.00236]$, raw $p=.02800$, Holm $.05599$). The verified gain contrast was $-.01048$ (S3, Holm $.15405$). Using all 16 starts, including feedback starts, changed S2 to $-.01006$ (Holm $.01535$) and H1 to $-.02533$ ($p=.03963$). Both are sensitivity estimates. Parent selection, retained history, slot roles and prompt wording all differ across generators.
\end{enumerate}

\begin{table}[!htbp]
\centering\scriptsize\setlength{\tabcolsep}{2.2pt}
\caption{\textbf{Preregistered 20-block confirmatory statistical tests for four-round online search (4K).} Each unit averages Qwen4-Max and DeepSeek-V4-Pro within one independent non-nuclear PDE/ODE block ($B=20$). Flip $p$ enumerates all $2^{20}=1{,}048{,}576$ paired sign flips exactly; Holm adjusts $S_1\text{--}S_3$ within each panel.}
\label{tab:online4k_tests}
\begin{tabular}{@{}lllrrrrrrrrr@{}}
\toprule
Panel & Role & Contrast & Mean & SE & $+/-/\text{tie}$ & Flip $p$ & Holm $p$ & Sign $p$ & Rank $p$ & 95\% CI & $\mathrm{MDE}_{80}$\\\midrule
Disj.~8 & Prim.~$H_1$ & $U_4$: \texttt{Xover+60x4} $-$ \texttt{Greedy-30x4} & $-.01755$ & .01254 & 8/12/0 & .17792 & .17792 & .50344 & .21617 & $[-.04186, +.00624]$ & .03706\\
Disj.~8 & Sec.~$S_1$ & Direct harm: \texttt{30x4} $-$ \texttt{Xover+60x4} & $+.01353$ & .00578 & 10/1/9 & .00488 & \textbf{.01465} & .01172 & .00684 & $[+.00426, +.02602]$ & .01708\\
Disj.~8 & Sec.~$S_2$ & $D_4$: \texttt{Xover-20x3} $-$ \texttt{Single-20x3} & $-.01116$ & .00477 & 6/14/0 & .02800 & .05599 & .11532 & .03623 & $[-.02053, -.00236]$ & .01408\\
Disj.~8 & Sec.~$S_3$ & $U_4$: \texttt{Xover+60x4} $-$ \texttt{Single+60x4} & $-.01048$ & .00701 & 4/9/7 & .15405 & .15405 & .26685 & .14648 & $[-.02440, +.00249]$ & .02070\\
Disj.~8 & Desc. & $U_4$: \texttt{Xover+60x4} vs.\ $0$ (keep \ard{}) & $+.00625$ & .00333 & 5/1/14 & .09375 & -- & .21875 & .09375 & $[+.00064, +.01330]$ & .00985\\
Disj.~8 & Desc. & $U_4$: \texttt{Single+60x4} $-$ \texttt{Greedy-30x4} & $-.00707$ & .01021 & 10/10/0 & .49864 & -- & 1.0000 & .59582 & $[-.02664, +.01185]$ & .03017\\\midrule
Full 16 & Sens.~$H_1$ & $U_4$: \texttt{Xover+60x4} $-$ \texttt{Greedy-30x4} & $-.02533$ & .01150 & 6/14/0 & .03963 & .03963 & .11532 & .09731 & $[-.04811, -.00404]$ & .03396\\
Full 16 & Sens.~$S_1$ & Direct harm: \texttt{30x4} $-$ \texttt{Xover+60x4} & $+.00736$ & .00319 & 7/1/12 & .02344 & \textbf{.04688} & .07031 & .02344 & $[+.00196, +.01396]$ & .00941\\
Full 16 & Sens.~$S_2$ & $D_4$: \texttt{Xover-20x3} $-$ \texttt{Single-20x3} & $-.01006$ & .00358 & 6/13/1 & .00512 & \textbf{.01535} & .16707 & .01407 & $[-.01733, -.00382]$ & .01058\\
Full 16 & Sens.~$S_3$ & $U_4$: \texttt{Xover+60x4} $-$ \texttt{Single+60x4} & $-.01259$ & .00689 & 4/9/7 & .07935 & .07935 & .26685 & .12720 & $[-.02684, -.00096]$ & .02034\\\bottomrule
\end{tabular}
\end{table}

\tab{tab:h} retains the alternatives even when they outperform a selected comparison on one model. Tail-Archive, for example, gave a small positive average for Qwen and a large negative one for DeepSeek. A single Lepton block contributed $-0.78642$ to the latter set of block scores. Omitting that block still leaves mean $-0.01376$. Pair-Archive retained $79.92\%$ and $92.13\%$ of the original positive gains, computed by summing the smaller positive part in each paired block and dividing by the original sum of positive parts. Both mean gains remained negative. These failures concern particular decision rules at the stated budgets. They do not rule out better ways of using the same data. \tab{tab:mechanisms} synthesizes what our locked contrasts empirically identify across nine candidate mechanisms behind the Discovery--Deployment Gap versus what remains open for prospective multi-round experiments.

\begin{table}[!htbp]
\centering\scriptsize\setlength{\tabcolsep}{3.5pt}
\caption{\textbf{Mechanism disentanglement for the Discovery--Deployment Gap across locked experimental contrasts.} Separates mechanisms directly identified by controlled interventions/replays from partially confounded or open hypotheses.}
\label{tab:mechanisms}
\begin{tabular}{@{}>{\raggedright\arraybackslash}p{.22\textwidth}>{\raggedright\arraybackslash}p{.38\textwidth}>{\raggedright\arraybackslash}p{.15\textwidth}>{\raggedright\arraybackslash}p{.18\textwidth}@{}}
\toprule
Candidate mechanism & Empirical test in locked archives & Status & Boundary / open piece\\\midrule
1.~Finite-panel feedback variance & Nested $30\times 4\to 60\times 8\to 90\times 8$ draws on fixed G1 pool (\tab{tab:dose}); \texttt{Screen} ($-.0161/-.0310$) vs.\ \texttt{Extra60} ($+.0020/+.0037$, \tab{tab:g}) & \textbf{Identified} (primary driver near strong parents) & Panel-expansion gains in 4E-Diag+ concentrate in nuclear tasks.\\
2.~Winner's curse \& batch multiplicity & $21/32$ two-round pools beat \ard{} while greedy pick loses ($-.0072/-.0076$, \tab{tab:p}); worked Lepton slot reversal (\tab{tab:worked}) & \textbf{Identified} (matches Theorem~\ref{thm:select}) & Single-batch size fixed at 4 slots per request.\\
3.~Non-refreshing \& stagnant-pool churn & In 4I, $246/384$ non-refreshing branches ($Y_2=0$) yield $81.1\%$ of negative $\Delta U_2$ mass, including $130$ strictly stagnant batches vs.\ $W$ ($40.0\%$ harm, $69.3\%$ loss; \tab{tab:three_regimes}) & \textbf{Identified} (dominant Round-2 loss) & Online stopping rule without extra reads remains unresolved.\\
4.~Adaptive holdout reuse across rounds & \texttt{Overlap24} (fresh pts, reused starts 0--3: $-.0040/-.0014$) vs.\ \texttt{Fresh24} (fresh pts \& starts 4--7: $-.0042/-.0003$) vs.\ \texttt{Original} ($-.0072/-.0076$) & \textbf{Identified} (fresh points cut loss more than fresh starts) & Fixed 2-round archive; online adaptive drift at $T>2$ untested.\\
5.~Entering parent strength vs.\ headroom & Within-block baseline reversal (Scalar \ard{}$<$Hybrid vs.\ Lepton Hybrid$<$\ard{}) flips which parent suffers $U_1<0$; 4J-2 $J_0$ order (\tab{tab:tasks4j}) & \textbf{Partially identified} & Parent syntax, task headroom, and $J_0$ in $U=J_0-J_t$ co-vary; needs 4-tier within-task ladder.\\
6.~Search-space saturation & 240-slot union beats \ard{} in $29/32$ blocks ($.8844$ vs.\ $.9159$); 4I Round~2 still refreshes $B$ in $35.9\%$ of branches & \textbf{Refuted} as primary bottleneck & Diminishing marginal $Y_t$ beyond $T=6$ remains untested.\\
7.~Macro-induced behavioral collapse & \rec{} vs.\ \flatlib{} Jaccard overlap ($.437$ vs.\ $.401$) is smaller than natural identical-library noise ($.152$, \ap{app:transfer}) & \textbf{Not detected} at $N=8$ & Effective rank slightly lower ($1.067$ vs.\ $1.092$).\\
8.~Source-to-target library bias mismatch & 4J-2 prospective PDEs: \base{} beats self-recursive $D_2$ from \ard{} in $8/8$ chains ($.0934$ vs.\ $.0752$, \tab{tab:cross4j}); \sch{}-trained macros emphasize $f_7,f_8,f_9$ (\ap{app:catalog}) & \textbf{Post hoc cue} (consistent across both builders) & Exploratory contrast; requires preregistered \ard{}-anchored distillation test.\\
9.~Ancestor catalysis / error compounding & 4I randomized $W$ vs.\ $P$ editing under shared history ($\Delta Y_2=-.00081, p=.457$, 192 pairs); harmed G1 stratum ($n=90$) fails to rebound (\tab{tab:imm}) & \textbf{Identified} at $T=2$ ($\mathrm{MDE}_{80}=.0036$) & Multi-generation ($T=4..8$) compounding under online gating open.\\\bottomrule
\end{tabular}
\end{table}

\section{Randomized edit experiment}\label{app:fork}
\subsection{Fresh blocks and assignment}
For each chain and target, draw 530 parameters with seed $1470921+100c+d$ and a separate set of 300 with seed increment 2000. Use seed vector $(1470951,c,d)$ to sample 48 distinct candidate indices without replacement, split into twelve four-point designs (indices 0--11). The first four (indices 0--3) are used for feedback and the remaining eight (indices 4--11) provide strictly disjoint terminal scoring (unlike the 16-design cohorts in 4C/4E/4F/4J-2, which held indices 4--7 as an eight-start feedback-expansion reserve and scored disjoint terminal performance on indices 8--15). In total this gives $32(500+30+300)=26,560$ parameter rows. The parameter sets were screened against the earlier registry. These are fresh parameter realizations for the same four tasks. The first round is shared within a model and block. Libraries learned before this experiment are frozen.

The first response uses no macros. For the next pair, provide the same library and append the following instruction to both requests.
\begin{quote}\small\ttfamily
Edit the parent specified by edit\_index. Zero refers to initial, 1 through 4 refer to the corresponding previous slots. Follow this assignment even if another program has a lower feedback score.
\end{quote}
The initial program and feedback, previous four source--feedback pairs, generation number and edit index form the dynamic input. Invalid previous slots are null. We retain the full history even in the original-parent condition. Thus an apparent winner can influence both branches. The intervention measures an instruction effect when that information is visible. It cannot measure what would happen if we hid the winner, forced a particular code change or trained the model from scratch.

\begin{algorithm}[!htb]
\caption{Paired editing and deferred terminal scoring}\label{alg:fork}
\begin{algorithmic}[1]
\FOR{each model, chain and transfer task}
\STATE Set $P$ to ARD-Var and request one four-slot batch $A_1$ with no macros.
\STATE Score valid slots on feedback and let $W$ minimize feedback over $P$ and $A_1$.
\FOR{each of Recursive, Reset and Flat in the assigned queue}
\STATE Assign $P$ and $W$ randomly to the two request positions for this history and library.
\FOR{each position}
\STATE Request four proposals conditioned on the shared history and assigned edit index.
\STATE Choose a deployment program over $P$, $A_1$ and the current branch's proposals using feedback.
\STATE Record the proposals, valid slots, assignments and selected indices.
\ENDFOR
\ENDFOR
\ENDFOR
\STATE Lock records for all blocks before opening terminal evaluation.
\STATE Score the archive, then compute within-pair contrasts and the prespecified sensitivity summaries.
\end{algorithmic}
\end{algorithm}

\begin{figure}[!htbp]
\centering
\includegraphics[width=.54\textwidth]{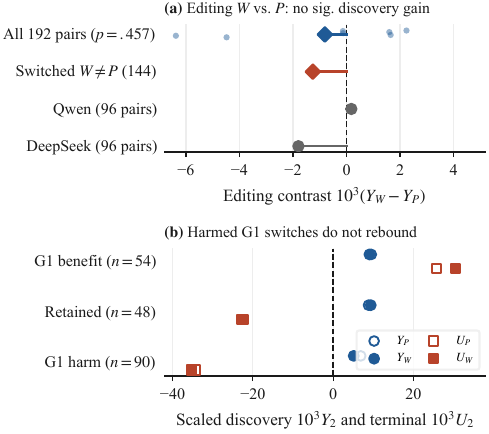}
\caption{\textbf{Randomized parent-editing contrasts and first-round outcome strata (4I).} (a)~Paired discovery contrast $10^3(Y_W-Y_P)$ across all 192 request pairs ($p=0.457$, faint dots show eight chain means), switched histories ($W\neq P$, 144 pairs), and each generator. (b)~Observational stratification by first-round outcome $J(P)-J(W)$ (\tab{tab:imm}): immediate-harm switches ($n=90$ pairs) yield neither higher second-round discovery ($Y_W$ vs.\ $Y_P$) nor deployment recovery ($U_W$ vs.\ $U_P$).}
\label{fig:bifurcation}
\end{figure}

\paragraph{Inference.}
Algorithm~\ref{alg:fork} gives the logical dependencies. The queue seed is 470927. For each pair form $d_i=Y_{i,W}-Y_{i,P}$. Under the sharp null, flipping the assignment changes the sign of the contrast. Draw independent signs $\epsilon_{bi}$ with seed 470901, and use
\[
 p=\frac{1+\sum_{b=1}^{99999}\mathbf{1}\{|\sum_i\epsilon_{bi}d_i|\geq |\sum_i d_i|-10^{-12}\}}{100000}.
\]
The counts are 45,718 exceedances for discovery and 75,269 for deployment. This tests an assignment null, conditional on the realized histories. As robustness checks, restricting the identical randomization test (seed $470901$) to the pre-randomization switched stratum ($W\neq P$, 144 pairs) yields $\Delta Y=-.00126$ ($p=.31640$) and $\Delta U=+.00120$ ($p=.70725$); clustering all three libraries within the 64 model--block histories yields $p=.53439$ for discovery and $p=.77897$ for deployment. Excluding all first-round proposals $A_1$ from the $P$-branch deployment pool so that deployment selects only over $\{P\}\cup A_2(P)$ yields mean $U=-.01677$ across all 192 $P$-branches (versus $-.01457$ over $\{P\}\cup A_1\cup A_2(P)$ and $-.01357$ under $W$-editing over $\{P\}\cup A_1\cup A_2(W)$): specifically, on the 144 switched branches ($W\neq P$, where $W\in A_1$ is removed), $\{P\}\cup A_2(P)$ averages $U=-.01478$, whereas on the 48 retained branches ($W=P$, where no member of $A_1$ beat $P$ on feedback so $W=P$ remains in $\{P\}\cup A_2(P)$), $0/48$ deployment choices change ($U=-.02276$); removing $W$ alone while keeping suboptimal $A_1\setminus\{W\}$ eligible ($\{P\}\cup(A_1\setminus\{W\})\cup A_2(P)$) yields $U=-.01794$. A claim about a population of newly trained libraries needs independent training replicates. \tab{tab:chains} gives the eight chain contrasts and \fig{fig:bifurcation} summarizes the paired contrasts and first-round outcome strata. Within a chain, each library has four tasks times two models. The row-wise interaction subtracts the Reset assignment effect from the Recursive assignment effect.

\begin{table}[!htb]
\caption{\textbf{Eight source-chain summaries for paired editing.} H1 and S1 are differences $W-P$ in additional discovery and realized gain. S2 is the Recursive minus Reset discovery contrast averaged over assignments. S3 is the interaction. The following columns give $W-P$ on discovery by library. Switches count changed first-round winners out of eight.}
\label{tab:chains}\centering\small
\begin{tabular}{@{}rrrrrrrrr@{}}
\toprule Chain & H1 & S1 & S2 & S3 & Recursive & Reset & Flat & Switches\\\midrule
0 & -.00084 & .00794 & .00179 & -.00252 & .00052 & .00304 & -.00606 & 5\\
1 & -.00014 & .01213 & .00136 & -.00320 & -.00299 & .00021 & .00237 & 8\\
2 & -.00637 & .00228 & .00291 & -.00330 & -.00810 & -.00480 & -.00622 & 5\\
3 & .00160 & -.01016 & .00038 & -.00106 & .00270 & .00376 & -.00167 & 5\\
4 & -.00448 & .01077 & -.00501 & -.00083 & -.00516 & -.00434 & -.00394 & 8\\
5 & .00224 & .00185 & -.00306 & -.00620 & -.00003 & .00616 & .00059 & 7\\
6 & .00165 & -.00939 & -.00716 & -.00336 & -.00211 & .00125 & .00580 & 5\\
7 & -.00013 & -.00747 & -.00032 & -.01134 & -.00804 & .00330 & .00436 & 5\\

\bottomrule
\end{tabular}
\end{table}
\paragraph{Conditional patterns.}
The two assignments had 152 and 150 opportunities over the original program ($P,W$ respectively). Only 74 and 64 of their pools improved on the first-round best. The program returned after both rounds beat $P$ in 64 and 65 branches. These counts have different reference programs. \tab{tab:forkfull} separates the two models by task and by library. The deployment gain in the table uses both a comparison with the first selection and a comparison with the original program. It includes identical-prompt pairs.

\begin{table}[!htb]
\caption{\textbf{Branches by model, task and library.} Task rows average over three libraries. Library rows average over four tasks. Both views summarize the same branches. New counts strict pool records over G1, worse and better count changes relative to the G1 deployment.}
\label{tab:forkfull}
\centering\small\setlength{\tabcolsep}{4pt}
\begin{tabular}{@{}lllrrrrrrr@{}}
\toprule Model & Group & Edit & $N$ & $Y_2$ & $\Delta U_2$ & $U_2$ & New & Worse & Better\\\midrule
DeepSeek & Freezeout & P & 24 & .00728 & .01629 & -.00680 & 11 & 2 & 5\\
DeepSeek & Freezeout & W & 24 & .00260 & .00740 & -.01569 & 6 & 2 & 7\\
DeepSeek & KdV & P & 24 & .00685 & -.01279 & -.02791 & 10 & 11 & 3\\
DeepSeek & KdV & W & 24 & .00642 & -.00926 & -.02438 & 10 & 8 & 3\\
DeepSeek & Lepton & P & 24 & .01909 & -.01301 & -.00381 & 14 & 7 & 5\\
DeepSeek & Lepton & W & 24 & .01117 & -.00210 & .00710 & 7 & 6 & 5\\
DeepSeek & Scalar & P & 24 & .00326 & -.01617 & -.03032 & 5 & 4 & 2\\
DeepSeek & Scalar & W & 24 & .00910 & -.01980 & -.03395 & 9 & 5 & 4\\
Qwen & Freezeout & P & 24 & .00109 & -.00444 & .01937 & 5 & 4 & 4\\
Qwen & Freezeout & W & 24 & .00122 & -.01143 & .01238 & 3 & 9 & 1\\
Qwen & KdV & P & 24 & .00833 & -.00023 & -.00548 & 9 & 4 & 5\\
Qwen & KdV & W & 24 & .00327 & -.00303 & -.00828 & 5 & 5 & 7\\
Qwen & Lepton & P & 24 & .01455 & -.00556 & -.02464 & 12 & 5 & 6\\
Qwen & Lepton & W & 24 & .01604 & -.00815 & -.02723 & 14 & 5 & 5\\
Qwen & Scalar & P & 24 & .00429 & -.02525 & -.03693 & 8 & 12 & 5\\
Qwen & Scalar & W & 24 & .00845 & -.00682 & -.01851 & 10 & 8 & 9\\
DeepSeek & Flat & P & 32 & .01060 & -.01183 & -.02262 & 15 & 9 & 3\\
DeepSeek & Flat & W & 32 & .00880 & -.00148 & -.01227 & 11 & 3 & 7\\
DeepSeek & I4 & P & 32 & .00878 & -.01062 & -.02141 & 13 & 10 & 4\\
DeepSeek & I4 & W & 32 & .00464 & -.00833 & -.01913 & 10 & 7 & 7\\
DeepSeek & Reset & P & 32 & .00798 & .00320 & -.00760 & 12 & 5 & 8\\
DeepSeek & Reset & W & 32 & .00854 & -.00800 & -.01880 & 11 & 11 & 5\\
Qwen & Flat & P & 32 & .00691 & -.01148 & -.01453 & 14 & 10 & 5\\
Qwen & Flat & W & 32 & .00752 & -.00973 & -.01278 & 12 & 11 & 7\\
Qwen & I4 & P & 32 & .00759 & -.00957 & -.01262 & 11 & 6 & 8\\
Qwen & I4 & W & 32 & .00593 & -.00066 & -.00371 & 7 & 6 & 8\\
Qwen & Reset & P & 32 & .00670 & -.00556 & -.00861 & 9 & 9 & 7\\
Qwen & Reset & W & 32 & .00829 & -.01169 & -.01474 & 13 & 10 & 7\\

\bottomrule
\end{tabular}
\end{table}

\begin{table}[!htb]
\caption{\textbf{Observational stratification by first-round outcome (4I).} Pairs grouped post hoc by immediate first-round gain $J(P)-J(W)$. Immediate-harm replacements ($30/48$ switches, 90 pairs) neither produce higher second-round discovery under $W$ nor recover in terminal deployment.}
\label{tab:imm}\centering\small
\begin{tabular}{@{}lrrrrrrr@{}}
\toprule First-round stratum & Pairs & Mean $J(P)-J(W)$ & $Y_W$ & $Y_P$ & $\Delta Y$ & $U_W$ & $U_P$\\\midrule
Immediate benefit ($W$ better) & 54 & $+.03780$ & .00904 & .00950 & $-.00046$ & $+.03045$ & $+.02574$\\
Immediate harm ($W$ worse) & 90 & $-.03745$ & .00513 & .00687 & $-.00174$ & $-.03528$ & $-.03438$\\
Retained ($W=P$, identical prompt) & 48 & $.00000$ & .00936 & .00881 & $+.00055$ & $-.02239$ & $-.02276$\\\bottomrule
\end{tabular}
\end{table}

\paragraph{Visible-history AST subtree overlap audit.}
Because both branches in 4I receive the shared Round-1 `[source, feedback]` history, $A_2(P)$ can in principle borrow subexpressions from visible $W$ (\texttt{AUDIT\_4I\_HISTORY\_BORROW.csv}). Across the $144$ switched pairs ($W\neq P$), valid $A_2(W)$ slots retained a $W$-unique AST subtree ($\ge3$ nodes absent from non-winning $A_1\setminus\{W\}$) more often than $A_2(P)$ slots ($56.9\%$ vs.\ $39.1\%$; overlap with non-winner-unique subtrees was $22.4\%$ vs.\ $22.8\%$), and on the $50/144$ switched pairs where zero $A_2(P)$ proposals contained any $W$-unique subtree, $Y_W-Y_P$ remained indistinguishable from zero ($+.00090$, sign-flip $p=.7580$; $+.00098$, $p=.7574$ on $46$ pairs with zero overlap with any $W$ subtree).
\paragraph{Bridging theoretical stagnant pools and empirical non-refreshing branches.}
Theorem~\ref{thm:select}(1) models a \emph{strictly stagnant} pool in which every challenger has higher true risk than the reference incumbent ($\delta_k>0$), whereas \tab{tab:joint} classifies a second-round branch as \emph{non-refreshing} ($Y_2=0$) whenever its proposals $A_2$ fail to beat the first-round pool record $B_1=\min_{\pi\in\{P\}\cup A_1}J(\pi)$. Because $B_1$ can already improve on initial $P=\ard{}$ ($D_1>0$) or strictly beat an imperfect first-round feedback winner $W$ ($B_1<J(W)$), $Y_2=0$ does not imply $\delta_k\ge 0$, so the $81.1\%$ non-refreshing share of negative Round-2 deployment magnitude must not be read as a direct verification of Theorem~\ref{thm:select}(1) alone. Using the raw terminal scores of all valid candidates across all 384 branches (\texttt{anc/data/4i\_branches\_3regime\_audit.csv}), \tab{tab:three_regimes} decomposes the 384 branches under both reference incumbents:
\begin{enumerate}
\item \textbf{Round-2 batch $A_2$ relative to entering incumbent $W$ (Panel~A):} Because $W$ already minimizes feedback over $\{P\}\cup A_1$, Round~2 changes deployment only when some $\pi\in A_2$ beats $W$ on feedback. The 246 non-refreshing branches ($Y_2=0$) split into 130 \emph{strictly stagnant} Round-2 batches ($\min_{\pi\in A_2}J(\pi)\ge J(W)$, matching Theorem~\ref{thm:select}(1) with $\pi_0=W$), which produced $0$ improvements, $52/130$ ($40.0\%$) harmful switches, mean Round-2 direct harm $.02722$ ($69.3\%$ of all negative Round-2 deployment magnitude), and mean best-challenger deficit $+.06009$ (mean candidate deficit $+.19277$); versus 116 \emph{non-refreshing recovery-eligible} batches ($B_1\le\min_{\pi\in A_2}J(\pi)<J(W)$), which supplied all $35$ non-refreshing recoveries alongside $18/116$ ($15.5\%$) downward switches ($\Delta U_2=+.00318$, $11.7\%$ of negative Round-2 mass); alongside 138 \emph{record-refreshing} batches ($Y_2>0$: $41$ better, $27/138=19.6\%$ worse, $\Delta U_2=+.00308$, $18.9\%$ of negative mass).
\item \textbf{Cumulative two-round pool $A_1\cup A_2$ relative to initial parent $P=\ard{}$ (Panel~B):} Across all eight two-round proposals, 82 branches were \emph{strictly stagnant relative to $P$} ($D_2=0$, every candidate in $A_1\cup A_2$ having $J(\pi)\ge J(P)$): $67/82$ ($81.7\%$) deployed a program strictly worse than $P$, yielding mean two-round loss $U_2=-.05180$ (direct harm $.05180$, $43.8\%$ of total cumulative harm below $P$; best Round-2 deficit $+.06475$, mean deficit $+.19899$). Notably, in $9$ of these $82$ strictly stagnant cumulative pools, Round~2 replaced a severely overfit Round-1 winner $W$ ($J(W)\gg J(P)$) with a milder suboptimal Round-2 candidate ($J(P)\le J(\hat{\pi}_2)<J(W)$), empirically illustrating why heterogeneous deficits $\delta_k$ in Theorem~\ref{thm:select}(1) allow an extra stagnant draw to reduce realized loss on some paths even while cumulative false-replacement probability against $P$ reaches $81.7\%$.
\end{enumerate}

\begin{table}[!htb]
\centering\scriptsize\setlength{\tabcolsep}{2.2pt}
\caption{\textbf{Three-regime mechanism decomposition across all 384 branches in 4I.} Separates strictly stagnant pools (Theorem~\ref{thm:select}(1)) from non-refreshing branches with improving candidates ($Y_2=0$) and record-refreshing branches ($Y_2>0$), evaluated both for Round-2 batch $A_2$ against entering incumbent $W$ (marginal $\Delta U_2$) and for cumulative pool $A_1\cup A_2$ against initial parent $P=\ard{}$ (cumulative $U_2$). Best and mean $\delta$ average $\min_{\pi\in A_2}(J(\pi)-J(\pi_0))$ and $\mathrm{mean}_{\pi\in A_2}(J(\pi)-J(\pi_0))$ over branches with valid $A_2$ slots ($+$ means worse than $\pi_0$).}
\label{tab:three_regimes}
\begin{tabular}{@{}lrrrrrrrrrr@{}}
\toprule
Regime & $N$ & Better & Equal & Worse & Harm & Direct & Gain & Share & Best $\delta$ & Mean $\delta$\\\midrule
\multicolumn{11}{@{}l}{\emph{Panel A: Round-2 batch $A_2$ vs.\ entering incumbent $\pi_0=W$ (outcome $\Delta U_2=J(W)-J(\hat{\pi}_2)$)}}\\
1.~Strictly stagnant vs.\ $W$ ($Y_2=0,\;\min_{A_2}J\ge J(W)$) & 130 & 0 & 78 & 52 & 40.0\% & .02722 & $-.02722$ & 69.3\% & $+.06009$ & $+.19277$\\
2.~Non-refreshing, $\min_{A_2}J<J(W)$ ($B_1\le\min_{A_2}J<J(W)$) & 116 & 35 & 63 & 18 & 15.5\% & .00516 & $+.00318$ & 11.7\% & $-.03373$ & $+.02301$\\
3.~Record-refreshing ($Y_2>0,\;\min_{A_2}J<B_1\le J(W)$) & 138 & 41 & 70 & 27 & 19.6\% & .00700 & $+.00308$ & 18.9\% & $-.03953$ & $+.02085$\\\midrule
\multicolumn{11}{@{}l}{\emph{Panel B: Cumulative pool $A_1\cup A_2$ vs.\ initial parent $\pi_0=P=\textup{\ard{}}$ (outcome $U_2=J(P)-J(\hat{\pi}_2)$)}}\\
1.~Strictly stagnant cumulative pool ($D_2=0,\;\min_{A_1\cup A_2}J\ge J(P)$) & 82 & 0 & 15 & 67 & 81.7\% & .05180 & $-.05180$ & 43.8\% & $+.06475$ & $+.19899$\\
2.~Non-refreshing Round 2 with G1 gain ($D_1>0,\;Y_2=0$) & 164 & 71 & 14 & 79 & 48.2\% & .02130 & $-.00767$ & 36.1\% & $+.00543$ & $+.08329$\\
3.~Record-refreshing Round 2 ($Y_2>0,\;D_2>D_1\ge 0$) & 138 & 58 & 24 & 56 & 40.6\% & .01411 & $+.00075$ & 20.1\% & $-.03720$ & $+.02319$\\\bottomrule
\end{tabular}
\end{table}

\paragraph{Worked example.}
The opening observation is the DeepSeek Flat branch editing $P$ on chain 4, Lepton. Its first winner is also the first pool best. The second pool minimum is $.83296$ and the program selected on feedback scores $1.01051$ after rounding. This branch differs from the malformed reply on the same chain and task, which occurred for the Recursive library under assignment $W$. The example illustrates the arithmetic and was chosen after scoring. \tab{tab:worked} shows why the feedback decision reversed the ranking.

\begin{table}[!htb]
\centering\small
\caption{\textbf{One complete second-round batch.} Chain 4, Lepton, DeepSeek, Flat, assigned $P$. Programs are written in the notation of \tab{tab:features}. The model uses $o_i$ for the $i$th named macro. Feedback selected slot 1, while slot 4 minimized terminal risk.}
\label{tab:worked}
\begin{tabular}{@{}clrr@{}}
\toprule Slot & Score expression & Feedback & Terminal\\\midrule
1 & $o_0+.2f_6-.1f_4$ & .72068 &1.01051\\
2 & $\tanh(o_1+.3 f_6)f_8$ & .85017 &.96139\\
3 & $(o_2+.4f_5)/(1+.2 f_3)$ & .88827 &.94671\\
4 & $\max(o_0,o_1)(1-.05 f_4)$ & .80122 &.83296\\\bottomrule
\end{tabular}
\end{table}
Here $o_0=(1-(n-4)/11)(f_8+.55f_5+.1f_0)$, $o_1=(1-(n-4)/12)(f_8+.25f_1+.15f_5)$ and $o_2=f_7+.25f_0$. The different progress denominators are present in the stored expressions.

\begin{figure}[!htbp]
\centering
\includegraphics[width=\textwidth]{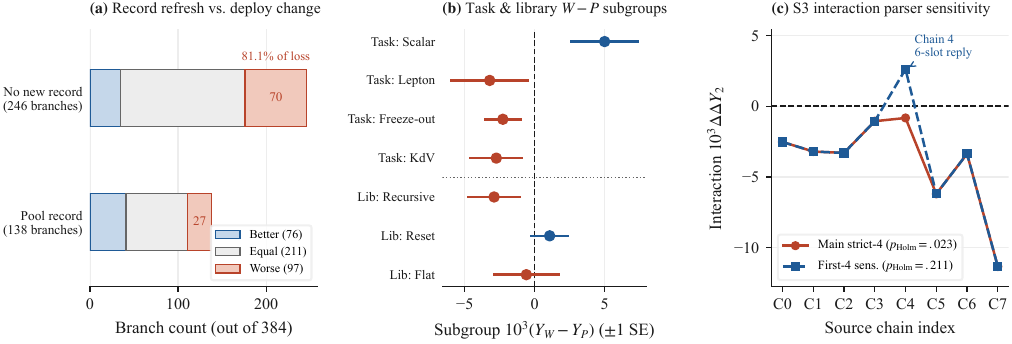}
\caption{\textbf{Branch-level loss accounting, subgroup contrasts, and parser sensitivity in randomized parent editing (4I).} (a)~Joint distribution across all 384 second-round branches (\tab{tab:joint}): the 70 branches that failed to refresh the G1 pool optimum yet switched the deployed program downward account for $81.1\%$ of total negative second-round deployment changes. (b)~Subgroup paired discovery differences $10^3(Y_W-Y_P)$ ($\pm 1$~SE across request pairs) broken down by transfer task and operator library. (c)~Chain-by-chain ($c=0\ldots 7$) library-by-parent interaction $10^3\Delta\Delta Y_2$ (S3) comparing the pre-terminal strict-4 rule ($p_{\mathrm{Holm}}=0.0234$) against retaining the first four programs of one 6-program DeepSeek reply on Chain~4 ($p_{\mathrm{Holm}}=0.2109$).}
\label{fig:fork_sensitivity}
\end{figure}

\paragraph{Formatting deviations.}
Collection stopped after 81 settled requests and the parser was extended to accept a single-key wrapper. At 138 settled requests a six-program array caused a second stop. Before generation of the terminal data we adopted the rule that a non-four response consumes four invalid slots. All existing responses remained in order without new draws. Counting the first four as eligible in sensitivity analysis changes the affected chain's interaction from $-.000827$ to $+.002620$. H1 becomes $-.000665$ ($p=.53306$), S1 remains $+.000995$, S2 becomes $-.000926$ and S3 becomes $-.003544$. The raw interaction sign-test value changes from $.00781$ to $.07031$. Holm adjustment gives the last column of \tab{tab:random}. The failure to obtain four slots is part of realized performance under the main handling rule (\fig{fig:fork_sensitivity}).

\section{Experiment accounting and reproducibility}\label{app:ledger}
\tab{tab:ledger} links the study names used in the text to archive identifiers. A slot is an assigned position, even if invalid. Valid slots can include identical programs across requests. The count of requests excludes the superseded pilot, parser tests, numerical calibration and offline replay. Folded summaries, sensitivity analyses and repeated panel draws do not generate new trajectories.
\begin{table}[!htb]
\centering\footnotesize\setlength{\tabcolsep}{1.65pt}
\caption{\textbf{Included generation runs, token usage and undiscounted API accounting.} All physics solves, GP fits and offline replays ran on CPU with zero GPU usage. Nominal cost applies undiscounted catalog tariffs (Qwen4-Max 10/30, DeepSeek-V4-Pro 12/24 CNY per million prompt/completion tokens). We reconstruct the conservative write-ahead ledger (WAL) column at 12/30 for DeepSeek and both models in 4I, otherwise 10/30 for Qwen, without cache discounts ( $^\ast$4B-Fix HTTP receipts reported 99,584 provider-cached prompt tokens, tracked with 0 WAL discount). Single-path evaluation caps (e.g., 1,080 logical reads over two rounds) are distinct from multi-branch experimental design totals. The ancillary package (\texttt{anc/}) provides per-request and per-slot ledgers verifying every row.}
\label{tab:ledger}
\begin{tabular}{@{}llrrrrrr@{}}
\toprule Archive & Request accounting & Requests & Valid / Slots & Prompt (Cached) & Completion & Nominal (CNY) & WAL (CNY)\\\midrule
4B-Fix (Q src) & $2\cdot8\cdot4\cdot6$ &384&1,533 / 1,536&297,246 (99,584$^\ast$)&131,960&6.93&6.93\\
4C & $10\cdot8\cdot4\cdot6$ &1,920&7,619 / 7,680&1,500,264 (588,800)&549,465&31.49&31.49\\
4E & $9\cdot8\cdot4\cdot(1+1+2)$ &1,152&4,604 / 4,608&666,036 (436,736)&212,288&13.03&13.03\\
4F & $4\cdot8\cdot4\cdot(1+1+2)$ &512&2,029 / 2,048&275,355 (169,728)&96,490&5.62&6.20\\
4I & $2\cdot8\cdot4\cdot(1+3\cdot2)$ &448&1,783 / 1,792&316,846 (179,200)&82,229&5.68&6.27\\
4J-1 (D src) & $2\cdot8\cdot4\cdot6$ &384&1,504 / 1,536&253,300 (98,304)&103,821&5.53&6.15\\
4J-2 ($2\times2$) & $2\cdot5\cdot8\cdot4\cdot(1+2)$ &960&3,823 / 3,840&544,760 (329,216)&182,481&10.90&11.46\\
4K-Pilot & $2\cdot5\cdot8\cdot4$ &320&1,275 / 1,280&183,431 (80,896)&79,471&4.15&4.39\\
4K (online) & $2\cdot3\cdot20\cdot4$ &480&1,912 / 1,920&269,240 (122,880)&122,125&6.25&6.61\\
4L (probe) & $2\cdot16\cdot3\cdot3$ &576&1,017 / 2,304&71,378 (0)&30,712&1.60&1.70\\
4L-Probe & $2\cdot64$ &128&474 / 512&21,166 (0)&5,356&0.37&0.39\\
4L-Confirm & $2\cdot32\cdot3\cdot3$ &1,152&4,493 / 4,608&198,266 (0)&50,394&3.49&3.68\\\midrule
Total & Twelve runs &8,416&32,066 / 33,664&4,597,288 (2,105,344$^\ast$)&1,646,792&95.05$^\dagger$&98.31$^\dagger$\\\bottomrule
\end{tabular}
\par\vspace{2pt}{\scriptsize $^\dagger$Unrounded totals are 95.046756 CNY nominal and 98.309238 CNY under conservative WAL accounting. Slot counts include repeated programs across calls.}
\end{table}

\paragraph{Model interface and collection.}
The generation identifiers are \texttt{qwen4-max} and \texttt{deepseek-v4-pro}. We used non-thinking generation at temperature $.7$ with a 1,536-token response limit in physics and 512 tokens in combinatorial studies. In six-round transfer, response 223 had an array index in explanatory text outside a single JSON fence; after a parser stop we accepted an unambiguous fenced answer without replacing the response. For matched Qwen, three slots repeated a within-batch program and one failed validation; for matched DeepSeek, seven repeated and twelve failed validation. In paired editing the common first round had 255 valid slots out of 256, and the second round yielded 512, 506 and 510 valid slots out of 512 for Flat, Recursive and Reset. In independent DeepSeek source training (4J-1), 32 of 1,536 slots were invalid or duplicate; in the $2\times2$ cross-model study (4J-2), 17 of 3,840 slots were invalid or duplicate ($3{,}823$ valid), with zero parser stops. Missing slots were never refilled by extra sampling.

\paragraph{Data flow, isolation boundaries and remaining uncertainty.}
Calibration stages (4A and 4J-0) supplied numerical checks and were retired before generation. Qwen source training (4B-Fix) preceded six-round transfer (4C), post hoc path analysis (4D), and matched-parent studies (4E, 4F); resampling (4E-Diag+) and archive analyses (4G, 4H) reused locked proposals. Randomized editing (4I; 9,120 distinct acquired high-fidelity values, 12,855 with terminal scoring; path replay agreement within $5.75\,10^{-12}$) and the cross-model extension (4J-1 and 4J-2) and four-round online physics runs (4K-Pilot, 4K; zero collisions against 266,208 historical fingerprints) used fresh parameter draws verified disjoint from all prior draws, while online combinatorial runs (4L, 4L-Probe, 4L-Confirm) verified 32,256 distinct instance hashes with post-lock terminal generation. In 4E, 4F and 4I, network workers ran in chroot/seccomp isolation; in 4B-Fix, 4J-1 and 4J-2, Python audit hooks enforced zero-denial file and socket whitelists during collection, while in 4J-2 post-lock terminal generation and scoring ordering is verified by \texttt{LOCK.json} digests and timestamps preceding \texttt{FINAL\_BEGIN.json} rather than an audit hook on the post-lock scorer. Python-level hooks cannot provide kernel-wide proof of non-access, and reported CNY totals are deterministic recomputations from token receipts rather than platform billing invoices.

Earlier exploratory work on a different task set informed design choices and contributes no outcomes here. \tab{tab:amendments} summarizes the chronological sequence of included and retired stages alongside every pre-unblinding operational amendment. Each study retains its preregistered primary test without an omnibus significance claim across their sequence. Finite numerical references, two frozen-weight models, eight chains per builder, and short horizons all bound extrapolation.

\begin{table}[!htbp]
\centering\footnotesize\setlength{\tabcolsep}{3.5pt}
\caption{\textbf{Chronological study provenance, pre-unblinding operational amendments, and evaluation isolation across 4A--4L-Confirm.} Every parser or extraction revision occurred before terminal evaluation materialization or under full regeneration without selective retention.}
\label{tab:amendments}
\begin{tabular}{@{}llp{.63\textwidth}@{}}
\toprule
Stage & Role / Cost & Pre-unblinding operational events and audit status\\\midrule
4A & Calibration (0 API) & Verified 3-level bitwise repeatability on 20 points $\times$ Tasks 0--7; retired all calibration draws before generation.\\
4B ($\_r3$) & Superseded pilot & 0/576 explicit macro calls in waves 2--4 due to missing `op0..op2` prompt listing and tight 64-node cap; retired completely from transfer.\\
4B-Fix & Qwen src (384 calls) & Explicit macro vocabulary + 104-node/180-char operator cap + progressive $50\%\to 75\%\to 100\%$ triple fallback; 91.97\% wave 2--4 macro use.\\
4C & 10-arm transfer (1,920) & Stopped at request 223 on explanatory `features[:,5]` text outside a valid JSON fence; fixed fenced-block parser and resumed remaining 1,697 calls without re-sampling; locked before 16-start scoring.\\
4D & Offline replay (0 API) & Verified exact GP rank-one vs.\ direct refit ($4.01\times 10^{-14}$), 240-slot union headroom, Jaccard overlap, and exploratory source V-Lib.\\
4E & Qwen exam (1,152) & Preflight caught chroot thread-pool import order at 0 API calls; fixed pre-isolation import, verified 1,152 mock calls, locked before 16-start scoring.\\
4E-Diag+ & Panel replay (0 API) & 32-draw nested disjoint feedback panels ($15\times 8$ to $90\times 8$) and 7-arm cross-round read allocation (709,632 steps audited, zero overruns).\\
4F & DeepSeek exam (512) & Frozen disjoint 8-start terminal panel (starts 8--15) as primary to eliminate start overlap with feedback starts 0--3; chroot/seccomp worker isolation.\\
4G / 4H & Archive replay (0 API) & Counterfactual two-stage fresh-point confirmation (`Fresh24`, `Archive3`, `Extra60`) and 512-draw paired bootstrap archive rules on locked 4E/4F pools.\\
4I & Causal edit fork (448) & Pre-terminal parser extension at call 81 (single-key dict wrapper) and strict-4 invalidation rule at call 138 (6-program reply; first-4 kept as prespecified sensitivity); 32 fresh disjoint blocks.\\
4J-0/1/2 & $2\times2$ PDEs (1,344) & Calibrated NLS and Cahn--Hilliard (0 overlap vs.\ 157,248 fingerprints); independent DeepSeek 8-chain build (87.74\% macro calls, 8/8 depth $\ge 2$); 960-call $2\times2$ cross-transfer locked $0.704$\,s before terminal scoring.\\
4K-Pilot / 4K & Online $T=4$ (800) & Blind Stage-0 protocol freeze (\texttt{081ba027\ldots}); 8-block 5-track pilot (320 calls, 0 denials, \texttt{Lexicase+LF} retired at $G_3$); preregistered 20-block 3-track confirmation (480 calls, 0 overlap vs.\ 266,208 fingerprints, 0 denials, locked before 300-point scoring).\\
4L & Online probe (576) & Retired v1 cross-tier leak at 0 calls; frozen v2b pilot gates; 295/576 five-item replies under pipe inputs left 8/32 active blocks (exploratory; raw-HTTP recovery audited in \ap{app:4l}).\\
4N-Offline & Frontier replay (0 API) & Out-of-fold 3-action selective-update frontier across 4G/4H/4K/4L (\tab{tab:4noffline}); confirmed margin $z$ dominance without standalone physics $s$ gain.\\
4L-Probe / Confirm & Online confirm (1,280) & Local pre-freeze 64-block expansion + 8-stratum matching ($\alpha_{\rm H1}=.025$); probe 51 ($58/64$) stopped; end-of-prompt 4-item contract passed probe 52 ($64/64$) and 4L-Confirm (1,152 calls, $97.5\%$ valid incl.\ $334$ input-echo slots, inherited probe 52 freeze manifest, 4-worker collection vs.\ single-worker text clause, locked before 6,144 terminal instances, $5/5$ tests passed).\\\bottomrule
\end{tabular}
\end{table}

\section{Verbatim prompts, macro-binding contracts and schemas}\label{app:prompts}
The nine physics runs (\tab{tab:ledger}) used deterministic system prompts verified by SHA-256 digest prior to outbound transmission, paired with dynamically constructed JSON user payloads checked against task-leakage regular expressions. Both \texttt{qwen4-max} and \texttt{deepseek-v4-pro} ran with thinking disabled (\texttt{enable\_thinking=False} / standard chat-completion endpoint), temperature $0.7$, and response cap $1{,}536$ tokens. For the separate 512-token online optimization interface see \ap{app:4l}. Below we reproduce the exact prompt texts (line-wrapped at 84 columns for display; original prompts are single-paragraph ASCII strings).

\subsection{Source-recursion system prompt (4B-Fix and 4J-1)}
Both independent eight-chain source-training runs used the identical frozen system prompt \texttt{prompt.txt}:
{\small
\begin{verbatim}
Design four different vector scores to minimize the relative tail error (mean worst
10%) of a surrogate with 4 to 16 sampled pairs. Each trial uses 30 feedback points
and 4 starts. Lower feedback is better, Schedule=1. The candidate of maximum score
is sampled at each step. Improve the parent using the previous four
[source,feedback] items, null means invalid. Return ONLY a JSON array of four
complete Python function strings. Each MUST start exactly with
"def score(features: np.ndarray) -> np.ndarray:\n    return " followed by one
vector expression (when pre-bound vector macros op0, op1, op2 are provided below,
the sandbox expands them inline before execution, so reference op0, op1, op2
directly by name when helpful rather than manually copying their formulas). Both
original and inlined function <=512 ASCII characters, <=256 AST nodes, depth <24.
Use features[:,i] for i=0..8 rank columns (uncertainty,residual,gradient,distance,
coverage,disagreement,curvature,error priority,gain); features[0,9],
features[0,10], features[0,11] are scalar progress n/16, residual median and max.
Allowed + - * / parentheses small numeric constants np.abs np.sqrt np.tanh
np.minimum np.maximum, and op0 op1 op2 when provided. No comments, imports,
assignments or other functions. Prefer compact expressions. Avoid invalid
arithmetic.
\end{verbatim}
}
In the unconditioned source stream (used by \flatlib{} and \reset{}), no \texttt{op0}--\texttt{op2} bindings are appended to the user payload, so proposals use primitive state references directly under the same character, AST-node, and depth limits.

\subsection{Transfer, reference-example and randomized-pointer instructions}
In six-round transfer (4C), matched-parent transfer (4E, 4F), and the $2\times2$ cross-model PDE study (4J-2), the base transfer prompt \texttt{prompt\_4j2.txt} specifies that history starts empty at round one:
{\small
\begin{verbatim}
Design four different vector scores to minimize the relative tail error (mean worst
10%) of a surrogate with 4 to 16 sampled pairs. Each trial uses 30 feedback points
and 4 starts. Lower feedback is better, Schedule=1. The candidate of maximum score
is sampled at each step. Improve the given parent. Its feedback is relative to
Schedule. History is empty initially. When present it contains the last four
[source,feedback] pairs. Null means invalid. Return ONLY a JSON array of four
complete Python function strings. Each MUST start exactly with
"def score(features: np.ndarray) -> np.ndarray:\n    return " followed by one
vector expression (when pre-bound vector macros op0, op1, op2 are provided below,
the sandbox expands them inline before execution, so reference op0, op1, op2
directly by name when helpful rather than manually copying their formulas). Both
original and inlined function <=512 ASCII characters, <=256 AST nodes, depth <24.
Use features[:,i] for i=0..8 rank columns (uncertainty,residual,gradient,distance,
coverage,disagreement,curvature,error priority,gain); features[0,9],
features[0,10], features[0,11] are scalar progress n/16, residual median and max.
Allowed + - * / parentheses small numeric constants np.abs np.sqrt np.tanh
np.minimum np.maximum, and op0 op1 op2 when provided. No comments, imports,
assignments or other functions. Prefer compact expressions. Avoid invalid
arithmetic.
\end{verbatim}
}
Two controlled prompt suffixes isolate specific mechanisms without changing the admissible primitive grammar:
\begin{itemize}
\item \textbf{Reference-example control (\texttt{Example-Only} in 4C).} To test whether callable macro tokens matter beyond exposing the distilled expressions in context, \texttt{Example-Only} passes the three \rec{} formulas as an anonymous list under:
{\small
\begin{verbatim}
No callable operator macros are available. The following expressions are reference
examples only. You may reproduce or modify them using any primitive operation and
feature access permitted above, including scalar features.
\end{verbatim}
}
\item \textbf{Randomized parent-pointer suffix (second round of 4I).} After the shared library-free first round on fresh blocks, both branches of each pair receive identical history and library context plus:
{\small
\begin{verbatim}
Edit the parent specified by edit_index. Zero refers to initial, 1 through 4 refer
to the corresponding previous slots. Follow this assignment even if another program
has a lower feedback score.
\end{verbatim}
}
\item \textbf{Multi-parent crossover prompt (rounds 2--4 of multi-parent tracks in 4K-Pilot and 4K).} Library-free ($L_0$) two-stage online tracks omit the static \texttt{30 feedback points and 4 starts} sentence from \texttt{prompt\_single.txt}, and in rounds $g\in\{2,3,4\}$ multi-parent crossover tracks pass the fixed anchor (\ard{}), two selected archive parents (\texttt{parent\_1}, \texttt{parent\_2}) with their scalar and three-start feedback risks, and up to two non-duplicate recent proposals (at most five visible programs, matching single-parent exposure) under \texttt{prompt\_multi.txt}:
{\small
\begin{verbatim}
You receive an anchor baseline and two complementary breeding parents (parent_1,
parent_2) with their scalar and per-start feedback risks, plus up to two recent
history [source,feedback] pairs (at most five programs total). Slots 1 and 2 of your
JSON array MUST perform complementary crossover recombining useful subexpressions or
step-weighting terms from BOTH parent_1 and parent_2; Slots 3 and 4 MUST perform
targeted mutations refining parent_1 or parent_2.
\end{verbatim}
}
\end{itemize}

\subsection{Dynamic user payload schema and sandbox verifier contract}
Each user message serializes the active round state as compact JSON (with \texttt{operators} included whenever $\lib\neq\varnothing$ and \texttt{edit\_index} included only in 4I round two):
{\footnotesize\fontsize{7.9}{9.5}\selectfont
\begin{verbatim}
{
  "generation": 2,
  "parent": "def score(features: np.ndarray) -> np.ndarray:\n    return features[:,0]",
  "parent_feedback": 0.896102,
  "operators": {
    "op0": "(features[:,8]*features[:,7]+...)*np.tanh(features[:,3]+0.12)+...",
    "op1": "0.09*features[:,0]*(features[:,8]*features[:,7])*np.sqrt(...)",
    "op2": "0.3*features[:,7]*features[:,3]*np.tanh(features[:,5])"
  },
  "history": [
    ["def score(features: np.ndarray) -> np.ndarray:\n    return op0+op1+op2", 0.958443],
    ["def score(features: np.ndarray) -> np.ndarray:\n    return op0*(1.0+...)", 0.961305],
    ["def score(features: np.ndarray) -> np.ndarray:\n    return op0+op1+...", 0.946615],
    ["def score(features: np.ndarray) -> np.ndarray:\n    return (...)*...", 0.933600]
  ]
}
\end{verbatim}
}
After stripping optional outer \texttt{```json} fences, the response parser requires a four-element JSON string list (extended pre-unblinding in 4I to unwrap a single-key dictionary wrapper containing the four-string list). Each slot is verified independently:
\begin{enumerate}
\item \textbf{Pre-expansion checks:} ASCII string length $\le 512$, exact single \texttt{FunctionDef} named \texttt{score} taking argument \texttt{features} and containing a single \texttt{Return} statement, AST node count $\le 256$, tree depth $<24$, and zero duplicate canonical expressions within the same four-slot batch.
\item \textbf{Inline macro substitution and re-verification:} Every identifier \texttt{op0}, \texttt{op1}, \texttt{op2} (when bound) is replaced by its parenthesized primitive AST; the expanded function must again satisfy $\le 512$ ASCII characters, $\le 256$ AST nodes, depth $<24$, whitelisted binary/unary operators (\texttt{+}, \texttt{-}, \texttt{*}, \texttt{/}, unary \texttt{-}), numeric constants $|c|\le 10^4$, whitelisted calls (\texttt{np.abs}, \texttt{np.sqrt}, \texttt{np.tanh}, \texttt{np.minimum}, \texttt{np.maximum}; internal primitive evaluator also supports \texttt{np.square}), and valid indexing (\texttt{features[:,0..8]} or \texttt{features[0,9..11]}).
\item \textbf{Runtime and budget accounting:} Any syntax violation, non-finite vector entry (\texttt{NaN}/\texttt{Inf}), wrong output shape, or timeout marks only that slot \texttt{None} while charging its full single-slot screening budget; if all four slots fail, the incumbent parent is retained automatically.
\end{enumerate}

\section{Distilled symbolic operator catalog across builders}\label{app:catalog}
To make concrete what four waves of source recursion and one-shot pooled distillation actually extract, \tab{tab:catalog} lists the complete final-wave operator triples (\texttt{op0}, \texttt{op1}, \texttt{op2}) across three representative source chains ($c\in\{0,3,4\}$, covering distinct cyclic task orders in Tables~\ref{tab:waves} and~\ref{tab:waves_ds}) for all four builder--method pairs crossed in the $2\times2$ study: Qwen-built \texttt{Q-Rec} and \texttt{Q-Flat} (from 4B-Fix) and DeepSeek-built \texttt{DS-Rec} and \texttt{DS-Flat} (from 4J-1). For compactness we write $f_j$ for \texttt{features[:,j]} ($j=0\ldots 8$), $f_9$ for scalar progress \texttt{features[0,9]} $=n/16$ (with normalized step $t=(16f_9-4)/11$), and $f_{10}$ for \texttt{features[0,10]}. Reported AST node counts are measured directly on the stored Python \texttt{eval} trees.

\begin{table}[!htbp]
\centering\scriptsize\setlength{\tabcolsep}{3.5pt}
\caption{\textbf{Actual distilled final-wave operator triples across Qwen4-Max (4B-Fix) and DeepSeek-V4-Pro (4J-1).} Chains 0, 3, and 4 span forward and reversed cyclic task orders. Nodes gives individual \texttt{eval}-tree AST node counts $(\texttt{op0},\texttt{op1},\texttt{op2})$ and their triple sum ($\le 220$ limit). Higher-order compositional lineage within recursive triples is visible where one macro embeds a sibling subexpression.}
\label{tab:catalog}
\begin{tabular}{@{}cllp{.65\textwidth}@{}}
\toprule
Chain & Library & Nodes ($\Sigma$) & Distilled symbolic expressions (\texttt{op0}; \texttt{op1}; \texttt{op2}) in state notation $f_0\ldots f_{10}$\\\midrule
0 & \texttt{Q-Rec} & 32, 59, 93 (184) & \texttt{op0}: $0.25 f_0\sqrt{\max(f_3,0)}$;\quad \texttt{op1}: $(1-t)f_8 + t f_7$;\quad \texttt{op2}: $(1-t)f_8 + t f_7 + 0.3 f_0\sqrt{\max(f_3,0)}$ \emph{[recombines \texttt{op1} $+$ scaled \texttt{op0}]}.\\
0 & \texttt{Q-Flat} & 42, 37, 21 (100) & \texttt{op0}: $(f_8+0.4f_7)(0.5+0.5\tanh f_0)$;\quad \texttt{op1}: $1+0.2\tanh f_0-0.05\tanh f_6$;\quad \texttt{op2}: $f_8+0.4f_7$.\\
0 & \texttt{DS-Rec} & 64, 84, 34 (182) & \texttt{op0}: $(f_7 f_5 + 0.5 f_8\sqrt{|f_0|})(1+f_5)$;\quad \texttt{op1}: $(f_7 f_5 + 0.5 f_8\sqrt{|f_0|})(1-f_9)+f_7 f_9$ \emph{[mutates core of \texttt{op0} with $f_9$ homotopy]};\quad \texttt{op2}: $f_7 f_9(1+0.5 f_5)$.\\
0 & \texttt{DS-Flat} & 34, 18, 52 (104) & \texttt{op0}: $0.005 f_0\sqrt{|f_3|+1}$;\quad \texttt{op1}: $f_7 f_8$;\quad \texttt{op2}: $f_7\sqrt{\min(f_9,1)}\sqrt{1+|f_3|}$.\\\midrule
3 & \texttt{Q-Rec} & 29, 63, 32 (124) & \texttt{op0}: $0.05 f_8/(1+|f_4|)$;\quad \texttt{op1}: $0.35\sqrt{\max(f_0,0)}(f_5+0.1f_1)/(1+|f_4|)$ \emph{[mutates coverage denominator]};\quad \texttt{op2}: $0.4\sqrt{\max(f_2,0)}\,f_3$.\\
3 & \texttt{Q-Flat} & 59, 45, 70 (174) & \texttt{op0}: $(1-t)f_8+t f_7$;\quad \texttt{op1}: $\sqrt{1+0.7f_3+0.3f_2}+0.2f_5$;\quad \texttt{op2}: $\tanh f_8+0.7\tanh f_7+0.4f_5+0.25f_1/(1+f_{10})$.\\
3 & \texttt{DS-Rec} & 40, 91, 56 (187) & \texttt{op0}: $\max(f_8,\,f_7\min(2.5f_9,1))$;\quad \texttt{op1}: $\max(f_8,\,f_7\tanh(2.6f_9))+(0.28+0.31)f_5(1-f_9)$;\quad \texttt{op2}: $\max(\max(f_8,\,f_7\min(2.5f_9,1)),\,0.8f_0)$ \emph{[wraps \texttt{op0} inside outer $\max$ with $0.8f_0$]}.\\
3 & \texttt{DS-Flat} & 24, 28, 30 (82) & \texttt{op0}: $f_0(1+0.5f_2)$;\quad \texttt{op1}: $f_7+f_8 f_9$;\quad \texttt{op2}: $\max(1,\,f_0(1+0.5f_2))$.\\\midrule
4 & \texttt{Q-Rec} & 24, 79, 21 (124) & \texttt{op0}: $0.03\min(f_0,f_4)$;\quad \texttt{op1}: $f_8+0.2f_5+0.6\frac{16f_9-4}{12}f_7+0.3\min(f_0,f_4)$ \emph{[embeds $10\cdot\texttt{op0}$ into schedule]};\quad \texttt{op2}: $f_8+0.3f_5$.\\
4 & \texttt{Q-Flat} & 56, 56, 21 (133) & \texttt{op0}: $(1-t)(f_8+0.55f_5+0.1f_0)$;\quad \texttt{op1}: $(1-\frac{16f_9-4}{12})(f_8+0.25f_1+0.15f_5)$;\quad \texttt{op2}: $f_7+0.25f_0$ \emph{[worked Lepton library in \tab{tab:worked}]}.\\
4 & \texttt{DS-Rec} & 95, 49, 36 (180) & \texttt{op0}: $(1.65 f_8 f_7+0.35 f_7 f_3)\tanh(f_3+0.12)+0.16 f_6$;\quad \texttt{op1}: $0.09 f_0(f_8 f_7)\sqrt{f_0+0.015}$ \emph{[mutates $f_8 f_7$ interaction]};\quad \texttt{op2}: $0.3 f_7 f_3\tanh f_5$.\\
4 & \texttt{DS-Flat} & 34, 70, 18 (122) & \texttt{op0}: $(f_7+f_8)\max(f_0,0.1)$;\quad \texttt{op1}: $1+0.2|f_3|+0.1\sqrt{|f_0|}+0.015\tanh(f_4 f_5)$;\quad \texttt{op2}: $f_4 f_5$.\\\bottomrule
\end{tabular}
\end{table}

\paragraph{Builder-specific inductive signatures versus transfer neutrality.}
Inspection of \tab{tab:catalog} and \fig{fig:library_evolution}(c) reveals clear structural differences between the two independent recursive builders:
\begin{enumerate}
\item \textbf{Genuine multi-wave composition in both models:} Recursive triples are substantially deeper and denser than pooled \flatlib{} triples (e.g., triple node sums $184,124,124$ for \texttt{Q-Rec} and $182,187,180$ for \texttt{DS-Rec} versus $104,82,122$ for \texttt{DS-Flat}), explicitly nesting earlier wave subexpressions such as uncertainty--distance exploration terms ($f_0\sqrt{\max(f_3,0)}$), coverage-penalized ratios ($1/(1+|f_4|)$), and nonlinear step-progress gates ($\max(f_8, f_7\min(2.5f_9,1))$).
\item \textbf{Distinct feature biases:} Because every source wave initializes at \sch{} ($(1-t)f_8+tf_7$), both builders preserve strong progress ($f_9$: $10/24$ Qwen and $11/24$ DeepSeek operators, $16$ total AST references in each model), error-priority ($f_7$), and gain-proxy ($f_8$) backbones. However, DeepSeek concentrates heavily on multiplicative $f_7 f_8$ and thresholded $\max$ motifs ($21/24$ operators referencing $f_7$ [$29$ total AST occurrences] and $18/24$ referencing $f_8$ [$24$ occurrences]), whereas Qwen distributes references more broadly across posterior uncertainty $f_0$ ($13/24$ vs.\ $7/24$ operators), kernel disagreement $f_5$ ($12/24$ vs.\ $5/24$), and local coverage $f_4$ ($10/24$ vs.\ $4/24$). Neither builder retains the global residual summary scalars $f_{10}$ or $f_{11}$ in its 24 recursive macros.
\item \textbf{Why compositional richness did not beat \base{} on strong parents:} Source wave searches start from \sch{} ($J_0=1$), so Equation~\eqref{eq:lib} rewards self-contained schedule-like composite policies centering on $f_7,f_8,f_9$. When transferred to a strong uncertainty baseline (\ard{}, maximizing $f_0$) on prospective PDEs, biasing proposals toward multi-feature $f_7,f_8$ composites narrows pure uncertainty-led exploration ($D_2=.07520$ for self-built recursive vs.\ $.09338$ for \base{}, negative in $8/8$ chains), while neither builder exhibits an advantage on its own distilled motifs ($\Delta_{\mathrm{self}}=-.00340, p=.727$).
\end{enumerate}

\section{Trajectory and failure-mode code case studies}\label{app:cases}
To complement the worked Lepton rank-reversal batch (\tab{tab:worked}, \fig{fig:acquisition_behavior}(c)), we examine two complete two-round trajectories from the locked $2\times2$ prospective PDE archive (4J-2, \texttt{anc/data/4j2\_records\_disjoint8.csv}) that exemplify the contrasting strong-parent ($J_0<1$) and weak-parent ($J_0>1$) regimes in \fig{fig:cross_regimes}(b).

\subsection{Case 1: Strong-parent false replacement on prospective cubic NLS}
Consider \texttt{qwen4-max} receiving DeepSeek's recursive library (\texttt{DS-Rec}, Chain~4 in \tab{tab:catalog}) starting from \ard{} (\texttt{return features[:,0]}) on prospective cubic NLS (Task~8, Chain~4). On this block, \ard{} starts strong: its $30\times 4$ feedback risk is $0.89610$ and its disjoint $300\times 8$ terminal risk is $J_0=0.97062$ (beating \sch{} $=1.00000$). The eight sequentially generated proposals across rounds $g=1,2$ were:
{\footnotesize\fontsize{7.9}{9.5}\selectfont
\begin{verbatim}
# Round 1 (entering incumbent: ARD-Var, feedback = 0.89610)
Slot 1 [fb = 0.95844]: return op0+op1+op2
Slot 2 [fb = 0.96130]: return op0*(1.0+features[:,0])+op1+op2
Slot 3 [fb = 0.94662]: return op0+op1+op2+0.4*features[:,7]*np.tanh(features[:,3]+0.1)
                       +0.25*features[:,8]*features[:,4]
Slot 4 [fb = 0.93360]: return (features[:,8]*features[:,7]+0.3*features[:,7]*features[:,3])
                       *np.tanh(features[:,3]+0.12)+0.2*features[:,6]
                       +0.5*features[:,0]*(features[:,8]*features[:,7])
                       +0.3*features[:,7]*features[:,3]*np.tanh(features[:,5])
# Round 1 decision: no challenger beats 0.89610 -> retain ARD-Var.

# Round 2 (entering incumbent: ARD-Var, feedback = 0.89610; Round-1 history visible)
Slot 1 [fb = 0.94160]: return features[:,0]+0.1*features[:,7]*np.tanh(features[:,3]+0.1)
Slot 2 [fb = 0.97388]: return features[:,0]+0.25*features[:,8]*features[:,7]
Slot 3 [fb = 0.88918]: return features[:,0]*(1.0+0.3*np.tanh(features[:,3]))
                       +0.15*features[:,6]
Slot 4 [fb = 0.91431]: return features[:,0]+0.2*features[:,7]*features[:,3]
                       *np.tanh(features[:,5])+0.1*features[:,4]
# Round 2 decision: Slot 3 beats 0.89610 by -0.00692 -> deploy Round-2 Slot 3.
\end{verbatim}
}
Notice the generator's adaptive behavior across rounds: after seeing four heavy \texttt{DS-Rec} macro combinations score poorly on feedback in Round~1 ($0.9336$--$0.9613$), Qwen drops the macro tokens in Round~2 (exercising $\mathcal{F}_{\lib}=\mathcal{F}_0$) and introduces localized perturbations around \texttt{features[:,0]}. Across the cumulative eight-slot pool, genuinely superior acquisition rules were discovered, lowering the retrospective terminal pool minimum to $B_2=0.93010$ ($D_2=J_0-B_2=+0.04053$). However, Round-2 Slot~3's apparent $-0.00692$ feedback edge—obtained by weighting uncertainty by nearest-neighbor distance $\tanh(f_3)$ plus Laplacian curvature $0.15f_6$ on just three tail errors per start ($30\times 4$)—failed to generalize across the 300 held-out soliton wave parameters on disjoint starts 8--15, scoring $J_2=0.99633$. Selection regret reached $R_2=J_2-B_2=0.06623 > D_2$, converting a $+0.04053$ pool discovery into a $-0.02570$ net deployment loss.

\subsection{Case 2: Weak-parent substantial gain on conserved Cahn--Hilliard without macros}
Contrast Case~1 with \texttt{qwen4-max} operating with \emph{no operator library} (\base{}) starting from \ard{} on prospective conserved Cahn--Hilliard phase separation (Task~9, Chain~0). Because fourth-order conserved spinodal decomposition creates sharp interfacial energy gradients where pure GP variance undersamples high-discrepancy regions, \ard{} starts weaker than \sch{}: its feedback score is $0.95816$ and its disjoint $300\times 8$ terminal risk is $J_0=1.16400$. The two-round trajectory proceeded as follows:
{\footnotesize
\begin{verbatim}
# Round 1 (entering incumbent: ARD-Var, feedback = 0.95816)
Slot 1 [fb = 0.80786]: return features[:,0]+0.5*features[:,1]+0.3*features[:,7]
Slot 2 [fb = 0.95308]: return features[:,0]*np.sqrt(np.maximum(features[:,8],0.0))
                       +0.4*features[:,2]
Slot 3 [fb = 0.95713]: return features[:,0]+0.6*features[:,5]+0.4*features[:,3]
                       -0.2*features[:,4]
Slot 4 [fb = 0.82366]: return (features[:,0]+0.5*features[:,1])
                       *(1.0+0.5*np.tanh(features[:,6]))+0.3*features[:,7]
# Round 1 decision: Slot 1 improves feedback by -0.15030 -> deploy Round-1 Slot 1.

# Round 2 (entering incumbent: Round-1 Slot 1, feedback = 0.80786)
Slot 1 [fb = 0.76285]: return features[:,0]+0.5*features[:,1]+0.3*features[:,7]
                       +0.2*features[:,8]
Slot 2 [fb = 0.78720]: return features[:,0]+0.4*features[:,1]+0.5*features[:,7]
Slot 3 [fb = 0.86581]: return features[:,0]+0.5*features[:,1]+0.3*features[:,7]
                       -0.15*features[:,4]
Slot 4 [fb = 0.84999]: return features[:,0]+0.5*features[:,1]+0.3*features[:,7]
                       +0.1*features[:,2]
# Round 2 decision: Slot 1 improves feedback further by -0.04502 -> deploy Round-2 Slot 1.
\end{verbatim}
}
On disjoint $300\times 8$ terminal evaluation, the cumulative pool optimum reached $B_2=0.96622$, representing massive discovery headroom $D_2=J_0-B_2=+0.19778$. Finite feedback still incurred substantial selection regret ($R_2=0.09735$, since the chosen Round-2 Slot~1 scored $J_2=1.06358$ rather than $0.96622$), yet because available discovery was more than twice the realized selection regret ($D_2 > R_2$), realized deployment improved dramatically by $U_2=+0.10042$. Crucially, this clean two-step additive refinement ($f_0 \to f_0+0.5f_1+0.3f_7 \to f_0+0.5f_1+0.3f_7+0.2f_8$) required zero inherited macros (\base{}).

\subsection{Taxonomy of discovery--deployment regimes}
\tab{tab:regimes_summary} synthesizes the three operational regimes documented across the ten-task benchmark, showing how identical finite-panel selection noise ($R_t$) produces qualitatively opposite deployment outcomes depending on entering parent strength and candidate-pool refresh.

\begin{table}[!htbp]
\centering\small
\caption{\textbf{Operational taxonomy of search-and-selection regimes across the archived trajectories.} Realized deployment improves ($U_t>0$) only when candidate discovery exceeds finite-panel selection regret ($D_t>R_t$).}
\label{tab:regimes_summary}
\setlength{\tabcolsep}{5.2pt}\begin{tabular}{@{}>{\raggedright\arraybackslash}p{.19\textwidth}>{\raggedright\arraybackslash}p{.25\textwidth}>{\raggedright\arraybackslash}p{.26\textwidth}>{\raggedright\arraybackslash}p{.23\textwidth}@{}}
\toprule
Regime & Archetype in archive & Mechanism ($D_t, R_t, Y_t$) & Observed consequence\\\midrule
Weak parent, high headroom & \sch{} ($J_0=1$) or Cahn--Hilliard \ard{} (cohort mean $J_0=1.090$; Case~2 $J_0=1.164$) & Large structural signal $D_t \gg R_t$; big feedback drops ($-0.15$) reflect real physics gains & Cohort mean $U_2=+.079$ on Cahn--Hilliard (Case~2 \base{} $U_2=+.100$), achieved without recursion.\\
Strong parent, batch rank reversal & Strong \ard{} cohort on NLS (mean $J_0=.963$); Case~1 NLS \& worked Lepton (\tab{tab:worked}) & Pool beats parent, yet small feedback margins overfit $30\times 4$ tails ($R_2 > D_2$) & Cohort mean $U_2=-.018$ on NLS; individual batches degrade ($U_2=-.026$ in Case~1, $-.070$ on Lepton).\\
Strong parent, stagnant pool churn & 246 non-refreshing second-round branches in 4I (\tab{tab:joint}, \fig{fig:fork_sensitivity}(a)) & Marginal discovery $Y_2=0$, yet four fresh draws re-challenge incumbent on noisy feedback & 70 downward switches account for $81.1\%$ of total negative second-round deployment mass.\\\bottomrule
\end{tabular}
\end{table}

\clearpage
\section{Auditing which updates survive review, cross-block generalization, and offline frontiers}\label{app:extension}
\subsection{Paired gains, rate matching, and solver accounting across physical studies}
We compare two decisions on the same proposals. For a pure veto $v=A u$ with $A\in\{0,1\}$ and raw challenger gain $u$, $\mathrm{AH}=\mathbb E[(1-A)u_-]$ and $\mathrm{FG}=\mathbb E[(1-A)u_+]$, retaining no-offer paths in the denominator. For archive rules that can substitute an earlier candidate, Equation~\eqref{eq:gate} gives signed differences. Both identities also hold after normalizing each path by its positive initial loss $J_0$.

\begin{table}[h]
\centering\small
\caption{\textbf{Review on fixed physics histories.} Mean risk differences in units of $10^{-3}$ (computed before rounding). Early archive and panel rows reuse locked 4E/4F trajectories; the final two rows isolate review on identical 4K online histories.}
\label{tab:gateaudit}
\begin{tabular}{@{}llrrrr@{}}
\toprule Study & Policy change & AH & FG & $\Delta U$ & Reviewed $U$\\\midrule
4G Q & Fresh24 to Con-Fresh24 &5.580&3.664&1.915&$-2.270$\\
4G D & Fresh24 to Con-Fresh24 &3.840&5.510&$-1.669$&$-1.946$\\
4H Q & Raw to Pair-Archive, \rec{} from \ard{} &3.261&1.977&1.284&$-5.917$\\
4H D & Raw to Pair-Archive, \rec{} from \ard{} &2.349&1.008&1.341&$-6.261$\\
4K pilot & Uniform archive pair, raw to review &11.834&6.026&5.808&8.038\\
4K & Single parent (2a to 2b)&7.035&18.049&$-11.014$&16.725\\
4K & Archive pair (3a to 3b)&17.877&17.631&0.246&6.246\\\bottomrule
\end{tabular}
\end{table}

\paragraph{Decomposition against rate-matched random acceptance and three-layer 4K cost audit.}
Randomizing the observed approvals uniformly within each task--model stratum yields expected gain $q_h u$ (\texttt{K\_MATCHED.csv}). In 4K, single-parent review accepted 16/38 offers (blocking 7/10 losses, forfeiting 15/28 gains; $.01673$ vs.\ $.01686$ matched, $\Delta=-.00014$). Pair review accepted 8/37 offers (blocking 12/13 losses, forfeiting 17/24 gains; $.00625$ vs.\ $.00209$ matched): its $+.00416$ edge over \textsc{Random-Matched} comprised $.00171$ ($41.22\%$) avoided downside and $.00244$ ($58.78\%$) retained positive upside, refuting the hypothesis that pair review beat random abstention solely because crossover produced worse proposals. Subgroup pair-review deltas were $-.00411$ (freeze-out), $-.04064$ (Cahn--Hilliard), $+.03370$ (KdV--Burgers), and $+.01203$ (NLS).

To separate holdout panel sample complexity from PDE/ODE simulation cost (\texttt{K\_COST.csv}), 4K precomputed one shared pool of $20\times(500\text{ candidate}+30\text{ screen}+60\text{ review}+300\text{ terminal})=17{,}800$ parameter points without re-solving across tracks. Across 40 paths per track, counterfactual on-demand unique high-fidelity observations averaged $214.18$ (\texttt{Greedy-30x4}, sum $8{,}567$; $85{,}440$ logical panel reads), $192.68$ (\texttt{Single-20x3+60x4}, sum $7{,}707$; $47{,}280$ screen + $27{,}360$ review = $74{,}640$ logical reads), and $199.78$ (\texttt{Xover-20x3+60x4}, sum $7{,}991$; $47{,}880+26{,}640=74{,}520$ logical reads). In the greedy trace, 90/160 log parent hashes recorded the post-update incumbent (\texttt{greedy\_parent\_correction.csv}); outbound prompts and scores were unaffected.

\paragraph{Exploratory post-lock within-domain program generalization across 4K blocks.}
In single-episode surrogate modeling, spending $\approx283\text{--}304$ unique high-fidelity solves ($193\text{--}214$ candidate plus $90$ screen/review points) to tune a 16-point acquisition rule is uneconomical; without a confirmation budget, retaining \ard{} avoids deployment loss. As an exploratory post-lock check of whether learned rules generalize across fresh Latin-hypercube draws without re-running online search (spending 16 marginal deployment solves per target start after source search costs are sunk; \tab{tab:amortize}, \texttt{K\_ZEROSHOT\_SUMMARY.csv}, \texttt{K\_ZEROSHOT\_RECORDS.csv}), we evaluated each locked 4K deployed rule on the other four blocks of the same equation. Because the five blocks of each equation cycle as both sources and targets, target-block means are dependent (conditional descriptive intervals in \tab{tab:amortize}; task-level sign-flip $p=.50$ across four equations, and no row passes eight-row Holm adjustment), and because all five blocks sample the same parameter hypercube, a single-domain workflow could instead pool source high-fidelity solves directly. Within those strict boundaries, unverified \texttt{Single-20x3 Raw} achieved higher cross-draw mean gain ($+.02051$) than verified \texttt{Single-20x3 Verify} ($+.01344$), showing that verification acts by cutting cross-draw direct harm by $71.3\%$ ($.01296\to.00372$; $-73.0\%$ vs.\ greedy $.01377$) rather than raising transfer mean; moreover, verified gains concentrated almost entirely on weak-\ard{} Cahn--Hilliard ($+.05324$, vs.\ $+.00017$ across the other three tasks, and $+.00046$ under four-block non-terminal consensus \texttt{LOBO-VerifyPool-Single}). Cross-regime and higher-dimensional PDE amortization remain open.

\begin{table}[h]
\centering\footnotesize\setlength{\tabcolsep}{1.9pt}
\caption{\textbf{Exploratory post-lock cross-block program transfer in 4K (16 marginal deployment solves/start on target draws; source search costs sunk).} Pairwise rows transfer each deployed rule from 1 source block to the 4 other draws of the same equation; LOBO rows approve at most one rule across 4 source blocks' non-terminal $60\times4$ panels. Target blocks share source pools within each equation, so bootstrap CIs are conditional summaries.}
\label{tab:amortize}
\begin{tabular}{@{}lrrrrrrrr@{}}
\toprule Transfer policy & All 20 $U_{\rm zs}$ & Cond.\ CI & Harm & Non-CH $U_{\rm zs}$ & $J_0\ge1$ & $J_0<1$ & Cahn--H.\ $U_{\rm zs}$ & C--H Harm\\\midrule
Greedy-30x4 ($1\to4$) & $+.01703$ & $[+.0008,+.0332]$ & .01377 & $+.00522$ & $+.04187$ & $-.00781$ & $+.05247$ & .01042\\
Single-20x3 Raw ($1\to4$) & $+.02051$ & $[+.0039,+.0366]$ & .01296 & $+.00605$ & $+.03999$ & $+.00102$ & $+.06388$ & .01301\\
Single-20x3 Verify ($1\to4$) & $+.01344$ & $[+.0025,+.0260]$ & .00372 & $+.00017$ & $+.02361$ & $+.00327$ & $+.05324$ & .00011\\
Xover-20x3 Raw ($1\to4$) & $+.00973$ & $[-.0101,+.0287]$ & .01629 & $-.00798$ & $+.03229$ & $-.01284$ & $+.06287$ & .00324\\
Xover-20x3 Verify ($1\to4$) & $+.00276$ & $[-.0012,+.0068]$ & .00286 & $-.00062$ & $+.00760$ & $-.00208$ & $+.01292$ & .00000\\\midrule
LOBO-4to1 VerifyPool-Single & $+.00796$ & $[+.0009,+.0163]$ & .00083 & $+.00046$ & $+.01181$ & $+.00411$ & $+.03049$ & .00000\\
LOBO-4to1 Xover-Consensus & $+.01842$ & $[+.0004,+.0398]$ & .00453 & $-.00316$ & $+.03419$ & $+.00266$ & $+.08317$ & .00000\\\bottomrule
\end{tabular}
\end{table}

\paragraph{Task-demeaned GP leave-one-out diagnostics and Simpson's paradox in physics headroom.}
Neither the $20\times3$ online screen ($r=-.056$, $10/20$ split accuracy vs.\ $J_0<1$) nor a zero-high-fidelity low-fidelity variance proxy (\texttt{K\_LF.csv}: Pearson $r=.116$, Spearman $.039$, centered $r=.038$) reliably identified weak-\ard{} regimes before search. We also audited zero-extra-HF leave-one-out GP residuals on the initial four-point designs ($s_{\rm LOO4}$ from $M_{j_0}R_{j_0}/\mathrm{diag}(M_{j_0})$ normalized by $\sigma_{\rm LF}$, and RKHS norm $\mathrm{tr}(R_{j_0}^\top M_{j_0}R_{j_0})$; \texttt{PHYS\_LOO\_DEMEANED.csv}, \texttt{PHYS\_LOO\_4J2\_BLOCKS.csv}, \texttt{PHYS\_LOO\_4E\_BLOCKS.csv}, \texttt{PHYS\_LOO\_4K\_BLOCKS.csv}). Pooled correlations with $J_0$ ($+.557$ across 4J-2's freeze-out ODE and three PDEs, $-.807$ across 4E's nuclear and non-nuclear tasks, and $-.012$ across 4K) reflect between-task composition (Simpson's paradox): once demeaned by task, $s_{\rm LOO4}$ correlates negatively with $J_0$ in all three cohorts ($r=-.254$ in 4J-2, with all four individual tasks negative at $-.012,-.053,-.529,-.437$; $r=-.071$ in 4E; and $r=-.348$ in 4K). Using the $30\times3$ Stage-1 union screen margin alongside these diagnostics in out-of-fold three-action gating on 4K (\texttt{PHYS\_OOF\_GATE.csv}, accounting for full $30\times3$ union screen reads) likewise detected no reliable gain over uniform review ($p\ge.250$, which at 20-block resolution neither establishes equivalence nor rules out smaller effects).

\subsection{Offline three-action selective-update frontier (4N-Offline)}
Under the selective-update objective $a^*(x)=\arg\max_{a\in\{\mathrm{Accept,Review,Keep}\}}\mathbb E[U_a-\lambda(-U_a)_+-\eta C_a\mid x]$, changing from raw acceptance to $a$ alters utility by $(1+\lambda)\mathrm{AH}-\mathrm{FG}-\eta\Delta C$. Using strict out-of-fold evaluation (8 leave-one-chain-out folds in 4G/4H, 20 leave-one-block-out folds in 4K, and 32 leave-one-block-out folds in 4L; zero terminal features in $x=(s,z)$, empirical-Bayes median-bin shrinkage; \texttt{N\_COMPARE.csv}), \tab{tab:4noffline} compares \textsc{Risk-Only} ($z$ alone) against \textsc{State+Margin} ($s$ and $z$) at reference preference $(\lambda,\eta)=(1,.001)$. Across physics runs where $s$ lacks monotonic within-task headroom signal, adding $s$ degraded out-of-fold utility in 4H ($19/20$ archive rules) and 4K, whereas in combinatorial runs where within-regime screens track initial baseline loss, frozen selective gating lay on the empirical Pareto frontier while screen margin $z$ supplied the dominant Shapley share.

\begin{table}[h]
\centering\footnotesize\setlength{\tabcolsep}{3.0pt}
\caption{\textbf{Out-of-fold risk-penalized utility in 4N-Offline ($\lambda=1,\eta=.001$).} Higher is better; physics entries are \sch{}-normalized risk units, 4L entries are relative fractions of $J_0$.}
\label{tab:4noffline}
\begin{tabular}{@{}llrrrrrr@{}}
\toprule Study & Cohort & Raw & Verify & Best-Fixed & Cost-Rand & Risk-Only & State+Margin\\\midrule
4G & Fresh24 (32-draw) &$-.00629$&$.00627$&$.00571$&$.00059$&$.00315$&$\mathbf{.00798}$\\
4H & Pair-Final &$-.00035$&$\mathbf{.00373}$&$.00277$&$.00026$&$.00212$&$-.00112$\\
4K & Single ($20\times3+60\times4$) &$.01646$&$.01153$&$\mathbf{.01663}$&$.01552$&$.01611$&$.01184$\\
4K & Xover ($20\times3+60\times4$) &$-.01215$&$.00505$&$\mathbf{.01268}$&$.00028$&$.00851$&$-.00521$\\
4L & Strict 4-item (32 blk) &$.00403$&$.00514$&$\mathbf{.00617}$&$.00468$&$.00596$&$.00479$\\
4L & Full 5-item recovery &$.00874$&$.00765$&$\mathbf{.00999}$&$.00834$&$.00763$&$.00786$\\\bottomrule
\end{tabular}
\end{table}

\section{Online combinatorial selective updating: exploratory 4L and 64-block 4L-Confirm}\label{app:4l}
\subsection{Task specification, frozen thresholds, and exploratory 32-block run (4L)}
After retiring a v1 preflight with cross-tier reference exposure at 0 live calls, \texttt{4L-Prep-v2b} froze pilot thresholds on 19,200 development/pilot/mock instances to ensure $\ge15\%$ decision divergence from both raw and uniform review: $(s_{20},s_{35},z_{30})=(.083974,.101648,1.0)$ for online bin packing (32 items, capacity 100, inputs $a,b,c,d$, parents $c+\beta a-d$ for $\beta\in\{.35,.20,.06\}$) and $(.432781,.488686,.967903)$ for five-machine scheduling (32 jobs, parents $-b-.9a,-b-1.4a,-c-.10b$), with $z_{\rm keep}=1.1$ and $24$-instance review rule $\bar u-1.645\,\mathrm{SE}>10^{-12}$. Grammar caps were 55 AST nodes, depth 10, constants $\le8$, and $48/96$ characters in rounds $1/2$.

In the initial 32-block run (\texttt{4L}, 16 blocks/family, 576 calls, 23,232 distinct hashes), prompts ended with five pipe-delimited reference expressions (\texttt{p | a | b | c | d}), inducing five-item JSON replies: 249 bare/fenced \texttt{list\_len\_5} batches, one 6-item batch, and 60 \texttt{other\_format} batches (of which 46 contained leading prose plus a valid five-string array, totaling $295/576=51.2\%$ five-item replies). Only $1{,}017/2{,}304$ ($44.1\%$) slots passed strict four-item parsing, leaving 45 offers and $8/32<16$ active blocks (exploratory $+.0920$~pp vs.\ 24-stratum matched, CI $[0,.1570]$, $p=.00808$; $+.2404$~pp vs.\ frozen \textsc{Random-Pilot}, CI $[+.1234,+.3699]$, exact $p=.000092$, realizing $99.05\%$ of \textsc{Perfect-Pair} $.6530\%$). \tab{tab:4lrecovery} audits raw-HTTP five-item first-four recovery (\texttt{HIST\_SUMMARY.csv}, \texttt{HIST\_TESTS.csv}): causal G2-only recovery (unchanged G1/outbound prompts) raised valid G2 slots to $1{,}450/1{,}536$ ($94.4\%$) and edge to $+.1041$~pp ($p=.00391$), while full G1+G2 counterfactual recovery ($2{,}173/2{,}304=94.3\%$ valid slots) yielded only $65/384$ offers and $11/32<16$ active blocks under 24-stratum tier-conditioned matching ($+.0372$~pp, $p=.2881$; vs.\ $+.1525$~pp, $21/32$ active, $p=.0426$ under observable 8-stratum matching), demonstrating that 32 blocks underpowered natural strong-parent offer sparsity.

\begin{table}[h]
\centering\footnotesize\setlength{\tabcolsep}{2.6pt}
\caption{\textbf{Raw-HTTP five-item recovery sensitivity on exploratory 4L (32 blocks, 384 paths).} \emph{Bare} recovers 249 bare/fenced \texttt{list\_len\_5} replies; \emph{Balanced} also recovers 46 prose-wrapped five-item replies inside \texttt{other\_format}.}
\label{tab:4lrecovery}
\begin{tabular}{@{}lrrrrrrr@{}}
\toprule Parse mode & Valid slots & Offers & Active & Cells & Adaptive (\%) & vs.\ Matched24 (pp) & vs.\ Pilot (pp)\\\midrule
Strict 4-item (frozen) & 1,017 / 2,304 & 45 & 8 & 2/4 & .6468 & $+.0920$ ($p=.0078$) & $+.2404$ ($p=.00009$)\\
Bare G2-only (causal) & 1,684 / 2,304 & 45 & 9 & 3/4 & .6528 & $+.1041$ ($p=.0039$) & $+.2421$ ($p=.00009$)\\
Balanced G2-only (causal) & 1,807 / 2,304 & 45 & 9 & 3/4 & .6528 & $+.1041$ ($p=.0039$) & $+.2421$ ($p=.00009$)\\
Bare G1+G2 (counterf.) & 1,990 / 2,304 & 65 & 11 & 3/4 & .9166 & $+.0372$ ($p=.2881$) & $+.1901$ ($p=.0295$)\\
Balanced G1+G2 (counterf.) & 2,173 / 2,304 & 65 & 11 & 3/4 & .9166 & $+.0372$ ($p=.2881$) & $+.1901$ ($p=.0295$)\\\bottomrule
\end{tabular}
\end{table}

\subsection{Engineering probes (4L-Probe), 64-block confirmation (4L-Confirm), and scale-drift ablation}
Before new confirmation sampling, we froze three prospective protocol revisions (\texttt{PROTOCOL.md} v2--v3): (i)~doubling sample size to 64 fresh blocks (`scope=5`, 32/family, 768 paths, 1,152 requests); (ii)~matching \textsc{Random-Matched} on observable 8-stratum deployment context $h=(\text{task},\text{model},\text{arm})$ while retaining strict two-sided $\alpha_{\rm H1}=.025$ (84.6\% pilot / 70.2\% mock simulated power) and keeping 24-stratum tier-conditioned matching as a preset decomposition of within-tier screening versus cross-tier allocation; and (iii)~replacing pipe delimiters with labeled inputs while keeping identical five-reference content, equal branch byte lengths, and unchanged pilot thresholds. An isolated 64-call engineering probe (\texttt{scope=51}, 0.18 CNY) placed the four-item reminder before the five input lines and reached $58/64$ four-item arrays ($221/256=86.3\%$ valid slots; Qwen $32/32$, DeepSeek packing $15/16$, DeepSeek scheduling $11/16 < 14/16$ due to unchanged-parent inclusion), triggering a pre-lock stop without touching \texttt{scope=5}. Moving the four-new-expressions contract after the five input lines on a fresh 64-call probe (\texttt{scope=52}, 0.19 CNY) achieved $64/64$ ($100\%$) four-item arrays and $253/256$ ($98.8\%$) valid slots across all four cells.

We then executed \texttt{4L-Confirm} (\texttt{scope=5}, 1,152 requests, 3.49 CNY nominal / 3.68 CNY WAL) with zero terminal generation code on the remote worker, sealing \texttt{LOCK.json} (\texttt{7584aed5\ldots}) before materializing the 6,144 terminal instances locally (\texttt{ISOLATION.json}: $23{,}232+480+480+1{,}920+6{,}144=32{,}256$ unique instance hashes, 0 collisions; collection inherited \texttt{probe52}'s frozen core manifest and ran four concurrent request workers versus an inherited single-worker text clause in \texttt{PROTOCOL.md}, with unchanged statistical code and thresholds). Four-item compliance reached $1{,}145/1{,}152$ ($99.39\%$) and $4{,}493/4{,}608$ ($97.50\%$) valid slots (including $334$ input-echo slots accepted by the frozen parser, leaving $4{,}159$ novel expressions), satisfying every coverage gate ($8/8$ mixed strata, $63/64$ active blocks; within-tier correlation between screen $s$ and terminal initial loss $J_0$ was $.722\text{--}.899$ across the six task--tier cells, vs.\ $.59\text{--}.78$ in 4L). \tab{tab:confirmtests} and \tab{tab:confirmcells} report the five correlated preregistered tests (all $5/5$ passing decision thresholds; dropping scheduling block 0 shifts S4 to $p\approx.056$) and the $2\times2$ task-by-model cells (\texttt{scripts/replay\_4l\_confirm.py}). Family-level H1 contrast was concentrated in scheduling ($+1.074$~pp, $p=10^{-5}$, $217/384$ offers), whereas packing alone was non-significant ($+.144$~pp, $p=.514$, $127/384$ offers; DeepSeek packing $-.072$~pp), while pure 24-stratum within-tier screening contributed $+.3290$~pp overall ($p=.0045$) alongside $+.2800$~pp cross-tier allocation.

\begin{table}[h]
\centering\footnotesize\setlength{\tabcolsep}{2.4pt}
\caption{\textbf{Preregistered hypothesis tests in 4L-Confirm (64 blocks, 768 paths).} Block bootstrap intervals (20,000 draws, seed 193243) re-estimate 8-stratum rates $q_h^*$ in every resample; two-sided symmetry-based $p$-values use 99,999 block sign flips (+1 correction, seed 559201). Primary $\alpha_{\rm H1}=.025$; secondary S1--S4 use Holm $\alpha=.05$.}
\label{tab:confirmtests}
\begin{tabular}{@{}llrrrrl@{}}
\toprule Test & Contrast (Adaptive minus control) & Effect & 95\% CI (pp) & Raw $p$ & Adj.\ $p$ & Verdict\\\midrule
H1 & 8-stratum Random-Matched gain & $+.6090$ & $[+.363,+.838]$ & .00003 & .00003 & Confirmed\\
S1 & 8-stratum Random-Matched downside & $+.1670$ & $[+.049,+.290]$ & .00067 & .00201 & Confirmed\\
S2 & Frozen Random-Pilot net gain & $+.5753$ & $[+.267,+.883]$ & .00081 & .00201 & Confirmed\\
S3 & Always-Raw downside ($-77.0\%$ mass) & $+.3519$ & $[+.147,+.613]$ & .00001 & .00004 & Confirmed\\
S4 & Always-Verify gain ($-68.6\%$ rev.) & $+.3306$ & $[+.023,+.617]$ & .03142 & .03142 & Confirmed\\\midrule
Split & 24-stratum within / cross-tier & \multicolumn{5}{l}{$+.3290$~pp within ($54.0\%$) $+$ $+.2800$~pp cross-tier allocation ($46.0\%$)}\\ \bottomrule
\end{tabular}
\end{table}

\begin{table}[h]
\centering\footnotesize\setlength{\tabcolsep}{2.2pt}
\caption{\textbf{Task-by-model cells in 4L-Confirm (288 calls and 192 paths per cell).} \emph{Ada.\ Rev.} lists offers routed to 24-instance review by \textsc{Adaptive-Verify} ($108$ total; approved counts in parentheses sum to $26$, while \textsc{Always-Verify} approved $7,27,49,26$ of $344$ offers). Gains are percentages of initial terminal loss $J_0$.}
\label{tab:confirmcells}
\begin{tabular}{@{}llrrrrrrrr@{}}
\toprule Family & Model & 4-item arrays & Valid slots & Off./Ad. & Ada.\ Rev. & Raw (\%) & Ver. (\%) & Match8 (\%) & Adapt. (\%)\\\midrule
Packing & Qwen4-Max & 288/288 (100\%) & 1,148/1,152 (99.7\%) & 45/28 & 6 (0) & $-.046$ & $+.296$ & $+.002$ & $\mathbf{+.363}$\\
Packing & DeepSeek-V4 & 286/288 (99.3\%) & 1,140/1,152 (99.0\%) & 82/59 & 12 (2) & $+2.996$ & $+1.599$ & $+2.156$ & $+2.084$\\
Scheduling & Qwen4-Max & 286/288 (99.3\%) & 1,076/1,152 (93.4\%) & 131/79 & 54 (18) & $+3.866$ & $+3.039$ & $+2.335$ & $\mathbf{+3.549}$\\
Scheduling & DeepSeek-V4 & 285/288 (99.0\%) & 1,129/1,152 (98.0\%) & 86/46 & 36 (6) & $+2.183$ & $+1.845$ & $+1.174$ & $\mathbf{+2.107}$\\\bottomrule
\end{tabular}
\end{table}

\paragraph{Exploratory comparison with \textsc{Risk-Only} and post-hoc atomic-anchor scale-drift ablation.}
In \tab{tab:deploy}, zero-review \textsc{Risk-Only} ($z\ge z_{\rm clear}$, $27{,}276$ reads) had indistinguishable mean gain from frozen \textsc{Adaptive-Verify} ($2.031\%$ vs.\ $2.026\%$, paired $p=.978$) while incurring $45$ vs.\ $34$ harmful updates (exploratory paired downside-mass difference $+.0892$~pp, $p=.0316$; block harm-count difference $p=.125$). Tier-level logs show why raw $s$ leaked $19$ harms in the strongest scheduling tier ($l=2$, $-c-.10b$, terminal $J_0=.5006$): block-specific machine-speed multipliers ($\mathrm{Uniform}(0.6,1.9)$) inflated online screen $s$ to mean $.5070$ ($.5419$ when an offer occurred, exceeding $s_{\rm weak}=.4887$), routing $22/59$ strong-tier offers to unreviewed acceptance ($17$ harmful). As a post-hoc exploratory hypothesis (\tab{tab:anchornorm}; \texttt{CONFIRM\_ANCHOR\_CHECKS.csv}), normalizing screen $s$ on the same six screen instances by a fixed atomic rule ($c-b$ best-fit; $-c$ earliest-finish, adding at most $384$ zero-label instance evaluations) under \texttt{scope=2} pilot tertiles separated quantile shift from scale normalization: raw pilot tertiles alone lowered gain to $1.694\%$ ($20$ harms, $138$ reviews), whereas BestFit/EFT ratio tertiles yielded $2.109\%$ gain and $18$ harms ($l=2$ scheduling harms $19\to10$; downside vs.\ \textsc{Risk-Only} $+.1357$~pp, $p=.00055$, mean gain vs.\ \textsc{Risk-Only} $p=.608$), while expanding reviews from $108$ to $168$ ($+2{,}880$ review reads) without a statistically significant paired gain or downside difference over frozen \textsc{Adaptive-Verify} ($p=.541$ and $p=.146$).

\begin{table}[h]
\centering\footnotesize\setlength{\tabcolsep}{1.8pt}
\caption{\textbf{Post-hoc exploratory scale-drift ablation on locked 4L-Confirm (64 blocks, 768 paths).} Pilot-tertile rows use $(1/3,2/3)$ cutoffs from \texttt{scope=2}; contrasts against frozen \textsc{Adaptive-Verify} and \textsc{Risk-Only} are exploratory.}
\label{tab:anchornorm}
\begin{tabular}{@{}lrrrrrrrr@{}}
\toprule State $s$ rule & Gain (\%) & Down (\%) & Util$_1$ (\%) & Harms & Rev. & vs.\ RO Gain $p$ & Down vs.\ RO & vs.\ Frozen Down $p$\\\midrule
Frozen raw $s$ (20/35, prereg.) & 2.026 & .105 & 1.920 & 34 & 108 & .9778 & $+.089$~pp (.0316) & ---\\
Raw $s$ (pilot tertiles 33/67) & 1.694 & .059 & 1.636 & 20 & 138 & .1128 & $+.136$~pp (.0021) & .0633\\
FirstFit/EFT ratio (tertiles) & 1.990 & .091 & 1.899 & 24 & 145 & .8130 & $+.104$~pp (.0009) & .4466\\
BestFit/EFT ratio (tertiles) & 2.109 & .059 & 2.050 & 18 & 168 & .6076 & $+.136$~pp (.00055) & .1462\\
BestFit/EFT diff.\ (tertiles) & 2.122 & .053 & 2.069 & 18 & 168 & .5443 & $+.142$~pp (.00061) & .0618\\\bottomrule
\end{tabular}
\end{table}

\end{document}